\documentclass{article} 
\usepackage{iclr2027_conference,times}

\usepackage{amsmath,amsfonts,bm}

\def\eqref#1{equation~\ref{#1}}

\def\1{\bm{1}}

\DeclareMathAlphabet{\mathsfit}{\encodingdefault}{\sfdefault}{m}{sl}
\SetMathAlphabet{\mathsfit}{bold}{\encodingdefault}{\sfdefault}{bx}{n}

\usepackage{hyperref}
\usepackage{url}
\usepackage{titletoc}

\usepackage{booktabs}
\usepackage{multirow}
\usepackage{nicefrac}
\usepackage{placeins}
\usepackage{dblfloatfix}

\usepackage{graphicx}
\usepackage{float}
\usepackage{subcaption}
\usepackage{wrapfig}

\usepackage{amssymb}
\usepackage{amsthm}

\usepackage{xcolor}
\definecolor{gold}{HTML}{2ecc71}
\definecolor{silver}{HTML}{3498db}
\definecolor{bronze}{HTML}{e67e22}
\definecolor{gainblue}{HTML}{0000CC}
\definecolor{lossred}{HTML}{CC0000}

\newtheorem{theorem}{Theorem}

\newtheorem{lemma}{Lemma}
\newtheorem{proposition}{Proposition}
\newtheorem{assumption}{Assumption}
\newtheorem{remark}{Remark}
\newtheorem{definition}{Definition}

\newcommand{\cP}{\mathcal{P}}
\newcommand{\cK}{\mathcal{K}}
\newcommand{\norm}[1]{\left\lVert #1 \right\rVert}
\newcommand{\opnorm}[1]{\left\lVert #1 \right\rVert_{\mathrm{op}}}
\newcommand{\had}{\odot}

\newcommand{\PhiS}[3][]{\Phi^{(#1)}_{#2\ifx&#3&\else,#3\fi}}
\newcommand{\s}[1]{{\tiny$\pm$ #1}}

\title{STORM: Simplicial Topological Recurrent Models}

\author{
Mohamed Salah Jebali$^{1}$,
Claudio Battiloro$^{2,3}$,
Elvin Isufi$^{1}$ \\[0.5em]
$^{1}$Delft University of Technology \qquad
$^{2}$Brown University \qquad
$^{3}$Harvard University \\[0.5em]
{\footnotesize
\texttt{m.s.jebali@tudelft.nl} \quad
\texttt{cbattiloro@hsph.harvard.edu} \quad
\texttt{e.isufi-1@tudelft.nl}
}
}

\iclrfinalcopy 
\begin{document}

\maketitle
\lhead{}

\begin{abstract}
Many dynamical systems, from traffic networks to water infrastructure, involve signals and interactions across nodes, edges, and higher-order groups. Existing temporal models often ignore this structure or use it only as preprocessing, while graph-based approaches remain limited to pairwise relations. We introduce Simplicial Topological Recurrent Models (STORM), recurrent architectures on simplicial complexes that embed simplicial operators into memory gates, allowing topology to shape hidden-state dynamics over time. We prove permutation equivariance, finite-horizon stability to bounded admissible topology perturbations, and a Rademacher-complexity generalization bound with explicit temporal dependence. Experiments on four datasets spanning traffic, hydraulic, and power systems show that STORM outperforms the strongest baselines at long forecasting horizons, with error reductions of up to 50\%. For node-only forecasting, STORM and LightSTORM are highly competitive with strong graph models, with LightSTORM using up to roughly two orders of magnitude fewer parameters. Ablations further support the role of cross-order coupling and topology-aware hidden-state dynamics, even without observed edge inputs. Code available at: \url{https://github.com/salahjebali/STORM}.
\end{abstract}

\section{Introduction} 
\label{sec:introduction}
Learning dynamical systems over complex relational domains is a central challenge across science and engineering~\cite{brunton2022data}, with applications in traffic, power grids, water distribution, and neural systems~\cite{battiston2021physics}. In these settings, topology shapes signal evolution over time~\cite{majhi2022dynamics}: traffic congestion propagates along roads, power flows follow conservation laws over 
transmission lines, and neural activity synchronizes across cortical regions.

One approach to learn from relational time series is to treat all variables as a multivariate sequence and model temporal dependencies with recurrent~\cite{hochreiter1997long, beck2024xlstm} or attention-based architectures~\cite{vaswani2017attention, liu2023itransformer}. While these models can learn cross-variable dependencies, they do not explicitly exploit the underlying structure, potentially increasing sample and computational demands as the system grows~\cite{jin2024survey}. On the other hand, temporal graph neural networks represent this structure as a graph and incorporate graph convolutions or diffusion operators into recurrent or attentional architectures~\cite{jin2024survey, sabbaqi2023graph}, imposing a graph-based inductive bias. However, standard graph-based temporal models are typically limited to pairwise relations and node-valued signals. Nevertheless, many physical and engineered systems, including brain, hydraulic, and traffic networks, involve quantities and interactions across nodes, edges, and higher-order groups, whose structure can shape the resulting dynamics~\cite{battiston2021physics, majhi2022dynamics, coletta2016topologically}.

A natural way to overcome these limitations is to model the domain with higher-order combinatorial structures such as simplicial complexes, cell complexes or hypergraphs, and leverage their associated inductive biases~\cite{papamarkou2024position}. We focus on simplicial complexes, whose closure property and boundary operators provide a consistent hierarchy across simplex orders, while Hodge Laplacians define order-specific convolutional operators~\cite{isufi2025topological}. This structure enables signals to be represented and processed jointly across multiple simplex orders. We consider forecasting over a fixed simplicial complex with signals available at multiple simplex orders.

\textbf{Related works.} Recently, a growing body of work has begun to 
address the problem of learning from time-evolving signals on simplicial
complexes. Topological summaries built via simplicial persistent homology 
have been used to condition a GRU for 
forecasting~\cite{chen2022time}. A related approach enriches node features 
with edge and triangle information via Hodge Laplacians before a node-level
recurrence~\cite{chen2023higher}. Simplicial convolutions have been applied 
to signals as preprocessing before a recurrent
encoder~\cite{mitchell2024topological}, separating spatial aggregation from
temporal modeling. Hodge-Laplacian filtering has been shown to couple 
simplex orders effectively for learning PDE 
dynamics~\cite{choi2024snn}. Finally, simplicial convolutional filters 
have been embedded into a vector autoregressive
framework~\cite{krishnan2024simplicial}, extending classical linear
time-series models to simplicial complexes. For a detailed discussion, 
see Appendix~\ref{app:related_work_extended}.

\textbf{Motivation.}
Existing methods for topological time series either summarize topology before recurrence~\cite{chen2022time}, apply simplicial networks as preprocessing~\cite{mitchell2024topological}, or rely on linear autoregressive dynamics~\cite{krishnan2024simplicial}. What is missing is a nonlinear gated recurrent model whose memory update is directly shaped by simplicial operators across simplex orders. By embedding simplicial filters inside the gates, STORM lets topology control what information is written, retained, and exposed, rather than only filtering the input to a generic recurrent cell.

\textbf{Contributions.} STORM is the first nonlinear gated recurrent architecture in which simplicial convolutional operators parameterize the recurrent gates, enabling topology-aware memory updates for time series on nodes, edges, and faces.

\begin{itemize}
\item[\textbf{C1.}] \textbf{Architecture.} We introduce STORM, a family of gated recurrent architectures for multi-order signals on simplicial complexes. STORM parameterizes the recurrent gates with simplicial convolutional filters, coupling within-order Hodge diffusion and cross-order boundary interactions at every timestep. We also introduce LightSTORM, a Dirac-operator variant that shares parameters across simplex orders. Both use a continuous-time forget gate supporting per-simplex memory decay. Details are in Section~\ref{sec:method}.

\item[\textbf{C2.}] \textbf{Theory.} We study three properties of STORM.
    These results show that the proposed topology-aware recurrence preserves
    the symmetries of the domain through permutation equivariance, degrades
    gracefully under bounded topology perturbations through stability, and admits a finite-horizon generalization bound whose dependence on the sequence length is characterized directly from the recurrent dynamics.

\item[\textbf{C3.}] \textbf{Experiments.}
We evaluate STORM on four real-world datasets spanning traffic, hydraulic,
and power systems against sequence, graph-based,
and simplicial baselines. In multi-order forecasting, STORM achieves the
strongest medium- and long-horizon performance on the traffic datasets, with
final-step NMSE gains of ${\approx}50\%$ on PeMS-D8 and ${\approx}40\%$ on
PeMS-D4 at $S{=}80$. On PSML, the best STORM and LightSTORM variant outperforms all
baselines at every forecasting horizon, with error reductions
of 34.3\% for STORM at $S{=}20$ and 20.2\% for
LightSTORM at $S{=}60$. In node-only forecasting, STORM and LightSTORM remain
highly competitive with strong spatio-temporal graph models, while LightSTORM
uses substantially fewer parameters. Extensive ablations isolate the effect of
the main architectural components and show that topology-aware recurrent
dynamics are particularly beneficial at long horizons. Controlled topology
perturbation experiments further support the stability behavior predicted by
our analysis.
\end{itemize}
\section{Background}
\label{sec:background}
\begin{figure}[h]
\centering
\includegraphics[width=0.40\columnwidth]{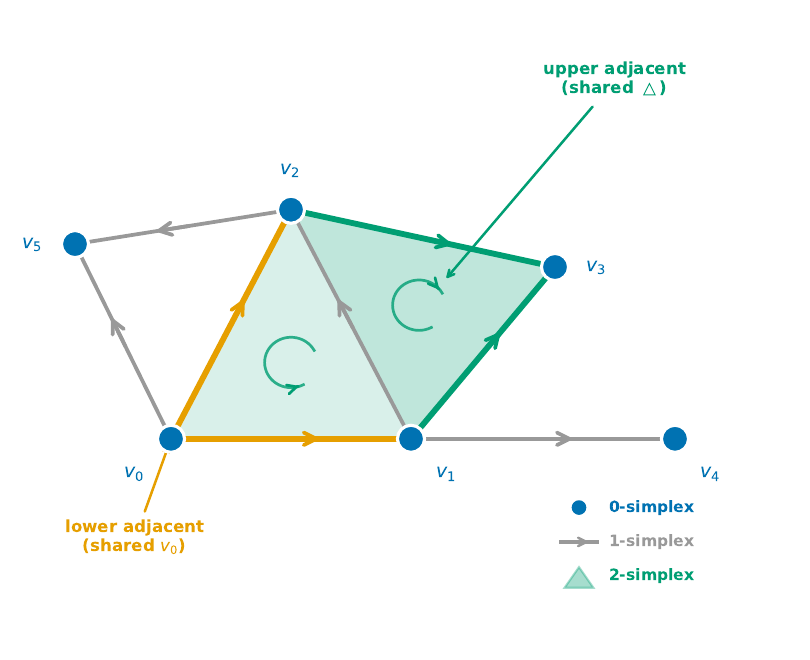}
\caption{A SC of order two. Edges carry fixed orientations 
(arrows) and triangles a fixed winding (circular arrows). Lower adjacency 
(orange): shared node. Upper adjacency (green): shared triangle.}
\label{fig:simplicial-complex}
\end{figure}

Let $\mathcal{V}$ be a finite vertex set. A $k$-simplex is a subset of
$\mathcal{V}$ with cardinality $k+1$. We denote the set of $k$-simplices
in the complex by $\mathcal{S}_k$, with $n_k = |\mathcal{S}_k|$. A 
$(k{-}1)$-face of a $k$-simplex is a subset of it with cardinality $k$;
a $(k{+}1)$-coface is a superset with cardinality 
$k+2$~\cite{barbarossa2020topological}. Two simplices sharing a common 
face are \emph{lower adjacent}; those sharing a common coface are 
\emph{upper adjacent} (Figure~\ref{fig:simplicial-complex}). A simplicial 
complex (SC) $\cK$ of order $K$ is a collection of simplices up to order 
$K$ closed under inclusion. We consider complexes of order two: nodes 
($\mathcal{S}_0$, $n_0$), edges ($\mathcal{S}_1$, $n_1$), and filled 
triangles ($\mathcal{S}_2$, $n_2$), as shown in 
Figure~\ref{fig:simplicial-complex}.
After fixing an orientation for every simplex, the relationships between
adjacent simplex orders are encoded by the oriented boundary incidence
matrices $\mathbf{B}_k \in \mathbb{R}^{n_{k-1} \times n_k}$, with entries
in $\{-1, 0, +1\}$, satisfying
$\mathbf{B}_{k-1}\mathbf{B}_k = \mathbf{0}$. Concretely,
$\mathbf{B}_1 \in \mathbb{R}^{n_0 \times n_1}$ maps each edge to its two
endpoint nodes, while $\mathbf{B}_2 \in \mathbb{R}^{n_1 \times n_2}$ maps
each filled triangle to its three boundary edges, with signs encoding
orientation. From these matrices, we construct the Hodge Laplacians:
\begin{equation}
\mathbf{L}_k^{\downarrow}
= \mathbf{B}_k^\top \mathbf{B}_k,
\qquad
\mathbf{L}_k^{\uparrow}
= \mathbf{B}_{k+1}\mathbf{B}_{k+1}^\top,
\qquad
\mathbf{L}_k
= \mathbf{L}_k^{\downarrow} + \mathbf{L}_k^{\uparrow},
\label{eq:hodge}
\end{equation}
where nonexistent boundary terms are omitted at $k=0$ and $k=K$.
Here, $\mathbf{L}_k^{\downarrow}$ encodes lower adjacencies, whereas
$\mathbf{L}_k^{\uparrow}$ encodes upper adjacencies. At $k=0$,
$\mathbf{L}_0 = \mathbf{L}_0^{\uparrow}$ recovers the standard graph
Laplacian because nodes have no lower-adjacency term. At $k=K$,
$\mathbf{L}_K = \mathbf{L}_K^{\downarrow}$ because the highest-order
simplices have no upper neighbors. At each time $t$, we observe signals 
$\mathbf{X}_t^{(k)} \in \mathbb{R}^{n_k \times d_k}$ on each order; the 
topology $\cK$ is fixed. A simplicial convolutional filter (SCF) at order 
$k$ is a polynomial in the two Laplacians with separate learnable matrix 
coefficients:
\begin{equation}
    g(\mathbf{L}_k^{\downarrow}, \mathbf{L}_k^{\uparrow})\,
    \mathbf{X}_t^{(k)}
    =
    \mathbf{X}_t^{(k)}\boldsymbol{\Theta}_{\mathrm{id}}
    +
    \sum_{p=1}^{P} 
    (\mathbf{L}_k^{\downarrow})^p 
    \mathbf{X}_t^{(k)} \boldsymbol{\Theta}_p^{\downarrow}
    +
    \sum_{p=1}^{P} 
    (\mathbf{L}_k^{\uparrow})^p 
    \mathbf{X}_t^{(k)} \boldsymbol{\Theta}_p^{\uparrow}
    =: \mathbf{Y}_t^{(k)}.
    \label{eq:filter}
\end{equation}
The separate matrix coefficients allow the filter to learn different 
multi-channel transformations for the self, lower-adjacency, and 
upper-adjacency components, rather than tying them through a single 
polynomial in $\mathbf{L}_k$~\cite{yang2022simplicialfilter, 
yang2023convolutional}. Signals can also be 
transferred between adjacent orders via the boundary operators: a signal 
from order $k{-}1$ is lifted to order $k$ as 
$\widetilde{\mathbf{S}}_{\downarrow}^{(k)} = \mathbf{B}_k^\top 
\mathbf{X}_t^{(k-1)}$ and from order $k{+}1$ projected to order $k$ as 
$\widetilde{\mathbf{S}}_{\uparrow}^{(k)} = \mathbf{B}_{k+1} 
\mathbf{X}_t^{(k+1)}$, yielding cross-order inputs processed alongside 
$\mathbf{X}_t^{(k)}$ in Section~\ref{sec:method}. For further background, 
see Appendix~\ref{app:background}.
\section{STORM: Simplicial Topological Recurrent Models}
\label{sec:method}
\begin{figure*}[t]
\centering
\includegraphics[width=\textwidth]{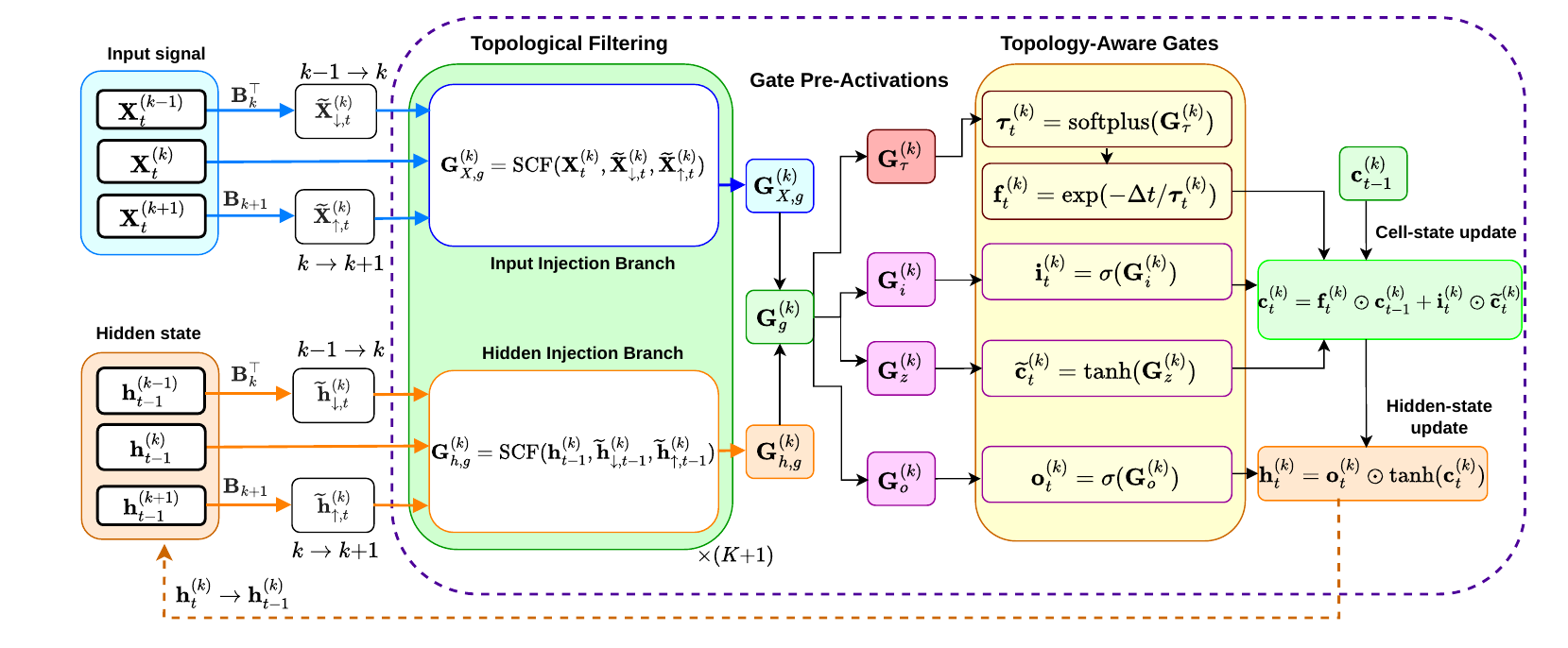}
\caption{STORM architecture for order $k$ at timestep $t$. Parallel SCF
branches process the input and previous hidden state, with cross-order signals
from $k{\pm}1$ injected through boundary operators. The same procedure is applied across all
simplex orders.}
\label{fig:architecture}
\end{figure*}

The Simplicial Topological Recurrent Model (STORM) is a recurrent architecture for time series over a fixed simplicial complex
$\cK$. It jointly learns spatial and temporal dependencies across all
simplex orders by embedding simplicial convolutional filters
inside the recurrent gates. For each order $k$ and timestep $t$, the model
receives $\mathbf{X}_t^{(k)} \in \mathbb{R}^{n_k \times d_k}$, maintains
hidden and cell states
$\mathbf{h}_t^{(k)},\mathbf{c}_t^{(k)} \in \mathbb{R}^{n_k \times H}$, and
produces multi-step predictions through a linear decoder. For each gate
$g$, the pre-activation
$\mathbf{G}_{g,t}^{(k)} \in
\mathbb{R}^{n_k \times H}$
aggregates intra- and cross-order topological information and drives the
recurrent update (Figure~\ref{fig:architecture}).
\phantomsection
\paragraph{STORM}
\label{subsec:cell-update}
The model uses an LSTM-style gated recurrent cell with an exponential forget
gate inspired by xLSTM~\cite{beck2024xlstm}. At each timestep $t$ and
order $k$, an input gate $\mathbf{i}_t^{(k)}$ controls how much new
information is written to the cell state $\mathbf{c}_t^{(k)}$, a forget
gate $\mathbf{f}_t^{(k)}$ controls how much of the previous cell state is
retained, and an output gate $\mathbf{o}_t^{(k)}$ controls what is read out
as the hidden state $\mathbf{h}_t^{(k)}$. The input, candidate, output, and timescale pre-activations,
indexed by $g\in\{i,z,o,\tau\}$, are computed from both the current input
and the previous hidden state by topology-aware SCFs, so that the topology
of $\cK$ directly shapes what is remembered, forgotten, and output.

The gates and cell state are updated as:
\begin{equation}
\mathbf{i}_t^{(k)} = \sigma(\mathbf{G}_{i}^{(k)}), \qquad
\widetilde{\mathbf{c}}_t^{(k)} = \tanh(\mathbf{G}_{z}^{(k)}), \qquad
\mathbf{o}_t^{(k)} = \sigma(\mathbf{G}_{o}^{(k)}),
\label{eq:gates}
\end{equation}
\begin{equation}
\mathbf{c}_t^{(k)}
=
\mathbf{f}_t^{(k)} \odot \mathbf{c}_{t-1}^{(k)}
+
\mathbf{i}_t^{(k)} \odot \widetilde{\mathbf{c}}_t^{(k)},
\qquad
\mathbf{h}_t^{(k)}
=
\mathbf{o}_t^{(k)} \odot \tanh(\mathbf{c}_t^{(k)}),
\label{eq:state-update}
\end{equation}
with $\sigma$ the sigmoid function, $\odot$ the elementwise
multiplication, and all gates and states in
$\mathbb{R}^{n_k \times H}$. Since signals may evolve at different rates across orders and
across simplices within the same order, we replace the standard forget gate
with a parameterization that gives each simplex and hidden channel its own
memory timescale.
We define the forget gate as
\begin{equation}
[\mathbf{f}_t^{(k)}]_{ij}
=
\exp\!\left(
-\Delta t / [\boldsymbol{\tau}_t^{(k)}]_{ij}
\right),
\qquad
\boldsymbol{\tau}_t^{(k)}
=
\operatorname{clamp}\!\left(
\operatorname{softplus}(\mathbf{G}_{\tau,t}^{(k)}),
\tau_{\min},\tau_{\max}
\right),
\label{eq:forget}
\end{equation}
where $\boldsymbol{\tau}_t^{(k)}$ is the learnable timescale,
$\mathrm{softplus}(x)=\log(1+e^x)$ ensures positivity, and $\Delta t>0$
is the time interval between consecutive observations. This parameterization
is motivated by exponential memory decay: a simplex with a small timescale
forgets quickly, while one with a large timescale retains information over
longer horizons. The gate pre-activations $\mathbf{G}_g^{(k)}$ are computed by an SCF on the
fixed simplicial complex $\cK$~\cite{yang2022simplicial,
yang2023convolutional}, augmented with boundary-based cross-order injections.
This introduces the topological inductive bias inside the recurrent
gates: the Hodge Laplacians encode lower and upper adjacencies within each
order, while the boundary operators inject information from neighboring
orders. The filter weight matrices are independent of $n_k$, so the
parameter count does not grow with the complex size. No pointwise
nonlinearity is applied in the filter, as they are handled by
the recurrent gates. Using the cross-order projections from Section~\ref{sec:background}, at time
$t$, we obtain the input-branch contribution $\mathbf{G}_{X,g}^{(k)}$ as:
\begin{equation}
\resizebox{\linewidth}{!}{$\displaystyle
\mathbf{X}_t^{(k)}\mathbf{\Theta}_{g,\mathrm{id}}^{(k)}
+
\underbrace{\sum_{p=1}^{P}(\mathbf{L}_{k}^{\downarrow})^p
\mathbf{X}_t^{(k)}\mathbf{\Theta}_{g,\downarrow,p}^{(k)}
+\sum_{p=1}^{P}(\mathbf{L}_{k}^{\uparrow})^p
\mathbf{X}_t^{(k)}\mathbf{\Theta}_{g,\uparrow,p}^{(k)}}_{\text{intra-order Hodge filtering}}
+
\underbrace{\sum_{p=0}^{P}(\mathbf{L}_{k}^{\downarrow})^p
\widetilde{\mathbf{X}}_{t,\downarrow}^{(k)}
\mathbf{\Theta}_{g,\mathrm{inj},\downarrow,p}^{(k)}
+\sum_{p=0}^{P}(\mathbf{L}_{k}^{\uparrow})^p
\widetilde{\mathbf{X}}_{t,\uparrow}^{(k)}
\mathbf{\Theta}_{g,\mathrm{inj},\uparrow,p}^{(k)}}_{\text{cross-order injection}}
$}
\label{eq:sccnn}
\end{equation}
where $P$ is the polynomial degree, 
$\widetilde{\mathbf{X}}_{t,\downarrow}^{(k)}$ and
$\widetilde{\mathbf{X}}_{t,\uparrow}^{(k)}$ are the projected signals from
neighboring orders, and the matrices $\mathbf{\Theta}^{(k)}$ are learnable
coefficients specific to gate $g$, branch, and order $k$. The hidden-branch
pre-activation $\mathbf{G}_{h,g}^{(k)}$ is obtained analogously by replacing
$\mathbf{X}_t^{k}$ with $\mathbf{h}_{t-1}^{k}$ in~\eqref{eq:sccnn} and using
hidden-branch coefficients. The full pre-activation for gate $g$ at order $k$ and time $t$ is: 
\begin{equation}
\mathbf{G}_{g}^{(k)}
=
\mathbf{G}_{X,g}^{(k)}
+
\mathbf{G}_{h,g}^{(k)}
+
\mathbf{1}_{n_k}(\mathbf{b}_g^{(k)})^\top,
\label{eq:gate-preact}
\end{equation}
where $\mathbf{b}_g^{(k)} \in \mathbb{R}^H$ is a learnable bias. For the
hidden branch, all coefficient matrices have size $H\times H$. For the input
branch, the coefficient matrices map from the feature dimension of the
corresponding source order to $H$: intra-order terms use $d_k\times H$,
lower-injection terms use $d_{k-1}\times H$, and upper-injection terms use
$d_{k+1}\times H$, with nonexistent neighboring orders omitted. As a design choice, STORM supports three configurations for cross-order
coupling: \emph{input}, where the injection terms in~\eqref{eq:sccnn} are
active only in the $\mathbf{X}_t$ branch; \emph{hidden}, where they are active
only in the $\mathbf{h}_{t-1}$ branch; and \emph{both}, where they are active
in both branches. In all configurations, both branches contribute
to~\eqref{eq:gate-preact}. This flexibility allows us to study the relative
contribution of visible and latent cross-order interactions independently.
\phantomsection
\paragraph{LightSTORM}
\label{subsec:lightstorm}
The SCF in~\eqref{eq:sccnn} uses separate weight matrices for each order
$k$, so the parameter count grows linearly with $K{+}1$. LightSTORM reduces
this cost by replacing the per-order SCFs with a shared polynomial filter in
the Dirac operator $\mathbf{D}$, which couples signals across simplex orders
through boundary-based lower and upper components~\cite{battiloro2024generalized}.
At time $t$, after mapping each order to the hidden dimension when needed, 
we stack the order-wise input signals along the simplex dimension into
$\mathbf{X}\in\mathbb{R}^{N\times H}$, where $N=\sum_k n_k$. The
hidden states are stacked also into
$\mathbf{h}\in\mathbb{R}^{N\times H}$. The LightSTORM input-branch
contribution for gate $g$ is
\begin{equation}
\mathbf{G}_{X,g}
=
\mathbf{X}\mathbf{\Theta}_{g,0}
+
\sum_{p=1}^{J}(\mathbf{D}^{(d)})^p\mathbf{X}
\mathbf{\Theta}_{g,p}^{(d)}
+
\sum_{p=1}^{J}(\mathbf{D}^{(u)})^p\mathbf{X}
\mathbf{\Theta}_{g,p}^{(u)} ,
\label{eq:dirac}
\end{equation}
where $\mathbf{D}^{(d)}$ and $\mathbf{D}^{(u)}$ are the downward and upward
Dirac components. The hidden-branch contribution $\mathbf{G}_{h,g}$ is
obtained analogously by replacing $\mathbf{X}$ with $\mathbf{h}$ and
using hidden-branch coefficients. For each branch, the coefficients
$\mathbf{\Theta}_{g,0}$,
$\mathbf{\Theta}_{g,p}^{(d)}$, and
$\mathbf{\Theta}_{g,p}^{(u)} \in \mathbb{R}^{H\times H}$
are shared across simplex orders. The identity term uses $\mathbf{\Theta}_{g,0}$, while separate coefficients are used for the
nonzero powers of the downward and upward Dirac components. The output is
then partitioned into order-$k$ blocks and used in~\eqref{eq:gate-preact}. For the hidden-state filters, parameter sharing reduces the trainable filter count from $\mathcal{O}((K{+}1)G(4P{+}3)H^2)$ to $\mathcal{O}(G(2J{+}1)H^2)$. Further details are given in Appendix~\ref{app:lightstorm}.

A detailed complexity analysis of STORM and LightSTORM is provided in Appendix~\ref{app:complexity}.
\section{Theoretical Analysis}
\label{sec:analysis}
We provide a theoretical characterization of STORM, focusing on permutation equivariance, stability to bounded topology perturbations, and finite-horizon Rademacher-complexity generalization bound with explicit dependence on the sequence length. Proofs are provided in Appendix~\ref{app:theory}.

\textbf{Equivariance.}
Since STORM learns from the topology of $\cK$, its predictions should depend 
on the connectivity structure and not on the arbitrary way simplices are 
labeled. We formalize this property through permutation equivariance.

\begin{proposition}[Permutation equivariance]
\label{prop:perm-equiv}
For each order $k$, let $\mathbf{P}_k \in \{0,1\}^{n_k \times n_k}$ be a 
permutation matrix. Define the permuted complex by 
$\mathbf{B}_k' = \mathbf{P}_{k-1}\mathbf{B}_k\mathbf{P}_k^\top$, permuted 
inputs by $\mathbf{X}_t^{(k)\prime} = \mathbf{P}_k \mathbf{X}_t^{(k)}$, 
and permuted initial states analogously. Then for all $t \geq 0$ and 
$k \in \{0,\dots,K\}$:
\[
\mathbf{h}_t^{(k)\prime} = \mathbf{P}_k\,\mathbf{h}_t^{(k)}, \qquad
\mathbf{c}_t^{(k)\prime} = \mathbf{P}_k\,\mathbf{c}_t^{(k)}.
\]
\end{proposition}

Proposition~\ref{prop:perm-equiv} shows that STORM is equivariant to simplex relabeling, and therefore does not depend on the chosen labeling of the complex. Its orientation sensitivity is discussed in Appendix~\ref{app:orientation}.

\textbf{Stability Under Topology Perturbations.}
A model is stable if small changes in its input domain produce proportionally small changes in its output. Since the topology $\cK$ may be noisy or estimated from data, the corresponding Hodge Laplacians and boundary operators may be perturbed. We show that STORM remains stable under such admissible perturbations.

Given a fixed oriented simplicial complex $\cK$, consider a small admissible perturbation of its weighted operators. The perturbed operators preserve the simplex sets, orientations, and boundary sparsity pattern, while the nonzero incidence weights are slightly perturbed:
\[
\widehat{\mathbf B}_k
=
\mathbf B_k+\Delta\mathbf B_k,
\qquad
\operatorname{supp}(\Delta\mathbf B_k)
\subseteq
\operatorname{supp}(\mathbf B_k),
\qquad
\opnorm{\Delta\mathbf B_k}
\le
\eta r_k,
\]
and the induced Hodge Laplacians satisfy relative perturbation bounds of
order $\eta$.

We use the following assumptions, stated in Appendix~\ref{app:stability}:\textbf{~\ref{ass:small}} bounds the perturbation size $\eta$;
\textbf{~\ref{ass:R-bounded}} bounds the boundary-operator norms; \textbf{~\ref{ass:scf}} requires finite-degree SCFs with finite
coefficients;\textbf{~\ref{ass:lipschitz}} requires Lipschitz
nonlinearities; and \textbf{~\ref{ass:inputs-tau}} uniformly bounds the
inputs, time constants, and time steps, with
$0<\tau_{\min}\le\boldsymbol{\tau}_t^{(k)}\le\tau_{\max}<\infty$ and
$0<\Delta_{\min}\le\Delta t\le\Delta_{\max}<\infty$. Hence the forget gate
satisfies
$\mathbf f_t^{(k)}\le\gamma:=
\exp(-\Delta_{\min}/\tau_{\max})<1$ entrywise.

For $\lambda>0$, let $d_w$ be the weighted state metric
\[
d_w(S,S')
:=
\max_k\norm{\mathbf h^{(k)}-\mathbf h^{(k)\prime}}_F
+\lambda\max_k\norm{\mathbf c^{(k)}-\mathbf c^{(k)\prime}}_F.
\]
We write $\norm{\cdot}_{\cP}$ for the stacked output norm after a consistent
relabeling of simplices across orders.

\begin{theorem}[General stability of STORM]
\label{thm:stability}
Under Assumptions\textbf{~\ref{ass:small}}--\textbf{\ref{ass:inputs-tau}}, suppose that the
one-step STORM state map is $q$-Lipschitz in the state metric $d_w$, uniformly
along the two trajectories. Then, with identical parameters run on $\cK$ and
$\widehat{\cK}$, for every $t\ge1$,
\[
\norm{\mathbf{Y}_t-\widehat{\mathbf{Y}}_t}_{\cP}
\le
C_{\mathrm{out}}(\kappa\eta+\kappa'\eta^2)
\sum_{s=0}^{t-1}q^s,
\]
where $C_{\mathrm{out}},\kappa,\kappa'\ge0$ are finite and depend only on
the fixed model parameters, reference operators, perturbation radius, chosen
state metric, state dimensions, and input and time bounds. In particular, if $q\le1$, then
\[
\norm{\mathbf{Y}_t-\widehat{\mathbf{Y}}_t}_{\cP}
\le
\mathsf{C}\,t\,\eta+\mathsf{C}'\,t\,\eta^2,
\]
with $\mathsf{C},\mathsf{C}'<\infty$ independent of $t$.
\end{theorem}

Theorem~\ref{thm:stability} shows that the output discrepancy between two
runs of STORM on a fixed topology and a small admissible perturbation of its
weighted operators is
$\mathcal{O}((\eta+\eta^2)\sum_{s=0}^{t-1}q^s)$. When $q\le1$, the bound
grows at most linearly with $t$; when $q<1$, the geometric sum is bounded by
$(1-q)^{-1}$ and the discrepancy is $\mathcal{O}(\eta)$ uniformly in time.

The full proof, a sufficient contraction condition with the resulting BIBO theorem, and a comparison with related graph stability results~\cite{gama2020stability,ruiz2020gated} are given in Appendix~\ref{app:stability}.

\textbf{Generalization Bound.}
We bound the generalization gap for the hypothesis class
$\mathcal{F}_T=\{f_\theta:\theta\in\Theta\}$ using Rademacher
complexity~\cite{mohri2018foundations,bartlett2002rademacher,
shalev2014understanding}. We derive the temporal dependence
from the sensitivity of the STORM recurrence to its state and shared
parameters. Consider $M$ training trajectories
$\{(\mathbf{X}_{1:T}^{(m)},\mathbf{Y}^{*(m)})\}_{m=1}^M$ drawn from
$\mathcal D$. Let
$R(f_\theta):=
\mathbb{E}_{(\mathbf X,\mathbf Y^*)\sim\mathcal D}
[\ell(f_\theta(\mathbf X),\mathbf Y^*)]$
and
$\widehat R_M(f_\theta):=
\frac1M\sum_{m=1}^M
\ell(f_\theta(\mathbf X^{(m)},\mathbf Y^{*(m)}))$
denote the expected and empirical risks. We use the following assumptions, detailed in Appendix~\ref{app:generalization}:
\textbf{~\ref{ass:gen-iid}} assumes the training trajectories are drawn i.i.d.\ from $\mathcal D$;
\textbf{~\ref{ass:gen-input-bounded}} bounds the inputs uniformly;
\textbf{~\ref{ass:gen-loss}} requires the loss to be $L_\ell$-Lipschitz in the prediction and bounded in $[0,B_\ell]$;
\textbf{~\ref{ass:gen-param-class}} assumes a nonempty parameter class $\Theta\subset\mathbb R^d$, fixed independently of the observed sample and with finite Euclidean diameter $D_\Theta$;
\textbf{~\ref{ass:gen-timescale}} assumes $\mathcal S_0=\mathbf0$, $\tau_t^{(k)}\in[\tau_{\min},\tau_{\max}]$ with $0<\tau_{\min}\le\tau_{\max}$, and $\Delta t\in[\Delta_{\min},\Delta_{\max}]$ with $\Delta_{\min}>0$; and
\textbf{~\ref{ass:gen-topology}} assumes the simplicial complex is fixed and finite.

Let $q_\lambda$ bound how much a difference between two recurrent states can
change after one STORM update, and let $L_\Phi$ bound how much one update can
change when the shared recurrent parameters are perturbed. Define
\[
\Psi_T(q_\lambda)
:=
\sum_{j=0}^{T-1}q_\lambda^j,
\qquad
L_T
:=
\sqrt{
A_{\mathrm{out}}^2+
\left[
C_{\mathrm{out}}L_\Phi\Psi_T(q_\lambda)
\right]^2},
\]
where $A_{\mathrm{out}}$ and $C_{\mathrm{out}}$ account for changes in the
output caused by changes in the readout parameters and recurrent state,
respectively.

\begin{theorem}[Finite-horizon generalization bound]
\label{thm:generalization}
Under assumptions \textbf{~\ref{ass:gen-iid}}--\textbf{~\ref{ass:gen-topology}}, there exists a numerical
constant $C>0$ such that, for any $\delta\in(0,1)$, with probability at
least $1-\delta$, uniformly over $\theta\in\Theta$,
\[
R(f_\theta)
\le
\widehat R_M(f_\theta)
+
C L_\ell D_\Theta L_T
\sqrt{\frac{d}{M}}
+
B_\ell
\sqrt{\frac{\log(1/\delta)}{2M}}.
\]
If there exists $\lambda>0$ such that $q_\lambda<1$, then
$\Psi_T(q_\lambda)\le(1-q_\lambda)^{-1}$, and the temporal factor in the
bound is independent of the sequence length $T$.
\end{theorem}

The bound therefore depends on the number of training trajectories $M$, the
size of the parameter class through $D_\Theta\sqrt d$, and the recurrent
sensitivity through $L_T$. The topology affects $L_T$ through the
simplicial operators used in the recurrent filters. The factor
$\Psi_T(q_\lambda)$ describes how the effect of a parameter perturbation can
accumulate over $T$ recurrent steps. If $q_\lambda<1$, this temporal
factor remains bounded independently of $T$. Proof provided in~\ref{app:generalization}.
\section{Numerical Results}
\label{sec:experiments}
We evaluate STORM and LightSTORM on multivariate time-series forecasting over
fixed simplicial complexes. Our main setting jointly forecasts signals across
multiple simplex orders. We use two traffic networks with triangles,
PeMS-D4 and PeMS-D8, one hydraulic network with nodes and edges,
Water~\cite{epanet}, and one power-system network with nodes and edges,
PSML~\cite{zheng2022psml}. For PeMS-D4 and PeMS-D8, we construct fixed clique
complexes from the sensor graphs and lift the observed node-level traffic
signals to edges and triangles; PSML provides native bus voltage-angle and
transmission-line active-power-flow measurements, while Water provides native
node-pressure and edge-flow measurements. Our experiments address three questions: \textbf{RQ1} whether topology-aware
recurrence improves multi-order forecasting, particularly at longer horizons;
\textbf{RQ2} whether STORM and LightSTORM remain competitive when forecasting
nodes only against strong spatio-temporal graph models; and \textbf{RQ3} which
architectural components drive the gains and whether the empirical response
to topology perturbations is consistent with the stability analysis. For multi-order forecasting, we compare against topology-unaware sequence models (LSTM~\cite{hochreiter1997long}, xLSTM~\cite{beck2024xlstm}, iTransformer~\cite{liu2023itransformer}), a graph-based recurrent model
(GCN-xLSTM), and simplicial baselines
(SC-VAR~\cite{krishnan2024simplicial} and
SCRNN~\cite{mitchell2024topological}). For node forecasting, we compare
against DCRNN~\cite{li2018dcrnn}, Graph WaveNet~\cite{wu2019graph},
STID~\cite{shao2022spatial}, and STAEformer~\cite{liu2023spatio}.
We evaluate $S\in\{5,10,20,40,60,80\}$ horizons using final-step NMSE. Full experimental details and additional results are provided in
Appendix~\ref{app:exp_details} and~\ref{app:further_results}.
\begin{figure*}[h]
\centering
\includegraphics[width=\linewidth]{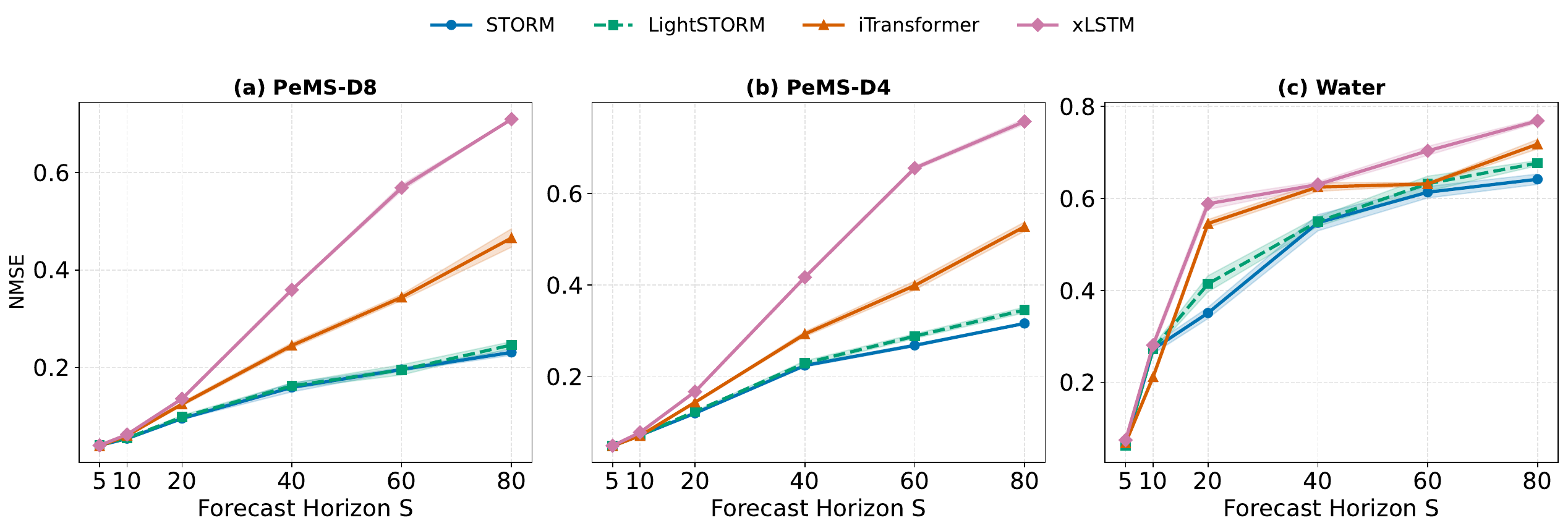}
\caption{NMSE vs.\ forecasting step \(S\) (mean \(\pm\) std, 5 seeds; lower is better). For STORM and LightSTORM, each point shows the best injection variant at the corresponding dataset and horizon.}
\label{fig:main-horizons}
\end{figure*}
\paragraph{Main results.}
Tables~\ref{tab:pems8-main}--\ref{tab:water-main} and Figure~\ref{fig:main-horizons} summarize the main comparison. On PeMS-D4, STORM and LightSTORM outperform all other baselines at every horizon except $S{=}10$, where they rank second. On PeMS-D8, STORM is the best-performing model from $S{=}10$ onward, with its gain over the strongest baseline increasing with the forecasting horizon and reaching $50.4\%$ at $S{=}80$. The simplicial baselines SC-VAR and SCRNN remain less accurate, suggesting that the use of simplicial structure alone does not explain these gains and that incorporating topological operators directly into the recurrent memory updates plays an important role. The benefit of topology-aware recurrence is therefore strongly horizon-dependent: differences are modest at short horizons but become much larger as the forecasting horizon increases. On PSML, the best STORM and LightSTORM variant outperforms all baselines at every horizon, with gains of 34.3\% at $S{=}20$ and 15.6\% at $S{=}80$. These results further support the benefits of topology-aware recurrence on native node--edge signals. On Water, the results are more mixed: iTransformer is stronger at short horizons, while STORM performs best from $S{=}20$ onward. LightSTORM retains much of STORM's performance on the traffic datasets with fewer parameters, while scaling iTransformer does not close the long-horizon gap (Appendix~\ref{app:capacity_itransformer}).
\begin{table}[h!]
\centering
\caption{NMSE (lower is better) at forecast step $S$ on PeMS-D8
(mean $\pm$ std, 5 seeds).
\textbf{Bold}: best overall. \underline{Underline}: second best.
Last row: \textcolor{gainblue}{blue}/\textcolor{lossred}{red} =
gain/loss of our best vs.\ best baseline (\%).}
\label{tab:pems8-main}
\resizebox{\columnwidth}{!}{%
\begin{tabular}{lcccccc}
\toprule
\textbf{Model} & $S{=}5$ & $S{=}10$ & $S{=}20$ & $S{=}40$ & $S{=}60$ & $S{=}80$ \\
\midrule
\textbf{STORM} (both)
  & 0.0404 {\small$\pm$ 0.0005}
  & \textbf{0.0541} {\small$\pm$ 0.0007}
  & \underline{0.0963} {\small$\pm$ 0.0004}
  & \underline{0.1596} {\small$\pm$ 0.0041}
  & \underline{0.1959} {\small$\pm$ 0.0033}
  & \textbf{0.2310} {\small$\pm$ 0.0059} \\
\textbf{STORM} (hidden)
  & 0.0402 {\small$\pm$ 0.0005}
  & 0.0560 {\small$\pm$ 0.0004}
  & \textbf{0.0953} {\small$\pm$ 0.0019}
  & \textbf{0.1592} {\small$\pm$ 0.0093}
  & 0.2008 {\small$\pm$ 0.0065}
  & \underline{0.2370} {\small$\pm$ 0.0125} \\
\textbf{LightSTORM} (both)
  & 0.0403 {\small$\pm$ 0.0003}
  & 0.0558 {\small$\pm$ 0.0006}
  & 0.0982 {\small$\pm$ 0.0037}
  & 0.1652 {\small$\pm$ 0.0037}
  & \textbf{0.1951} {\small$\pm$ 0.0105}
  & 0.2462 {\small$\pm$ 0.0067} \\
\textbf{LightSTORM} (hidden)
  & 0.0403 {\small$\pm$ 0.0004}
  & \underline{0.0552} {\small$\pm$ 0.0008}
  & 0.0983 {\small$\pm$ 0.0029}
  & 0.1624 {\small$\pm$ 0.0055}
  & 0.2063 {\small$\pm$ 0.0090}
  & 0.2511 {\small$\pm$ 0.0177} \\
\midrule
iTransformer
  & \textbf{0.0388} {\small$\pm$ 0.0001}
  & 0.0604 {\small$\pm$ 0.0005}
  & 0.1248 {\small$\pm$ 0.0038}
  & 0.2451 {\small$\pm$ 0.0055}
  & 0.3439 {\small$\pm$ 0.0062}
  & 0.4656 {\small$\pm$ 0.0188} \\
xLSTM 
  & 0.0403 {\small$\pm$ 0.0003}
  & 0.0625 {\small$\pm$ 0.0006}
  & 0.1359 {\small$\pm$ 0.0022}
  & 0.3593 {\small$\pm$ 0.0016}
  & 0.5687 {\small$\pm$ 0.0065}
  & 0.7092 {\small$\pm$ 0.0009} \\
LSTM
  & \underline{0.0392} {\small$\pm$ 0.0004}
  & 0.0622 {\small$\pm$ 0.0009}
  & 0.1373 {\small$\pm$ 0.0007}
  & 0.3616 {\small$\pm$ 0.0085}
  & 0.5640 {\small$\pm$ 0.0064}
  & 0.6958 {\small$\pm$ 0.0066} \\
GCN-xLSTM
  & 0.0404 {\small$\pm$ 0.0002}
  & 0.0622 {\small$\pm$ 0.0006}
  & 0.1333 {\small$\pm$ 0.0029}
  & 0.2909 {\small$\pm$ 0.0064}
  & 0.4427 {\small$\pm$ 0.0053}
  & 0.5623 {\small$\pm$ 0.0092} \\
SC-VAR
  & 0.0508 {\small$\pm$ 0.0002}
  & 0.0966 {\small$\pm$ 0.0007}
  & 0.2407 {\small$\pm$ 0.0003}
  & 0.5675 {\small$\pm$ 0.0004}
  & 0.7904 {\small$\pm$ 0.0001}
  & 0.8934 {\small$\pm$ 0.0007} \\
SCRNN
  & 0.8706 {\small$\pm$ 0.0004}
  & 0.8726 {\small$\pm$ 0.0003}
  & 0.8753 {\small$\pm$ 0.0006}
  & 0.8817 {\small$\pm$ 0.0060}
  & 0.8820 {\small$\pm$ 0.0033}
  & 0.8856 {\small$\pm$ 0.0020} \\
\midrule
\textit{Gain vs.\ best baseline}
  & \textcolor{lossred}{$-$3.6\%}
  & \textcolor{gainblue}{$+$10.4\%}
  & \textcolor{gainblue}{$+$23.6\%}
  & \textcolor{gainblue}{$+$35.0\%}
  & \textcolor{gainblue}{$+$43.3\%}
  & \textcolor{gainblue}{$+$50.4\%} \\
\bottomrule
\end{tabular}%
}
\end{table}
\begin{table}[h!]
\centering
\caption{NMSE (lower is better) at forecast step $S$ on PeMS-D4
(mean $\pm$ std, 5 seeds).
\textbf{Bold}: best overall. \underline{Underline}: second best.
Last row: \textcolor{gainblue}{blue}/\textcolor{lossred}{red} =
gain/loss of our best vs.\ best baseline (\%).}
\label{tab:pems4-main}
\resizebox{\columnwidth}{!}{%
\begin{tabular}{lcccccc}
\toprule
\textbf{Model} & $S{=}5$ & $S{=}10$ & $S{=}20$ & $S{=}40$ & $S{=}60$ & $S{=}80$ \\
\midrule
\textbf{STORM} (both)
  & 0.0495 {\small$\pm$ 0.0002}
  & \underline{0.0725} {\small$\pm$ 0.0004}
  & \underline{0.1214} {\small$\pm$ 0.0013}
  & \textbf{0.2247} {\small$\pm$ 0.0033}
  & \textbf{0.2686} {\small$\pm$ 0.0031}
  & \textbf{0.3164} {\small$\pm$ 0.0017} \\
\textbf{STORM} (hidden)
  & \underline{0.0494} {\small$\pm$ 0.0003}
  & 0.0728 {\small$\pm$ 0.0008}
  & \textbf{0.1206} {\small$\pm$ 0.0020}
  & \underline{0.2259} {\small$\pm$ 0.0006}
  & \underline{0.2759} {\small$\pm$ 0.0077}
  & \underline{0.3287} {\small$\pm$ 0.0179} \\
\textbf{LightSTORM} (both)
  & 0.0494 {\small$\pm$ 0.0004}
  & 0.0735 {\small$\pm$ 0.0005}
  & 0.1244 {\small$\pm$ 0.0008}
  & 0.2297 {\small$\pm$ 0.0051}
  & 0.2886 {\small$\pm$ 0.0051}
  & 0.3458 {\small$\pm$ 0.0061} \\
\textbf{LightSTORM} (hidden)
  & \textbf{0.0491} {\small$\pm$ 0.0002}
  & 0.0729 {\small$\pm$ 0.0009}
  & 0.1253 {\small$\pm$ 0.0023}
  & 0.2449 {\small$\pm$ 0.0069}
  & 0.3093 {\small$\pm$ 0.0133}
  & 0.3626 {\small$\pm$ 0.0074} \\
\midrule
iTransformer
  & \underline{0.0494} {\small$\pm$ 0.0001}
  & \textbf{0.0715} {\small$\pm$ 0.0005}
  & 0.1444 {\small$\pm$ 0.0012}
  & 0.2933 {\small$\pm$ 0.0054}
  & 0.3991 {\small$\pm$ 0.0097}
  & 0.5274 {\small$\pm$ 0.0100} \\
xLSTM 
  & 0.0498 {\small$\pm$ 0.0002}
  & 0.0788 {\small$\pm$ 0.0005}
  & 0.1676 {\small$\pm$ 0.0014}
  & 0.4170 {\small$\pm$ 0.0015}
  & 0.6550 {\small$\pm$ 0.0042}
  & 0.7567 {\small$\pm$ 0.0060} \\
LSTM
  & 0.0499 {\small$\pm$ 0.0002}
  & 0.0789 {\small$\pm$ 0.0004}
  & 0.1690 {\small$\pm$ 0.0005}
  & 0.4202 {\small$\pm$ 0.0036}
  & 0.6500 {\small$\pm$ 0.0052}
  & 0.7589 {\small$\pm$ 0.0044} \\
GCN-xLSTM
  & 0.0495 {\small$\pm$ 0.0004}
  & 0.0779 {\small$\pm$ 0.0004}
  & 0.1573 {\small$\pm$ 0.0012}
  & 0.3641 {\small$\pm$ 0.0022}
  & 0.5420 {\small$\pm$ 0.0043}
  & 0.6453 {\small$\pm$ 0.0077} \\
SC-VAR
  & 0.0623 {\small$\pm$ 0.0004}
  & 0.1173 {\small$\pm$ 0.0009}
  & 0.2717 {\small$\pm$ 0.0005}
  & 0.6046 {\small$\pm$ 0.0004}
  & 0.8303 {\small$\pm$ 0.0002}
  & 0.9339 {\small$\pm$ 0.0004} \\
SCRNN
  & 0.8036 {\small$\pm$ 0.0002}
  & 0.8057 {\small$\pm$ 0.0012}
  & 0.8137 {\small$\pm$ 0.0010}
  & 0.8187 {\small$\pm$ 0.0023}
  & 0.8151 {\small$\pm$ 0.0013}
  & 0.8257 {\small$\pm$ 0.0011} \\
\midrule
\textit{Gain vs.\ best baseline}
  & \textcolor{gainblue}{$+$0.6\%}
  & \textcolor{lossred}{$-$1.4\%}
  & \textcolor{gainblue}{$+$16.5\%}
  & \textcolor{gainblue}{$+$23.4\%}
  & \textcolor{gainblue}{$+$32.7\%}
  & \textcolor{gainblue}{$+$40.0\%} \\
\bottomrule
\end{tabular}%
}
\end{table}
\begin{table}[h!]
\centering
\caption{NMSE (lower is better) at forecast step $S$ on PSML (mean $\pm$ std, 5 seeds).
\textbf{Bold}: best overall. \underline{Underline}: second best.
Last row: \textcolor{gainblue}{blue}/\textcolor{lossred}{red} =
gain/loss of our best vs.\ best baseline (\%).}
\label{tab:psml-main}
\resizebox{\columnwidth}{!}{%
\begin{tabular}{lcccccc}
\toprule
\textbf{Model} & $S{=}5$ & $S{=}10$ & $S{=}20$ & $S{=}40$ & $S{=}60$ & $S{=}80$ \\
\midrule
\textbf{STORM} (both)
  & \underline{0.00045} {\small$\pm$ 0.00006}
  & \underline{0.00116} {\small$\pm$ 0.00008}
  & \textbf{0.00330} {\small$\pm$ 0.00028}
  & \textbf{0.01216} {\small$\pm$ 0.00204}
  & 0.01694 {\small$\pm$ 0.00146}
  & 0.01573 {\small$\pm$ 0.00191} \\
\textbf{STORM} (hidden)
  & \textbf{0.00043} {\small$\pm$ 0.00006}
  & \textbf{0.00114} {\small$\pm$ 0.00015}
  & \underline{0.00336} {\small$\pm$ 0.00051}
  & 0.01290 {\small$\pm$ 0.00167}
  & \underline{0.01597} {\small$\pm$ 0.00078}
  & \textbf{0.01539} {\small$\pm$ 0.00190} \\
\textbf{LightSTORM} (both)
  & 0.00046 {\small$\pm$ 0.00001}
  & 0.00129 {\small$\pm$ 0.00022}
  & 0.00393 {\small$\pm$ 0.00043}
  & 0.01302 {\small$\pm$ 0.00234}
  & 0.01621 {\small$\pm$ 0.00183}
  & 0.01564 {\small$\pm$ 0.00201} \\
\textbf{LightSTORM} (hidden)
  & 0.00049 {\small$\pm$ 0.00006}
  & 0.00129 {\small$\pm$ 0.00012}
  & 0.00397 {\small$\pm$ 0.00029}
  & \underline{0.01287} {\small$\pm$ 0.00159}
  & \textbf{0.01592} {\small$\pm$ 0.00173}
  & \underline{0.01554} {\small$\pm$ 0.00091} \\
\midrule
iTransformer
  & 0.00050 {\small$\pm$ 0.00004}
  & 0.00128 {\small$\pm$ 0.00011}
  & 0.00502 {\small$\pm$ 0.00028}
  & 0.01767 {\small$\pm$ 0.00057}
  & 0.02472 {\small$\pm$ 0.00172}
  & 0.02575 {\small$\pm$ 0.00108} \\
xLSTM
  & 0.00069 {\small$\pm$ 0.00005}
  & 0.00218 {\small$\pm$ 0.00012}
  & 0.00808 {\small$\pm$ 0.00022}
  & 0.02638 {\small$\pm$ 0.00197}
  & 0.03144 {\small$\pm$ 0.00094}
  & 0.02957 {\small$\pm$ 0.00383} \\
LSTM
  & 0.00070 {\small$\pm$ 0.00005}
  & 0.00221 {\small$\pm$ 0.00006}
  & 0.00667 {\small$\pm$ 0.00056}
  & 0.02048 {\small$\pm$ 0.00080}
  & 0.02749 {\small$\pm$ 0.00051}
  & 0.02394 {\small$\pm$ 0.00110} \\
GCN-xLSTM
  & 0.00070 {\small$\pm$ 0.00011}
  & 0.00177 {\small$\pm$ 0.00017}
  & 0.00686 {\small$\pm$ 0.00094}
  & 0.01831 {\small$\pm$ 0.00163}
  & 0.01994 {\small$\pm$ 0.00145}
  & 0.01823 {\small$\pm$ 0.00167} \\
SC-VAR
  & 0.00185 {\small$\pm$ 0.00008}
  & 0.00499 {\small$\pm$ 0.00019}
  & 0.01459 {\small$\pm$ 0.00017}
  & 0.03663 {\small$\pm$ 0.00021}
  & 0.05169 {\small$\pm$ 0.00014}
  & 0.05395 {\small$\pm$ 0.00015} \\
SCRNN
  & 0.00108 {\small$\pm$ 0.00015}
  & 0.00261 {\small$\pm$ 0.00064}
  & 0.00555 {\small$\pm$ 0.00085}
  & 0.01457 {\small$\pm$ 0.00126}
  & 0.02027 {\small$\pm$ 0.00139}
  & 0.02378 {\small$\pm$ 0.00289} \\
\midrule
\textit{Gain vs.\ best baseline}
  & \textcolor{gainblue}{$+$14.0\%}
  & \textcolor{gainblue}{$+$10.9\%}
  & \textcolor{gainblue}{$+$34.3\%}
  & \textcolor{gainblue}{$+$16.5\%}
  & \textcolor{gainblue}{$+$20.2\%}
  & \textcolor{gainblue}{$+$15.6\%} \\
\bottomrule
\end{tabular}%
}
\end{table}
\begin{table}[h!]
\centering
\caption{NMSE (lower is better) at forecast step $S$ on Water (mean $\pm$ std, 5 seeds).
\textbf{Bold}: best overall. \underline{Underline}: second best.
Last row: \textcolor{gainblue}{blue}/\textcolor{lossred}{red} =
gain/loss of our best vs.\ best baseline (\%).}
\label{tab:water-main}
\resizebox{\columnwidth}{!}{%
\begin{tabular}{lcccccc}
\toprule
\textbf{Model} & $S{=}5$ & $S{=}10$ & $S{=}20$ & $S{=}40$ & $S{=}60$ & $S{=}80$ \\
\midrule
\textbf{STORM} (both)
  & 0.0679 {\small$\pm$ 0.0010}
  & 0.2772 {\small$\pm$ 0.0035}
  & \underline{0.3519} {\small$\pm$ 0.0144}
  & 0.5517 {\small$\pm$ 0.0143}
  & \textbf{0.6135} {\small$\pm$ 0.0125}
  & \textbf{0.6417} {\small$\pm$ 0.0113} \\
\textbf{STORM} (hidden)
  & \textbf{0.0655} {\small$\pm$ 0.0027}
  & 0.2720 {\small$\pm$ 0.0098}
  & \textbf{0.3509} {\small$\pm$ 0.0122}
  & \textbf{0.5471} {\small$\pm$ 0.0176}
  & \underline{0.6222} {\small$\pm$ 0.0123}
  & \underline{0.6548} {\small$\pm$ 0.0105} \\
\textbf{LightSTORM} (both)
  & 0.0697 {\small$\pm$ 0.0010}
  & 0.3016 {\small$\pm$ 0.0061}
  & 0.4143 {\small$\pm$ 0.0175}
  & \underline{0.5495} {\small$\pm$ 0.0103}
  & 0.6379 {\small$\pm$ 0.0097}
  & 0.6884 {\small$\pm$ 0.0144} \\
\textbf{LightSTORM} (hidden)
  & 0.0696 {\small$\pm$ 0.0020}
  & 0.3054 {\small$\pm$ 0.0053}
  & 0.4144 {\small$\pm$ 0.0227}
  & 0.5604 {\small$\pm$ 0.0077}
  & 0.6321 {\small$\pm$ 0.0163}
  & 0.6768 {\small$\pm$ 0.0055} \\
\midrule
iTransformer
  & 0.0683 {\small$\pm$ 0.0021}
  & \textbf{0.2118} {\small$\pm$ 0.0075}
  & 0.5455 {\small$\pm$ 0.0085}
  & 0.6249 {\small$\pm$ 0.0095}
  & 0.6315 {\small$\pm$ 0.0033}
  & 0.7180 {\small$\pm$ 0.0104} \\
xLSTM 
  & 0.0745 {\small$\pm$ 0.0018}
  & 0.2809 {\small$\pm$ 0.0088}
  & 0.5884 {\small$\pm$ 0.0123}
  & 0.6303 {\small$\pm$ 0.0060}
  & 0.7035 {\small$\pm$ 0.0098}
  & 0.7687 {\small$\pm$ 0.0046} \\
LSTM
  & \underline{0.0658} {\small$\pm$ 0.0039}
  & \underline{0.2380} {\small$\pm$ 0.0083}
  & 0.5576 {\small$\pm$ 0.0081}
  & 0.5984 {\small$\pm$ 0.0061}
  & 0.6469 {\small$\pm$ 0.0065}
  & 0.7090 {\small$\pm$ 0.0088} \\
GCN-xLSTM
  & 0.0739 {\small$\pm$ 0.0041}
  & 0.3252 {\small$\pm$ 0.0207}
  & 0.5305 {\small$\pm$ 0.0158}
  & 0.5990 {\small$\pm$ 0.0101}
  & 0.6512 {\small$\pm$ 0.0109}
  & 0.7182 {\small$\pm$ 0.0070} \\
SC-VAR
  & 0.2353 {\small$\pm$ 0.0109}
  & 0.5703 {\small$\pm$ 0.0077}
  & 0.8588 {\small$\pm$ 0.0056}
  & 0.8928 {\small$\pm$ 0.0035}
  & 0.7244 {\small$\pm$ 0.0004}
  & 0.9276 {\small$\pm$ 0.0088} \\
SCRNN
  & 0.6467 {\small$\pm$ 0.0035}
  & 0.6617 {\small$\pm$ 0.0047}
  & 0.6577 {\small$\pm$ 0.0074}
  & 0.7245 {\small$\pm$ 0.0249}
  & 0.7266 {\small$\pm$ 0.0308}
  & 0.7644 {\small$\pm$ 0.0297} \\
\midrule
\textit{Gain vs.\ best baseline}
  & \textcolor{gainblue}{$+$0.5\%}
  & \textcolor{lossred}{$-$28.4\%}
  & \textcolor{gainblue}{$+$33.9\%}
  & \textcolor{gainblue}{$+$8.6\%}
  & \textcolor{gainblue}{$+$2.9\%}
  & \textcolor{gainblue}{$+$9.3\%} \\
\bottomrule
\end{tabular}%
}
\end{table}
\paragraph{Node forecasting.} Although STORM is designed to process signals across multiple simplex orders, its formulation is flexible and can be used when predictions are required only at a subset of orders. We therefore also evaluate node-only forecasting to test whether processing higher-order information can benefit node predictions alone. In this setting, higher-order signals are processed internally, while supervision and evaluation are restricted to nodes. We evaluate this setting on PeMS-D4 and PeMS-D8. Table~\ref{tab:iclr-node-main} shows that STORM and LightSTORM remain competitive in the node-only setting. LightSTORM performs particularly well on PeMS-D8, where it is best across most medium and long horizons, while on PeMS-D4 the two models are strongest at short and medium horizons and remain competitive at longer ones. LightSTORM also achieves this with a substantially smaller parameter budget than STAEformer. Overall, these results suggest that the multi-order formulation remains effective even when supervision is restricted to nodes. We also compare joint multi-order forecasting with node predictions from graph-based models followed by deterministic lifting to edges and triangles. The results show that joint multi-order forecasting achieves lower errors, particularly at longer horizons (Appendix~\ref{app:iclr-deterministic-lifting}).

\begin{table*}[h]
\centering
\caption{Node forecasting on PeMS-D4 and PeMS-D8 at representative horizons:
final-step node NMSE (lower is better). \textbf{Bold}: best.
\underline{Underline}: second best.}
\label{tab:iclr-node-main}

\scriptsize
\renewcommand{\arraystretch}{1.02}

\begin{tabular*}{\textwidth}
{@{\extracolsep{\fill}}lcccccccc@{}}
\toprule
\textbf{Model}
& \multicolumn{4}{c}{\textbf{PeMS-D4}}
& \multicolumn{4}{c}{\textbf{PeMS-D8}} \\
\cmidrule(lr){2-5}
\cmidrule(lr){6-9}

& \textbf{Params.}
& $S{=}20$
& $S{=}40$
& $S{=}80$
& \textbf{Params.}
& $S{=}20$
& $S{=}40$
& $S{=}80$ \\
\midrule

STAEformer
& 1.59--2.07M
& 0.1292
& \textbf{0.1709}
& \textbf{0.2196}
& 1.21--1.42M
& 0.1209
& 0.1925
& \textbf{0.1965} \\

Graph WaveNet
& 308--346K
& 0.1494
& 0.2959
& 0.5130
& 305--344K
& 0.1181
& 0.2332
& 0.4346 \\

STID
& 37.0--41.1K
& 0.1427
& 0.2700
& 0.3996
& 32.6--36.8K
& 0.1058
& 0.2053
& 0.3673 \\

DCRNN
& 371K
& 0.1999
& 0.4091
& 0.8598
& 371K
& 0.1395
& 0.3285
& 0.7199 \\

\midrule

\textbf{STORM}
& 18.4--199K
& \underline{0.1258}
& 0.2196
& \underline{0.2859}
& 25.3--194K
& \underline{0.1001}
& \underline{0.1599}
& 0.2283 \\

\textbf{LightSTORM}
& 33.9--65.9K
& \textbf{0.1223}
& \underline{0.2143}
& 0.2885
& 25.7--65.9K
& \textbf{0.0998}
& \textbf{0.1438}
& \underline{0.2007} \\

\bottomrule
\end{tabular*}
\end{table*}
\paragraph{Empirical stability.}
We evaluate Theorem~\ref{thm:stability} by perturbing the weighted boundary
operators of trained STORM models. We consider perturbation noise
$\eta\in\{10^{-4},10^{-3},10^{-2}\}$ while keeping the model parameters,
inputs, and initial states fixed. The results in Table~\ref{tab:iclr-stability-main} show that the discrepancy between clean and perturbed predictions increases approximately linearly with the noise level, while predictive NMSE remains nearly unchanged, consistent with the stability result of Theorem~\ref{thm:stability}. Full experimental details and analysis are reported in Appendix~\ref{app:iclr-stability-experiment}.
\begin{table*}[h]
\centering
\caption{Empirical stability at $S=80$ under increasing topology perturbations
with noise $\eta$. Disc.\ denotes the
output discrepancy between clean and perturbed predictions.}
\label{tab:iclr-stability-main}

\scriptsize
\renewcommand{\arraystretch}{1.05}

\begin{tabular*}{\textwidth}
{@{\extracolsep{\fill}}lccccccc@{}}
\toprule
\textbf{Dataset}
& \textbf{Clean NMSE}
& \multicolumn{2}{c}{$\eta=10^{-4}$}
& \multicolumn{2}{c}{$\eta=10^{-3}$}
& \multicolumn{2}{c}{$\eta=10^{-2}$} \\
\cmidrule(lr){3-4}
\cmidrule(lr){5-6}
\cmidrule(lr){7-8}

&
& \textbf{Disc.} & \textbf{Perturbed NMSE}
& \textbf{Disc.} & \textbf{Perturbed NMSE}
& \textbf{Disc.} & \textbf{Perturbed NMSE} \\
\midrule

PeMS-D4
& 0.310179
& 0.0080 & 0.310173
& 0.0808 & 0.310123
& 0.7922 & 0.310049 \\

PeMS-D8
& 0.237332
& 0.0072 & 0.237327
& 0.0697 & 0.237294
& 0.6872 & 0.237544 \\

Water
& 0.646768
& 0.0017 & 0.646766
& 0.0172 & 0.646748
& 0.1659 & 0.646865 \\

\bottomrule
\end{tabular*}
\end{table*}
\paragraph{Ablation studies.}
Here, we study which components of STORM drive the forecasting gains. Table~\ref{tab:topology-ablation-main} compares full STORM, LightSTORM, intra-order-only and cross-order-only variants, and a topology-free recurrent backbone; full results are reported in Appendix~\ref{app:ablation}. Results show that removing topology substantially degrades long-horizon performance, while cross-order coupling retains a large part of the gain and intra-order-only filtering is weaker. Further ablations show that injecting topology into the hidden state, through hidden or both injection, substantially outperforms input-only injection at long horizons on the traffic datasets, suggesting that cross-order interactions inside the latent recurrent dynamics may be important for long-range forecasting. Additional experiments show that coupled latent edge states improve node forecasting even without observed edge inputs or edge supervision, reducing final-step node NMSE by 36.6\% on PeMS-D4 and 36.2\% on PeMS-D8 compared with graph recurrence. These results further support the role of cross-order coupling within the recurrent states (Appendix~\ref{app:iclr-edge-mechanism}). Increasing the hidden dimension improves performance, but reduced-width STORM variants and LightSTORM remain competitive, indicating that the gains are not explained by recurrent capacity alone.
\begin{table*}[h]
\centering
\caption{Topology ablation: final-step NMSE (lower is better).
\textbf{Bold}: best. \underline{Underline}: second best.}
\label{tab:topology-ablation-main}
\scriptsize
\setlength{\tabcolsep}{3.4pt}
\renewcommand{\arraystretch}{1.05}
\resizebox{\textwidth}{!}{%
\begin{tabular}{llccccccccc}
\toprule
\textbf{Model} & \textbf{Topology}
& \multicolumn{3}{c}{\textbf{PeMS-D8}}
& \multicolumn{3}{c}{\textbf{PeMS-D4}}
& \multicolumn{3}{c}{\textbf{Water}} \\
\cmidrule(lr){3-5}
\cmidrule(lr){6-8}
\cmidrule(lr){9-11}
& 
& $S{=}20$ & $S{=}40$ & $S{=}80$
& $S{=}20$ & $S{=}40$ & $S{=}80$
& $S{=}20$ & $S{=}40$ & $S{=}80$ \\
\midrule
STORM
& Full Hodge + cross-order
& \textbf{0.096} & \textbf{0.160} & \textbf{0.231}
& \textbf{0.121} & \textbf{0.225} & \textbf{0.316}
& \textbf{0.352} & 0.552 & \textbf{0.642} \\

LightSTORM
& Shared Dirac
& \underline{0.098} & \underline{0.165} & \underline{0.246}
& \underline{0.124} & \underline{0.230} & \underline{0.346}
& 0.414 & \underline{0.550} & 0.688 \\

STORM
& Cross-order only
& 0.103 & 0.185 & 0.283
& 0.131 & 0.265 & 0.416
& \underline{0.394} & 0.559 & \underline{0.646} \\

STORM
& Intra-order only
& 0.124 & 0.237 & 0.459
& 0.146 & 0.312 & 0.506
& 0.448 & \textbf{0.533} & 0.655 \\

Recurrent backbone
& None
& 0.141 & 0.366 & 0.697
& 0.169 & 0.420 & 0.755
& 0.558 & 0.598 & 0.709 \\
\bottomrule
\end{tabular}%
}
\end{table*}
\FloatBarrier
\section{Conclusion}
\label{sec:conclusion}
We introduced Simplicial Topological Recurrent Models (STORM), a family of
recurrent architectures for multivariate time series on fixed simplicial
complexes that jointly model spatial and temporal dependencies by embedding
simplicial filters inside recurrent updates. STORM combines within-order
Hodge-Laplacian filtering with cross-order boundary coupling, while LightSTORM
uses shared Dirac-polynomial filters for a parameter-efficient
alternative. We establish permutation equivariance, stability to admissible
topology perturbations, and a finite-horizon Rademacher-complexity
generalization bound. An empirical analysis further supports the
stability behavior predicted by the theory. Across the multi-order forecasting
experiments, STORM achieves the best performance at nearly all evaluated
horizons, with its advantage becoming particularly pronounced at long
horizons. The models are also flexible enough to perform node-only forecasting,
where STORM and LightSTORM remain competitive with strong spatio-temporal graph
models, with LightSTORM using up to roughly two orders of magnitude fewer
parameters than other graph baselines (Table~\ref{tab:iclr-node-main}). Ablations further isolate the contribution of the architectural
components, showing the observed gains are associated with
topology-aware recurrence, with hidden-state coupling becoming particularly
important at long horizons. Additional experiments show that latent edge states improve node forecasting even without observed edge inputs or supervision, while joint multi-order forecasting outperforms node forecasting followed by deterministic lifting.
Together, these methodological and theoretical contributions provide a foundation for learning representations of dynamical signals over higher-order networks and open the way to recurrent topological models for complex systems.

\subsection*{Acknowledgements}
This work was partially supported by the TU Delft AI Labs programme,
NWO OTP GraSPA proposal \#19497, NWO VENI proposal 222.032,
the TU Delft--Shell.ai TKI project, and the SURE-AI Centre
grant \#357482, Research Council of Norway.

\subsection*{AI use statement}
In this work, we have not used generative AI tools for generate synthetic data sets, help develop theoretical models or conceptual frameworks, formulate mathematical claims, provide critical ingredients for proving mathematical claims, assist in the writing of proofs, propose or refine hypotheses, design or provide feedback on research methodology or experiments, implement methods, clean and reformat dataset, or interpret results. Translation and support qualitative and thematic data analysis are not applicable to this work.
Additionally, we used generative AI tools to improve readability and checking the grammar. 
We have reviewed all AI-assisted work, as the text was checked and edited by the authors.
We take responsibility for the final content of this work, including text, claims or artifacts produced with the aid of generative AI.

\bibliography{iclr2027_conference}
\bibliographystyle{iclr2027_conference}

\appendix
\makeatletter
\@addtoreset{theorem}{section}
\@addtoreset{proposition}{section}
\@addtoreset{lemma}{section}
\@addtoreset{corollary}{section}
\@addtoreset{assumption}{section}
\@addtoreset{definition}{section}
\@addtoreset{remark}{section}

\renewcommand{\thetheorem}{\thesection.\arabic{theorem}}
\renewcommand{\theproposition}{\thesection.\arabic{proposition}}
\renewcommand{\thelemma}{\thesection.\arabic{lemma}}
\renewcommand{\thecorollary}{\thesection.\arabic{corollary}}
\renewcommand{\theassumption}{\thesection.\arabic{assumption}}
\renewcommand{\thedefinition}{\thesection.\arabic{definition}}
\renewcommand{\theremark}{\thesection.\arabic{remark}}
\makeatother
\clearpage

\section*{Appendix}
\startcontents[appendix]
\printcontents[appendix]{l}{1}{\setcounter{tocdepth}{2}}
\section{Extended Background}
\label{app:background}

We introduce the topological objects and operators used throughout, defining
the domain, the signals that live on it, and the matrix operators that couple
them.

\subsection{Notation and dimensions}
\label{app:notation-dimensions}

Table~\ref{tab:notation-dimensions} summarizes the main notation and matrix
dimensions used throughout the paper. 

\begin{table}[h!]
\centering
\caption{Main notation and dimensions. Here
\(N=\sum_{k=0}^{K} n_k\), \(H\) is the hidden dimension, \(G=4\) denotes
the number of recurrent gate branches \(\{i,z,o,\tau\}\), where \(z\)
indexes the candidate-cell branch, \(P\) is the STORM polynomial degree,
\(J\) is the LightSTORM Dirac-polynomial degree, and \(S\) is the
forecasting horizon. For cross-order terms, \(\mathbf{U}^{(k)}\) denotes
either the input signal \(\mathbf{X}_t^{(k)}\) or the previous hidden state
\(\mathbf{h}_{t-1}^{(k)}\).}
\label{tab:notation-dimensions}
\scriptsize
\setlength{\tabcolsep}{4pt}
\renewcommand{\arraystretch}{1.08}
\begin{tabular}{lll}
\toprule
\textbf{Symbol} & \textbf{Dimension} & \textbf{Meaning} \\
\midrule
\(\mathcal{S}_k\) & -- & Set of \(k\)-simplices \\
\(n_k\) & -- & Number of \(k\)-simplices, \(n_k=|\mathcal{S}_k|\) \\
\(K\) & -- & Maximum simplex order \\
\(N\) & -- & Total number of simplices, \(N=\sum_{k=0}^{K}n_k\) \\
\(d_k\) & -- & Input feature dimension at order \(k\) \\
\(H\) & -- & Hidden-state dimension \\
\(S\) & -- & Forecasting horizon \\
\midrule
\(\mathbf{X}_t^{(k)}\) & \(n_k\times d_k\) & Input signal at order \(k\) and time \(t\) \\
\(\mathbf{h}_t^{(k)}\) & \(n_k\times H\) & Hidden state at order \(k\) \\
\(\mathbf{c}_t^{(k)}\) & \(n_k\times H\) & Cell state at order \(k\) \\
\(\widetilde{\mathbf{c}}_t^{(k)}\) & \(n_k\times H\) & Candidate cell update from the \(z\)-branch \\
\(\mathbf{i}_t^{(k)},\mathbf{f}_t^{(k)},\mathbf{o}_t^{(k)}\) 
& \(n_k\times H\) & Input, forget, and output gates \\
\(\boldsymbol{\tau}_t^{(k)}\) & \(n_k\times H\) & Learned memory timescales \\
\(\mathbf{G}_{g}^{(k)}\) & \(n_k\times H\) & Gate pre-activation for \(g\in\{i,z,o,\tau\}\) \\
\midrule
\(\mathbf{B}_k\) & \(n_{k-1}\times n_k\) & Boundary incidence matrix from order \(k\) to \(k{-}1\) \\
\(\mathbf{B}_k^\top\) & \(n_k\times n_{k-1}\) & Lifts signals from order \(k{-}1\) to \(k\) \\
\(\mathbf{B}_{k+1}\) & \(n_k\times n_{k+1}\) & Projects signals from order \(k{+}1\) to \(k\) \\
\(\mathbf{L}_k^{\downarrow}\) & \(n_k\times n_k\) & Lower Hodge Laplacian, \(\mathbf{B}_k^\top\mathbf{B}_k\) \\
\(\mathbf{L}_k^{\uparrow}\) & \(n_k\times n_k\) & Upper Hodge Laplacian, \(\mathbf{B}_{k+1}\mathbf{B}_{k+1}^\top\) \\
\(\mathbf{L}_k\) & \(n_k\times n_k\) & Full Hodge Laplacian, \(\mathbf{L}_k^{\downarrow}+\mathbf{L}_k^{\uparrow}\) \\
\(\mathbf{D},\mathbf{D}^{(d)},\mathbf{D}^{(u)}\) & \(N\times N\) & Dirac operator and its downward/upward components \\
\midrule
\(\widetilde{\mathbf{U}}_{\downarrow}^{(k)}\) 
& \(n_k\times d_{k-1}\) or \(n_k\times H\) 
& Lower cross-order signal, \(\mathbf{B}_k^\top\mathbf{U}^{(k-1)}\) \\
\(\widetilde{\mathbf{U}}_{\uparrow}^{(k)}\) 
& \(n_k\times d_{k+1}\) or \(n_k\times H\) 
& Upper cross-order signal, \(\mathbf{B}_{k+1}\mathbf{U}^{(k+1)}\) \\
\(\mathbf{\Theta}_{g,\mathrm{id}}^{(k)}\) 
& \(d_k\times H\) or \(H\times H\) 
& STORM self coefficient for input or hidden branch \\
\(\mathbf{\Theta}_{g,\downarrow,p}^{(k)},\mathbf{\Theta}_{g,\uparrow,p}^{(k)}\) 
& \(d_k\times H\) or \(H\times H\) 
& STORM intra-order Hodge coefficients \\
\(\mathbf{\Theta}_{g,\mathrm{inj},\downarrow,p}^{(k)}\) 
& \(d_{k-1}\times H\) or \(H\times H\) 
& Lower-injection coefficient \\
\(\mathbf{\Theta}_{g,\mathrm{inj},\uparrow,p}^{(k)}\) 
& \(d_{k+1}\times H\) or \(H\times H\) 
& Upper-injection coefficient \\
\(\mathbf{b}_g^{(k)}\) & \(H\) & Gate bias at order \(k\) \\
\midrule
\(\mathbf{\Theta}_{g,0}\) & \(H\times H\) & LightSTORM shared identity coefficient \\
\(\mathbf{\Theta}_{g,p}^{(d)},\mathbf{\Theta}_{g,p}^{(u)}\) 
& \(H\times H\) 
& LightSTORM downward/upward Dirac coefficients \\
\(\mathbf{W}_{\mathrm{out}}^{(k)}\) 
& \(H\times S d_k\) 
& Per-order linear decoder matrix \\
\(\mathbf{b}_{\mathrm{out}}^{(k)}\) 
& \(S d_k\) 
& Per-order decoder bias \\
\(\widehat{\mathbf{X}}_{t+1:t+S}^{(k)}\) 
& \(n_k\times S d_k\) 
& Multi-step prediction, often reshaped as \(n_k\times S\times d_k\) \\
\bottomrule
\end{tabular}
\end{table}

\subsection{Simplicial complexes and boundary incidence matrices}
\label{app:subsec:topology}

Let $\mathcal{V}$ be a finite vertex set. A $k$-simplex is a subset of
$\mathcal{V}$ with cardinality $k+1$. Thus, a $0$-simplex is a node, a
$1$-simplex is an edge between two nodes, and a $2$-simplex is a filled
triangle determined by three nodes. We denote the set of $k$-simplices by
$\mathcal{S}_k=\{\sigma_1^{(k)},\ldots,\sigma_{n_k}^{(k)}\}$, where
$n_k=|\mathcal{S}_k|$.

A \emph{finite simplicial complex} $\cK$ of order $K$ is a collection of
simplices up to order $K$ satisfying the inclusion property: whenever a
simplex $\sigma\in\cK$, every nonempty subset of its vertices also belongs
to $\cK$. For example, if a filled triangle belongs to $\cK$, then its
three edges and three nodes also belong to $\cK$. In this work, we consider
complexes of order two, consisting of nodes, edges, and filled triangles,
although the definitions extend to arbitrary order.

\paragraph{Adjacencies of simplices.}
A $(k{-}1)$-face of a $k$-simplex is a subset of it with cardinality $k$,
and a $(k{+}1)$-coface is a superset with cardinality $k+2$. Two
$k$-simplices are \emph{lower adjacent} if they share a common
$(k{-}1)$-face, and \emph{upper adjacent} if they are both faces of a
common $(k{+}1)$-coface. Consequently, nodes have no lower adjacencies and
their upper adjacencies recover the usual graph connectivity, while
highest-order simplices have no upper adjacencies. For edges, lower
adjacency means sharing an endpoint node, whereas upper adjacency means
belonging to a common filled triangle.

After fixing an orientation for every simplex, relationships between
adjacent simplex orders are encoded by the oriented boundary incidence
matrices
\[
\mathbf{B}_k \in \{-1,0,+1\}^{n_{k-1}\times n_k}.
\]
Their entries are
\begin{equation}
(\mathbf{B}_k)_{ij} =
\begin{cases}
+1 & \text{if } \sigma_i^{(k-1)} \text{ is a face of } \sigma_j^{(k)}
     \text{ with agreeing orientation,}\\
-1 & \text{if } \sigma_i^{(k-1)} \text{ is a face of } \sigma_j^{(k)}
     \text{ with opposite orientation,}\\
0  & \text{otherwise.}
\end{cases}
\label{eq:incidence}
\end{equation}
Thus $\mathbf{B}_1 \in \mathbb{R}^{n_0 \times n_1}$ maps each edge to its
endpoint nodes, and $\mathbf{B}_2 \in \mathbb{R}^{n_1 \times n_2}$ maps
each filled triangle to its boundary edges, with signs determined by the
chosen orientations. The boundary operators satisfy the chain-complex
identity
\[
\mathbf{B}_{k-1}\mathbf{B}_k=\mathbf{0},
\]
which expresses the algebraic fact that the boundary of a boundary is
empty.

\subsection{Hodge Laplacians}
\label{app:subsec:hodge}

From the boundary incidence matrices we build the Hodge Laplacians, which
encode how simplices of the same order are connected through their lower and
upper adjacencies. For boundary orders, we use the convention
$\mathbf{B}_0=\mathbf{0}$ and $\mathbf{B}_{K+1}=\mathbf{0}$, so that
$\mathbf{L}_0^{\downarrow}=\mathbf{0}$ and
$\mathbf{L}_K^{\uparrow}=\mathbf{0}$. For each
$k\in\{0,\ldots,K\}$, we define
\begin{equation}
\mathbf{L}_k^{\downarrow} = \mathbf{B}_k^\top\mathbf{B}_k, \qquad
\mathbf{L}_k^{\uparrow} = \mathbf{B}_{k+1}\mathbf{B}_{k+1}^\top, \qquad
\mathbf{L}_k = \mathbf{L}_k^{\downarrow} + \mathbf{L}_k^{\uparrow}.
\label{eq:hodge-app}
\end{equation}
Here $\mathbf{L}_k^{\downarrow}$ captures lower adjacencies between two
$k$-simplices that share a common $(k{-}1)$-face, while
$\mathbf{L}_k^{\uparrow}$ captures upper adjacencies through co-membership
in a common $(k{+}1)$-simplex. At the boundary orders, these terms vanish
whenever the corresponding adjacent simplex order does not exist. The full
Hodge Laplacian $\mathbf{L}_k \in \mathbb{R}^{n_k \times n_k}$ is symmetric
and positive semidefinite. The special case $k{=}0$ recovers the standard
graph Laplacian
$\mathbf{L}_0 = \mathbf{L}_0^{\uparrow}=\mathbf{B}_1\mathbf{B}_1^\top$.

\subsection{Dirac operator}
\label{app:subsec:dirac}

The Dirac operator collects all boundary incidence matrices into a single
block matrix acting jointly on stacked signals across simplex orders. Under
our convention
\(\mathbf{B}_k \in \mathbb{R}^{n_{k-1}\times n_k}\), the operator
\(\mathbf{B}_k\) maps order-\(k\) signals to order-\((k-1)\) signals, while
\(\mathbf{B}_k^\top\) maps order-\((k-1)\) signals to order-\(k\) signals.
Therefore, for \(K{=}2\), the Dirac operator is
\begin{equation}
\mathbf{D} =
\begin{bmatrix}
\mathbf{0}        & \mathbf{B}_1        & \mathbf{0} \\
\mathbf{B}_1^\top & \mathbf{0}          & \mathbf{B}_2 \\
\mathbf{0}        & \mathbf{B}_2^\top   & \mathbf{0}
\end{bmatrix}.
\label{eq:dirac-matrix}
\end{equation}
The transpose blocks appear in the lower-left positions because each block
row must have the dimension of the target simplex order. Acting on a stacked
signal
\(\mathbf{X}=[\mathbf{X}^{(0)};\mathbf{X}^{(1)};\mathbf{X}^{(2)}]\), this gives
\[
\mathbf{D}\mathbf{X}
=
\begin{bmatrix}
\mathbf{B}_1\mathbf{X}^{(1)} \\
\mathbf{B}_1^\top\mathbf{X}^{(0)}+\mathbf{B}_2\mathbf{X}^{(2)} \\
\mathbf{B}_2^\top\mathbf{X}^{(1)}
\end{bmatrix},
\]
which is dimensionally consistent at every order.
A key property is
\[
\mathbf{D}^2
=
\mathrm{diag}(\mathbf{L}_0,\mathbf{L}_1,\mathbf{L}_2),
\]
since the cross-order terms vanish by
\(\mathbf{B}_1\mathbf{B}_2=\mathbf{0}\). More generally,
\(\mathbf{D}^2=\mathrm{diag}(\mathbf{L}_0,\ldots,\mathbf{L}_K)\).

The Dirac operator admits a decomposition into components that couple order
\(1\) to its lower and upper neighboring orders. For \(K{=}2\), we write
\begin{equation}
\mathbf{D}^{(d)} =
\begin{bmatrix}
\mathbf{0}        & \mathbf{B}_1      & \mathbf{0} \\
\mathbf{B}_1^\top & \mathbf{0}        & \mathbf{0} \\
\mathbf{0}        & \mathbf{0}        & \mathbf{0}
\end{bmatrix},
\qquad
\mathbf{D}^{(u)} =
\begin{bmatrix}
\mathbf{0} & \mathbf{0}        & \mathbf{0} \\
\mathbf{0} & \mathbf{0}        & \mathbf{B}_2 \\
\mathbf{0} & \mathbf{B}_2^\top & \mathbf{0}
\end{bmatrix},
\label{eq:dirac-decomp}
\end{equation}
so that \(\mathbf{D}=\mathbf{D}^{(d)}+\mathbf{D}^{(u)}\). Here
\(\mathbf{D}^{(d)}\) couples nodes and edges through \(\mathbf{B}_1\), while
\(\mathbf{D}^{(u)}\) couples edges and triangles through \(\mathbf{B}_2\).
Consequently,
\((\mathbf{D}^{(d)})^2\) recovers the lower Hodge interactions associated
with \(\mathbf{B}_1\), and \((\mathbf{D}^{(u)})^2\) recovers the upper Hodge
interactions associated with \(\mathbf{B}_2\). LightSTORM 
(Section~\ref{app:lightstorm}) uses separate polynomial filters in 
$\mathbf{D}^{(d)}$ and $\mathbf{D}^{(u)}$ with a single shared identity
coefficient:
\begin{equation}
    \mathbf{G}_{g}[\mathbf{S}]
    =
    \mathbf{S}\boldsymbol{\Theta}_{g,0}
    +
    \sum_{p=1}^{J} (\mathbf{D}^{(d)})^p \mathbf{S}\,
    \boldsymbol{\Theta}_{g,p}^{(d)}
    +
    \sum_{p=1}^{J} (\mathbf{D}^{(u)})^p \mathbf{S}\,
    \boldsymbol{\Theta}_{g,p}^{(u)} .
\end{equation}
The identity term is therefore not double-counted; only the nonzero powers
of the downward and upward Dirac components use separate coefficients.

\subsection{Signals on simplicial complexes}
\label{app:subsec:signals}

At each discrete time $t$, we observe a feature matrix at every order:
$\mathbf{X}_t^{(k)} \in \mathbb{R}^{n_k \times d_k}$, where row $i$
contains the $d_k$ features of simplex $\sigma_i^{(k)}$. Examples include
node pressures at order $0$, edge flows at order $1$, and triangle
circulations at order $2$. The topology $\cK$ is fixed; only the signals
$\mathbf{X}_t^{(k)}$ evolve in time. When needed, we stack all orders into
$\mathbf{X}_t = [\mathbf{X}_t^{(0)};\, \mathbf{X}_t^{(1)};\, \ldots;\,
\mathbf{X}_t^{(K)}] \in \mathbb{R}^{(\sum_k n_k) \times d}$, projecting
each order to a common feature dimension $d$ if necessary.

\subsection{Convolutional filters on simplicial complexes}
\label{app:subsec:topo-filters}
A simplicial convolutional filter at order $k$ uses a self coefficient and
\emph{separate} learnable matrix coefficients for the lower and upper
Laplacians:
\begin{equation}
g(\mathbf{L}_k^{\downarrow}, \mathbf{L}_k^{\uparrow})\,\mathbf{X}_t^{(k)}
=
\mathbf{X}_t^{(k)}\boldsymbol{\Theta}_{\mathrm{id}}
+
\sum_{p=1}^{P} (\mathbf{L}_k^{\downarrow})^p
\mathbf{X}_t^{(k)}\,\boldsymbol{\Theta}_p^{\downarrow}
+
\sum_{p=1}^{P} (\mathbf{L}_k^{\uparrow})^p
\mathbf{X}_t^{(k)}\,\boldsymbol{\Theta}_p^{\uparrow}
=: \mathbf{Y}_t^{(k)} .
\label{eq:scfilter-app}
\end{equation}
The matrix coefficients allow the model to learn asymmetric, multi-channel 
contributions from lower and upper adjacent neighbors, a key expressive 
advantage over filters using a single shared polynomial in $\mathbf{L}_k$. 
Because both $\mathbf{L}_k^{\downarrow}$ and $\mathbf{L}_k^{\uparrow}$ are 
sparse, $(\mathbf{L}_k^{\downarrow})^r$ and $(\mathbf{L}_k^{\uparrow})^r$ 
mix simplices at most $r$ hops apart, giving a local receptive field 
controlled by the polynomial degree $P$.

The Hodge Laplacians act on $\mathbf{X}_t^{(k)}$ by left multiplication,
mixing features \emph{within} order $k$. Cross-order transfer is achieved 
by the boundary operators: signals are lifted from order $k{-}1$ to $k$ as
$\widetilde{\mathbf{S}}_{\downarrow}^{(k)} = \mathbf{B}_k^\top \mathbf{X}_t^{(k-1)}$,
and projected from order $k{+}1$ to $k$ as
$\widetilde{\mathbf{S}}_{\uparrow}^{(k)} = \mathbf{B}_{k+1} \mathbf{X}_t^{(k+1)}$,
consistent with the notation in~\eqref{eq:sccnn}. Analogous polynomial 
filters in the Dirac operator propagate information jointly within and 
across all orders on the stacked signal $\mathbf{X}_t$ via 
separate polynomials in $\mathbf{D}^{(d)}$ and $\mathbf{D}^{(u)}$, 
as in~\eqref{eq:dirac}, and form the basis of the LightSTORM filter design.

For further background on topological signal processing, we refer
to~\cite{lim2020hodge, barbarossa2020topological, schaub2021signal} and
surveys of TDL~\cite{isufi2025topological,
papamarkou2024position}.
\section{Extended Related Work}
\label{app:related_work_extended}

We organize the broader literature along four axes: pure sequence models,
graph-based spatiotemporal models, static topological deep learning, and
dynamic topological models.

\paragraph{Pure sequence models.}
Recurrent neural networks, and in particular
LSTMs~\cite{hochreiter1997long} and their variants, have long been the
dominant approach for multivariate time series forecasting. More recently,
Transformer-based architectures~\cite{vaswani2017attention} and their
spatiotemporal adaptations have demonstrated strong performance by
leveraging self-attention over temporal or variable dimensions. In
particular, iTransformer~\cite{liu2023itransformer} applies self-attention
over the variable dimension rather than the temporal dimension, learning
all-pairs spatial relationships from data but at quadratic cost in the
number of variables and without any structural prior. The xLSTM
architecture~\cite{beck2024xlstm} revisits recurrent models with
exponential gating, recovering competitive performance against Transformers.
Continuous-time extensions such as Neural
ODEs~\cite{chen2018neural} and their recurrent
variants~\cite{rubanova2019latent} motivate principled handling of
irregular time steps through learned dynamics; STORM adopts this idea
through the continuous-time forget gate derived from the analytical
solution of a linear decay ODE, without requiring an external ODE solver.
While these models are expressive temporal learners, they treat each
variable as an independent or pairwise-coupled signal, ignoring the
geometric and topological structure of the underlying domain. This
limitation is particularly pronounced at long forecasting horizons, where
structural inductive biases become increasingly valuable for maintaining
predictive accuracy, as confirmed by our experimental results.

\paragraph{Graph-based spatiotemporal models.}
Graphs provide a natural relational inductive bias for multivariate time
series on irregular domains. A common strategy combines graph convolutions
or diffusion operators with temporal encoders, yielding hybrid architectures
for forecasting and imputation~\cite{yu2017spatio, li2018dcrnn,
zhao2019t, chen2022gc}. A second line of work more tightly fuses spatial and
temporal processing through graph-recurrent updates, graph-aware attention,
or structured spatiotemporal blocks~\cite{seo2018structured, wu2019graph,
guo2019attention, zheng2020gman, ruiz2020gated}. A third family constructs a
joint space-time graph as a product of spatial and temporal graphs and
performs convolution on the resulting structure~\cite{sabbaqi2023graph,
pan2020spatio, einizade2024continuous}. 
More specifically, DCRNN~\cite{li2018dcrnn} combines graph diffusion
operators with recurrent updates to capture spatial and temporal
dependencies. Graph WaveNet~\cite{wu2019graph} combines graph
convolutions with temporal convolutions and learns additional spatial
connections from data. Other strong node-level forecasting methods
include STID~\cite{shao2022spatial}, which uses spatial and temporal
embeddings with a simple multilayer perceptron, and
STAEformer~\cite{liu2023spatio}, which uses adaptive spatiotemporal
embeddings within a Transformer architecture.
Other graph-based approaches include STGCN~\cite{yu2017spatio},
which combines graph convolutions with temporal convolutions,
and ASTGCN~\cite{guo2019attention}, which uses spatial and
temporal attention to capture recent, daily, and weekly
traffic patterns. GMAN~\cite{zheng2020gman} uses spatial
and temporal attention to model relationships between past
observations and future predictions.
Other approaches include AGCRN~\cite{bai2020adaptive},
which learns graph connections and node-specific parameters
within a recurrent architecture, and MTGNN~\cite{wu2020connecting},
which learns directed relationships between variables and
combines graph propagation with temporal convolutions.
Together, these methods illustrate different ways of modeling
spatial and temporal dependencies in networked time
series~\cite{jin2024survey, cini2021filling, zhou2024survey}. 
However, graph-based approaches typically model pairwise relations,
while these forecasting architectures remain largely node-centric,
without explicitly modeling group interactions~\cite{battiston2021physics,
krishnagopal2021spectral, tian2024higher, majhi2022dynamics}
or signals intrinsically defined on edges, triangles, or higher-order
objects~\cite{coletta2016topologically}.
STORM overcomes this limitation by operating on signals at every simplex
order through topology-aware recurrent gates.

\paragraph{Topological deep learning on static domains.}
Simplicial and cell complexes extend graphs by representing nodes, edges,
faces, and higher-dimensional cells within a unified algebraic
framework~\cite{schaub2021signal, hoppe2025don, besta2024demystifying,
benson2018simplicial}, building on work in topological signal
processing~\cite{barbarossa2020topological, roddenberry2022cellsp,
sardellitti2022cell, isufi2025topological, marinucci2026topological}. This motivates
Topological Deep Learning~\cite{papamarkou2024position,
hajij2023topological, papillon2023architectures, sanborn2024beyond}.
Simplicial Neural Networks generalize graph convolutions through Hodge-based
filtering~\cite{ebli2020simplicial, lim2020hodge}. Message-passing frameworks
extend relational aggregation within and across
dimensions~\cite{bodnar2021message, hajij2020cell, bodnar2021cellular, battiloro2023latent}.
Convolutional architectures such as simplicial convolutional filters (SCF), simplicial convolutional neural networks (SCNN) and simplicial complex convolutional neural networks (SCCNN) implement localized
multi-hop filtering and explicitly couple simplex
orders~\cite{yang2022simplicial, yang2022effsimpl, yang2023convolutional,
roddenberry2021principled}. Attention-based models have
incorporated Dirac operators and cell complex attention to generalize graph
attention to higher-order domains~\cite{battiloro2024generalized, giusti22, giusti2023cell}. Expressivity analyses
of TDL models have revealed structural blind spots relative to classical WL
tests~\cite{bodnar2021message, bodnar2021cellular,
eitan2024topologicalblindspots}. Further extensions include sheaf
networks~\cite{hansen2019toward, hansen2020sheaf, sheaf2022,
battiloro2024tangent, barbero2022sheaf,dacunto2025rck}, semi-simplicial networks~\cite{lecha2026directed, lecha2025higher}, Gaussian processes on simplicial
domains~\cite{yang2023hodgegaussian, alain2023gpcw}, continuous
architectures~\cite{einizade2025cosmos}, and software benchmarks for
TDL~\cite{hajij2024topox, telyatnikov2024topobenchmarkx, papillon2025topotune}. These works
establish topology as a strong inductive bias for static tasks, but process
one snapshot at a time with no temporal state evolution. STORM builds on
the same convolutional operators and introduces recurrent hidden-state
dynamics directly on the simplicial complex, jointly learning spatial and
temporal dependencies across all simplex orders.

\paragraph{Topological models for time-evolving signals.}
Only recently have methods been proposed that explicitly combine topological
structure with temporal dynamics. In~\cite{chen2022time}, zigzag persistent
homology~\cite{carlsson2009zigzag, carlsson2019parametrized} is used to
build time-conditioned topological descriptors, summarized through zigzag
filtration curves~\cite{edelsbrunner2002topological, zomorodian2004computing}
and fed into a supra-Hodge convolution block followed by a GRU. While this
injects topological information into temporal prediction, the model operates
on precomputed summaries rather than end-to-end recurrent dynamics over
multi-order signals. In~\cite{chen2023higher}, higher-order information is
propagated to node features via Hodge Laplacians, incidence matrices, and
attention before a GRU, but the model remains node-centric: topology enriches
node representations rather than supporting recurrent evolution on multiple
simplex orders. In~\cite{mitchell2024topological}, simplicial convolutional
layers~\cite{ebli2020simplicial, yang2022simplicial} are applied to node,
edge, and triangle signals before a recurrent network, but the recurrent
module acts on flattened embeddings rather than topology-aware hidden states.
In~\cite{choi2024snn}, Hodge-Laplacian filtering on simplicial complexes is
established for PDE dynamics on physical domains, with the same discrete
Hodge decomposition $\mathbf{L}_k = \mathbf{B}_k^\top\mathbf{B}_k +
\mathbf{B}_{k+1}\mathbf{B}_{k+1}^\top$ underlying our SCF operators.
The work demonstrates that boundary operators can effectively couple
information across simplex orders; however, topology is encoded once per
forward pass and temporal integration is delegated to an external Adams ODE
solver. STORM builds on the same Hodge-theoretic foundation and extends it
to the recurrent forecasting setting, embedding topological operators inside
the gates at every timestep and handling irregular timing through a learned
continuous-time forget gate without an external solver.
In~\cite{krishnan2024simplicial}, a linear simplicial VAR model extends VAR
to multi-order signals through structured simplicial convolutional filters
coupling nodes, edges, and faces. This captures linear higher-order dynamics
but without gated hidden states, limiting its ability to model nonlinear
long-range dependencies, as confirmed by our experimental results.
\section{LightSTORM Architecture}
\label{app:lightstorm}

LightSTORM replaces the per-order SCFs used by STORM with polynomial filters
in the Dirac operator. The Dirac operator decomposes as
$\mathbf{D}=\mathbf{D}^{(d)}+\mathbf{D}^{(u)}$, where
$\mathbf{D}^{(d)}$ and $\mathbf{D}^{(u)}$ are the downward and upward
components defined in~\eqref{eq:dirac-decomp}. These components couple
neighboring simplex orders through the boundary operators, providing a shared
cross-order filtering mechanism across the whole complex.

At time $t$, after mapping each order to the hidden dimension when needed, we
stack the order-wise input signals along the simplex dimension into
$\mathbf{X}\in\mathbb{R}^{N\times H}$, where
$N=\sum_{k=0}^{K} n_k$. The previous hidden states are stacked in the same
way into $\mathbf{h}\in\mathbb{R}^{N\times H}$. In the main text, the branch
index on the filter coefficients is suppressed for readability; here we write
it explicitly. The LightSTORM input-branch contribution for gate $g$ is
\begin{equation}
\mathbf{G}_{X,g}
=
\mathbf{X}\mathbf{\Theta}_{X,g,0}
+
\sum_{p=1}^{J}(\mathbf{D}^{(d)})^p\mathbf{X}\,
\mathbf{\Theta}_{X,g,p}^{(d)}
+
\sum_{p=1}^{J}(\mathbf{D}^{(u)})^p\mathbf{X}\,
\mathbf{\Theta}_{X,g,p}^{(u)} .
\label{eq:dirac-app}
\end{equation}
The hidden-branch contribution is obtained analogously:
\begin{equation}
\mathbf{G}_{h,g}
=
\mathbf{h}\mathbf{\Theta}_{h,g,0}
+
\sum_{p=1}^{J}(\mathbf{D}^{(d)})^p\mathbf{h}\,
\mathbf{\Theta}_{h,g,p}^{(d)}
+
\sum_{p=1}^{J}(\mathbf{D}^{(u)})^p\mathbf{h}\,
\mathbf{\Theta}_{h,g,p}^{(u)} .
\label{eq:dirac-hidden-app}
\end{equation}
For each branch, the coefficients
$\mathbf{\Theta}_{\cdot,g,0}$,
$\mathbf{\Theta}_{\cdot,g,p}^{(d)}$, and
$\mathbf{\Theta}_{\cdot,g,p}^{(u)}$ belong to
$\mathbb{R}^{H\times H}$ and are shared across simplex orders. The identity
term uses one shared coefficient, while separate coefficients are used for
the nonzero powers of the downward and upward Dirac components. This
order-sharing is the main source of the parameter reduction in LightSTORM.

The stacked outputs
$\mathbf{G}_{X,g},\mathbf{G}_{h,g}\in\mathbb{R}^{N\times H}$ are then
partitioned by rows into order-$k$ blocks
$\mathbf{G}_{X,g}^{(k)},\mathbf{G}_{h,g}^{(k)}
\in\mathbb{R}^{n_k\times H}$. These blocks are used in the same gate
pre-activation as STORM:
\begin{equation}
\mathbf{G}_{g}^{(k)}
=
\mathbf{G}_{X,g}^{(k)}
+
\mathbf{G}_{h,g}^{(k)}
+
\mathbf{1}_{n_k}(\mathbf{b}_g^{(k)})^\top .
\end{equation}
The recurrent update then follows the same cell equations
\eqref{eq:gates}--\eqref{eq:state-update} and the same exponential forget
parameterization in~\eqref{eq:forget}. As in STORM, the input, hidden, and
both configurations control whether cross-order Dirac filtering is active in
the input branch, the hidden branch, or both branches.

\begin{table}[h!]
\centering
\caption{Comparison of the two proposed architectures.}
\label{tab:variants}
\small
\begin{tabular}{lcc}
\toprule
& \textbf{STORM} & \textbf{LightSTORM} \\
\midrule
Topological filter & Per-order simplicial conv. & Shared Dirac polynomial \\
Cross-order coupling & Boundary injection & Dirac powers \\
Weight sharing & Across simplices, not orders & Across simplices and orders \\
Parameters per gate & $\mathcal{O}((K{+}1)(4P{+}3)H^2)$ & $\mathcal{O}((2J{+}1)H^2)$ \\
\bottomrule
\end{tabular}
\end{table}

Table~\ref{tab:variants} summarizes both variants.
\section{Computational Complexity Analysis}
\label{app:complexity}

We analyze the two proposed architectures. Let $N=\sum_{k=0}^{K}n_k$,
$d=\max_k d_k$, $H$ be the hidden dimension, $G=4$ the number of gate
branches, $T$ the sequence length, and $B$ the batch size. Elementwise
operations, biases, and the final linear readout are lower-order terms and
are omitted. Nonexistent lower or upper operators are omitted from all sums.

The implementation precomputes the required operator powers once, stores them
in sparse CSR format, and reuses them throughout training. Consequently, the
cost of a forward pass depends on the nonzero counts of the powers themselves,
which may exceed those of the first-order operators. Define
\begin{align}
\mathcal{M}_{L}
&:=
\sum_{k=0}^{K}\sum_{a\in\{\downarrow,\uparrow\}}
\sum_{p=1}^{P}
\mathrm{nnz}\!\left((\mathbf L_k^a)^p\right),
&
\mathcal{M}_{B}
&:=
\sum_{k=1}^{K}\mathrm{nnz}(\mathbf B_k),
\label{eq:complexity-sparsity-storm}\\
\mathcal{M}_{D}
&:=
\sum_{a\in\{d,u\}}\sum_{j=1}^{J}
\mathrm{nnz}\!\left((\mathbf D^{(a)})^j\right).
\label{eq:complexity-sparsity-light}
\end{align}
These quantities describe the stored sparsity after the one-time
precomputation; the preprocessing cost is not incurred during a forward pass.

\subsection{STORM: Time Complexity}
\label{app:time_sccnn}

Consider first the hidden-state filter with cross-order injection in both
directions. The within-order terms cost $B H\mathcal{M}_{L}$. Filtering the
injected signals adds at most another $B H\mathcal{M}_{L}$, while applying
each boundary operator in both directions costs $2BH\mathcal{M}_{B}$. Each
gate uses at most $4P+3$ dense $H\times H$ coefficient matrices per order:
one identity term, $2P$ within-order terms, and $2(P+1)$ injection terms.
Thus one hidden-state update is bounded by
\begin{equation}
C_{h}^{\mathrm{STORM}}
\le
B\left[
2H(\mathcal{M}_{L}+\mathcal{M}_{B})
+NG(4P+3)H^2
\right].
\label{eq:storm-hidden-cost}
\end{equation}
This is an upper bound: boundary orders and configurations with only input or
hidden injection contain fewer terms.

The input branch is evaluated over the full sequence before the recurrent
loop. Replacing the input feature dimensions by $d$ gives the corresponding
upper bound, and the learned cross-order input projections add
$\mathcal{O}(TBNd^2)$. Combining the input and hidden branches gives
\begin{equation}
C_{\mathrm{STORM}}
=
\mathcal{O}\!\left(
TB\left[
(\mathcal{M}_{L}+\mathcal{M}_{B})(H+d)
+NG(4P+3)(H^2+dH)
+Nd^2
\right]
\right).
\label{eq:total-time-storm}
\end{equation}
The first term is sparse topological propagation and the second is contraction
with the learned filter coefficients. In the experiments $d\ll H$, so the
hidden-state contribution in~\eqref{eq:storm-hidden-cost} dominates.

\subsection{LightSTORM: Time Complexity}
\label{app:time_dirac}

LightSTORM first maps every order to $H$ features and stacks the result into
an $N\times H$ signal. One Dirac-polynomial branch costs
\begin{equation}
C_{\mathrm{filter}}^{\mathrm{LightSTORM}}
\le
B\left[
H\mathcal{M}_{D}+NG(2J+1)H^2
\right].
\label{eq:lightstorm-filter-cost}
\end{equation}
Let $R\in\{1,2\}$ be the number of topology-filtered branches among the input
and hidden branches: $R=1$ for input-only or hidden-only injection and $R=2$
for both. A branch without topological filtering is a dense map from $H$ to
$GH$. Including the initial input projections, the sequence cost is
\begin{equation}
C_{\mathrm{LightSTORM}}
=
\mathcal{O}\!\left(
TB\left[
R H\mathcal{M}_{D}
+NG(2+2JR)H^2
+NdH
\right]
\right).
\label{eq:total-time-lightstorm}
\end{equation}
The Dirac coefficients are shared across all simplex orders; sharing reduces
the number of parameters, but each coefficient is still applied to all $N$
simplices.

\subsection{Space Complexity}
\label{app:space}

\paragraph{Filter parameters.}
For the hidden branch with cross-order injection, STORM has at most $4P+3$
$H\times H$ coefficient matrices per gate and order. LightSTORM has $2J+1$
such matrices per topology-filtered branch, shared across orders. Hence
\begin{equation}
\Theta_{h}^{\mathrm{STORM}}
\le (K+1)G(4P+3)H^2,
\qquad
\Theta_{\mathrm{filter}}^{\mathrm{LightSTORM}}
=G(2J+1)H^2.
\label{eq:filter-parameter-counts}
\end{equation}
For $K=2$ and $P=J=2$, the corresponding upper-bound ratio is
\begin{equation}
\frac{\Theta_{h}^{\mathrm{STORM}}}
{\Theta_{\mathrm{filter}}^{\mathrm{LightSTORM}}}
=
\frac{(K+1)(4P+3)}{2J+1}
=\frac{33}{5}\approx 6.6.
\end{equation}
This is a filter-branch comparison rather than a ratio of complete models.
Input projections, biases, the injection mode, and the forecasting head also
contribute to the totals reported in Appendix~\ref{app:param_runtime}.

\paragraph{Activation memory.}
During inference, the recurrent states require $\mathcal{O}(BNH)$ memory.
During training, storing activations for backpropagation through $T$ steps
requires $\mathcal{O}(TBNH(G+P))$ memory for STORM and
$\mathcal{O}(TBNH(G+J))$ for LightSTORM, up to constants determined by the
injection mode. The fixed sparse topology buffers require
$\mathcal{O}(\mathcal{M}_{L}+\mathcal{M}_{B})$ stored entries for STORM and
$\mathcal{O}(\mathcal{M}_{D})$ for LightSTORM.

\paragraph{Spatial scaling and attention.}
For fixed polynomial degree and bounded simplex degree,
$\mathcal{M}_{L}$, $\mathcal{M}_{B}$, and $\mathcal{M}_{D}$ are linear in
$N$. Equations~\eqref{eq:total-time-storm} and
\eqref{eq:total-time-lightstorm} therefore scale linearly with the number of
simplices. For context, the iTransformer baseline applies an independent
encoder to each simplex order. Its self-attention term scales as
\begin{equation}
\mathcal{O}\!\left(
LBH\sum_{k=0}^{K}n_k^2
\right),
\label{eq:orderwise-attention-cost}
\end{equation}
with attention-score memory proportional to
$LBn_{\mathrm{heads}}\sum_k n_k^2$. Thus, STORM and LightSTORM replace
within-order all-pairs interactions by sparse topology-structured mixing.
This comparison concerns asymptotic spatial scaling; wall-clock time also
depends on sequence length, kernel implementation, and hardware utilization.
\section{Theoretical Analysis}
\label{app:theory}
We prove three guarantees for STORM: permutation equivariance
(Section~\ref{app:perm-equiv}), perturbation stability
(Section~\ref{app:stability}), and a finite-horizon generalization bound with explicit temporal dependence (Section~\ref{app:generalization}). Each result addresses a distinct desideratum of the architecture.
\subsection{Permutation Equivariance Proof}
\label{app:perm-equiv}
\setcounter{lemma}{0}

We prove Proposition~\ref{prop:perm-equiv} for STORM. For each order
$k \in \{0,\dots,K\}$, let $\mathbf{P}_k \in \{0,1\}^{N_k \times N_k}$ be
a permutation matrix acting on the $k$-simplices. The permuted complex is
defined by $\mathbf{B}_k' := \mathbf{P}_{k-1}\mathbf{B}_k\mathbf{P}_k^\top$
$(k \ge 1)$, which implies
\[
\mathbf{L}_{k}^{\downarrow\prime} = \mathbf{P}_k\mathbf{L}_{k}^{\downarrow}\mathbf{P}_k^\top,
\qquad
\mathbf{L}_{k}^{\uparrow\prime} = \mathbf{P}_k\mathbf{L}_{k}^{\uparrow}\mathbf{P}_k^\top.
\]
The permuted signals and states are $\mathbf{X}_t^{(k)\prime} := \mathbf{P}_k
\mathbf{X}_t^{(k)}$, $\mathbf{h}_t^{(k)\prime} := \mathbf{P}_k
\mathbf{h}_t^{(k)}$, $\mathbf{c}_t^{(k)\prime} := \mathbf{P}_k
\mathbf{c}_t^{(k)}$.

\paragraph{Assumptions}

\textbf{A1} (Pointwise nonlinearities). All nonlinearities ($\sigma$, $\tanh$,
$\mathrm{softplus}$, $\exp$, $\mathrm{clamp}$) are applied entrywise, so
$\varphi(\mathbf{P}_k\mathbf{Z}) = \mathbf{P}_k\varphi(\mathbf{Z})$.

\textbf{A2} (Feature-only projections). All weight matrices $\mathbf{\Theta}$
act by right-multiplication:
$(\mathbf{P}_k\mathbf{Z})\mathbf{\Theta} = \mathbf{P}_k(\mathbf{Z}\mathbf{\Theta})$.

\begin{lemma}[Conjugation of matrix powers]
\label{lem:conj-powers}
Let $\mathbf{L}' = \mathbf{P}\mathbf{L}\mathbf{P}^\top$. Then for every
$\ell \ge 0$, $(\mathbf{L}')^\ell = \mathbf{P}\mathbf{L}^\ell\mathbf{P}^\top$.
\end{lemma}

\begin{proof}
By induction. The case $\ell{=}0$ gives $\mathbf{I} = \mathbf{P}\mathbf{I}
\mathbf{P}^\top$. If $(\mathbf{L}')^\ell = \mathbf{P}\mathbf{L}^\ell
\mathbf{P}^\top$, then
\[
(\mathbf{L}')^{\ell+1}
= (\mathbf{P}\mathbf{L}^\ell\mathbf{P}^\top)(\mathbf{P}\mathbf{L}\mathbf{P}^\top)
= \mathbf{P}\mathbf{L}^{\ell+1}\mathbf{P}^\top. \qedhere
\]
\end{proof}

\begin{lemma}[Equivariance of the STORM operator]
\label{lem:sccnn-equiv}
Fix order $k$. Let $\mathbf{Z}^{(k)}$ denote either $\mathbf{X}_t^{(k)}$ or
$\mathbf{h}_{t-1}^{(k)}$. The STORM gate pre-activation is
\begin{align}
\mathbf{G}_{g,t}^{(k)}
&=
\mathbf{Z}^{(k)}\mathbf{\Theta}_{g,\mathrm{self}}^{(k)}
+ \sum_{p=1}^{P}\mathbf{L}_{k,\downarrow}^p\mathbf{Z}^{(k)}\mathbf{\Theta}_{g,\downarrow,p}^{(k)}
+ \sum_{p=1}^{P}\mathbf{L}_{k,\uparrow}^p\mathbf{Z}^{(k)}\mathbf{\Theta}_{g,\uparrow,p}^{(k)}
\nonumber\\
&\quad
+ \sum_{p=0}^{P}\mathbf{L}_{k,\downarrow}^p
  (\mathbf{B}_k^\top\mathbf{Z}^{(k-1)})\mathbf{\Theta}_{g,\mathrm{inj}\downarrow,p}^{(k)}
+ \sum_{p=0}^{P}\mathbf{L}_{k,\uparrow}^p
  (\mathbf{B}_{k+1}\mathbf{Z}^{(k+1)})\mathbf{\Theta}_{g,\mathrm{inj}\uparrow,p}^{(k)}
+ \mathbf{1}(\mathbf{b}_g^{(k)})^\top.
\label{eq:sccnn-full}
\end{align}
Let $\mathbf{G}_{g,t}^{(k)\prime}$ be the same operator on the permuted complex
with $\mathbf{Z}^{(j)\prime} = \mathbf{P}_j\mathbf{Z}^{(j)}$. Then
$\mathbf{G}_{g,t}^{(k)\prime} = \mathbf{P}_k\mathbf{G}_{g,t}^{(k)}$.
\end{lemma}

\begin{proof}
We verify equivariance term by term.

\textit{Intra-order terms.} By A2,
$(\mathbf{P}_k\mathbf{Z}^{(k)})\mathbf{\Theta} =
\mathbf{P}_k(\mathbf{Z}^{(k)}\mathbf{\Theta})$. For Laplacian terms, by
Lemma~\ref{lem:conj-powers} and $\mathbf{P}_k^\top\mathbf{P}_k = \mathbf{I}$:
$(\mathbf{L}_{k,\downarrow}')^p(\mathbf{P}_k\mathbf{Z}^{(k)}) =
\mathbf{P}_k\mathbf{L}_{k,\downarrow}^p\mathbf{Z}^{(k)}$,
and analogously for $\mathbf{L}_{k,\uparrow}$.

\textit{Lower injection.} Since
$(\mathbf{B}_k')^\top = \mathbf{P}_k\mathbf{B}_k^\top\mathbf{P}_{k-1}^\top$:
$(\mathbf{B}_k')^\top\mathbf{Z}^{(k-1)\prime} =
\mathbf{P}_k\mathbf{B}_k^\top\mathbf{Z}^{(k-1)}$.
Applying Laplacian powers and right multiplication preserves the leading
$\mathbf{P}_k$.

\textit{Upper injection.} Similarly,
$\mathbf{B}_{k+1}'\mathbf{Z}^{(k+1)\prime} =
\mathbf{P}_k\mathbf{B}_{k+1}\mathbf{Z}^{(k+1)}$.

\textit{Bias.} Since $\mathbf{P}_k\mathbf{1} = \mathbf{1}$, the bias term is
invariant. Summing all contributions yields the result.
\end{proof}

\begin{lemma}[Equivariance of the recurrent cell update]
\label{lem:xlstm-equiv}
Fix $k$. Assume $\mathbf{G}_{g,t}^{(k)\prime} = \mathbf{P}_k\mathbf{G}_{g,t}^{(k)}$
and $\mathbf{h}_{t-1}^{(k)\prime} = \mathbf{P}_k\mathbf{h}_{t-1}^{(k)}$,
$\mathbf{c}_{t-1}^{(k)\prime} = \mathbf{P}_k\mathbf{c}_{t-1}^{(k)}$. Then
$\mathbf{c}_t^{(k)\prime} = \mathbf{P}_k\mathbf{c}_t^{(k)}$ and
$\mathbf{h}_t^{(k)\prime} = \mathbf{P}_k\mathbf{h}_t^{(k)}$.
\end{lemma}

\begin{proof}
\textit{Gates.} By A1, $\sigma(\mathbf{G}') = \mathbf{P}_k\sigma(\mathbf{G})$
and $\tanh(\mathbf{G}') = \mathbf{P}_k\tanh(\mathbf{G})$. The forget gate
$\mathbf{f}_t^{(k)} = \exp(-\Delta t/\boldsymbol{\tau}_t^{(k)})$ is a
composition of pointwise operations, hence also commutes with $\mathbf{P}_k$.

\textit{Hadamard products.} For any $\mathbf{A},\mathbf{B}$:
$(\mathbf{P}_k\mathbf{A})\odot(\mathbf{P}_k\mathbf{B}) =
\mathbf{P}_k(\mathbf{A}\odot\mathbf{B})$.

\textit{State updates.}
\[
\mathbf{c}_t' = \mathbf{f}'\odot\mathbf{c}_{t-1}' + \mathbf{i}'\odot\tilde{\mathbf{c}}'
= \mathbf{P}_k\mathbf{c}_t,
\qquad
\mathbf{h}_t' = \mathbf{o}'\odot\tanh(\mathbf{c}_t') = \mathbf{P}_k\mathbf{h}_t.
\qedhere
\]
\end{proof}

\paragraph{Proof of Proposition~\ref{prop:perm-equiv}}

\begin{proof}
By induction. The base case holds by definition. For the inductive step,
Lemma~\ref{lem:sccnn-equiv} gives equivariance of all gate pre-activations.
Given the inductive hypothesis on $(\mathbf{h}_{t-1},\mathbf{c}_{t-1})$,
Lemma~\ref{lem:xlstm-equiv} implies the updated states $(\mathbf{h}_t,
\mathbf{c}_t)$ are also equivariant.
\end{proof}
\subsection{Orientation Equivariance}
\label{app:orientation}

Permutation equivariance, proved in Appendix~\ref{app:perm-equiv}, is the
equivariance property used by STORM. We do not claim full orientation
equivariance for the current gated architecture.

To see why, let an orientation change at order \(k\) be represented by a
diagonal sign matrix \(\mathbf{Q}_k\) with entries in \(\{-1,+1\}\). Boundary
operators transform as
\[
\mathbf{B}_k'=\mathbf{Q}_{k-1}\mathbf{B}_k\mathbf{Q}_k,
\]
which implies
\[
(\mathbf{L}_k^{\downarrow})'
=
\mathbf{Q}_k\mathbf{L}_k^{\downarrow}\mathbf{Q}_k,
\qquad
(\mathbf{L}_k^{\uparrow})'
=
\mathbf{Q}_k\mathbf{L}_k^{\uparrow}\mathbf{Q}_k .
\]
Thus, the bias-free linear Hodge and boundary filtering operators are
orientation equivariant under the corresponding sign changes of the signals.

However, the full STORM recurrent cell is not orientation equivariant in
general. Bias terms do not commute with arbitrary sign flips, and the
sigmoid, softplus, clamp, and exponential operations used in the input,
output, and continuous-time forget gates are not orientation invariant when
applied directly to sign-changing pre-activations. Moreover, because these
gates multiply the candidate, cell, and hidden states, odd nonlinearities
alone are not sufficient: the multiplicative gate values must not introduce
orientation-dependent sign changes. Therefore, the current model should be
understood as operating with a fixed deterministic choice of simplex
orientations. This is standard in our experiments: all incidence matrices are
constructed once and kept fixed across training and evaluation.

Designing a fully orientation-equivariant gated recurrent architecture would
require separating orientation-equivariant candidate dynamics from
orientation-invariant gating signals, which we leave for future work.
\subsection{Stability Proof}
\label{app:stability}

We prove the general stability result stated in
Theorem~\ref{thm:stability}. We then give a sufficient contraction
condition and derive the uniform-in-time BIBO result as
Theorem~\ref{thm:stability-bibo}.

\paragraph{Setting.}
\label{app:setting}

Fix a simplicial complex $\cK$ of maximum order $K \ge 0$. For each
$k \in \{0,\dots,K\}$, let $N_k$ denote the number of $k$-simplices, with
Hodge Laplacians $\mathbf{L}_{k}^{\downarrow}, \mathbf{L}_{k}^{\uparrow}
\in \mathbb{R}^{N_k \times N_k}$ and boundary operators
$\mathbf{B}_k^\top \in \mathbb{R}^{N_k \times N_{k-1}}$,
$\mathbf{B}_{k+1} \in \mathbb{R}^{N_k \times N_{k+1}}$. At each time $t$,
the model processes inputs $\mathbf{X}_t^{(k)} \in \mathbb{R}^{N_k \times
F_{\mathrm{in}}}$, hidden states $\mathbf{h}_t^{(k)} \in \mathbb{R}^{N_k
\times F_h}$, and cell states $\mathbf{c}_t^{(k)} \in \mathbb{R}^{N_k \times
F_h}$, initialized at zero.

For compactness, we denote the STORM gate operator at order $k$ on $\cK$ by
$\PhiS[k]{\cK}{}$, so that $\PhiS[k]{\cK}{H,g}$ and $\PhiS[k]{\cK}{X,g}$
refer to the hidden-state and input branches of gate $g$, respectively.
The full one-step state map of STORM on $\cK$, with input
$\mathbf{X}_t$, is denoted by $\Phi_\cK(\cdot,\mathbf{X}_t)$.

\paragraph{Norms.}
We write $\norm{\cdot}_F$ for the Frobenius norm,
$\norm{\mathbf{A}}_\infty := \max_{i,j}|A_{ij}|$, and define
\[
\bar{e}_H(t)
:=
\max_k\norm{\mathbf{h}_t^{(k)}-\widehat{\mathbf{h}}_t^{(k)}}_F,
\qquad
\bar{e}_C(t)
:=
\max_k\norm{\mathbf{c}_t^{(k)}-\widehat{\mathbf{c}}_t^{(k)}}_F.
\]
We repeatedly use the Hadamard norm inequality:
\begin{equation}
\norm{\mathbf{A}\had\mathbf{B}}_F
\le
\norm{\mathbf{A}}_\infty\norm{\mathbf{B}}_F.
\label{eq:hadamard-ineq}
\end{equation}
For the STORM operator at order $k$ mapping
$\mathbf{Z}^{(\cdot)}=(\mathbf{Z}^{(k-1)},\mathbf{Z}^{(k)},\mathbf{Z}^{(k+1)})$
to a single-order output, we define
\[
\opnorm{\PhiS[k]{\cK}{}}
:=
\sup_{\mathbf{Z}^{(\cdot)}\neq 0}
\frac{\norm{\PhiS[k]{\cK}{}[\mathbf{Z}^{(\cdot)}]}_F}
{\max_{j\in\{k-1,k,k+1\}}\norm{\mathbf{Z}^{(j)}}_F}.
\]
At boundary orders, nonexistent terms are omitted from the maximum.

Let $\cP$ denote the set of block-diagonal permutation matrices that
relabel simplices consistently across orders. For stacked outputs, define
\[
\norm{\mathbf Y-\widehat{\mathbf Y}}_{\cP}
:=
\min_{\mathbf P\in\cP}
\norm{\mathbf Y-\mathbf P^\top\widehat{\mathbf Y}}_F.
\]
The admissible perturbation model supplies a fixed correspondence between
the two complexes; in that aligned labeling, the identity permutation is
admissible.

\paragraph{Architecture.}

For each gate $g\in\{i,z,o,\tau\}$ and order $k$, the gate pre-activation is
\begin{equation}
\mathbf{G}_{g,t}^{(k)}
=
\PhiS[k]{\cK}{H,g}\bigl[\mathbf{h}_{t-1}^{(\cdot)}\bigr]
+
\PhiS[k]{\cK}{X,g}\bigl[\mathbf{X}_t^{(\cdot)}\bigr]
+
\mathbf{b}_g^{(k)},
\label{eq:gate-preact-app}
\end{equation}
where each $\PhiS[k]{\cK}{}$ computes
\begin{align}
\PhiS[k]{\cK}{}[\mathbf{Z}^{(\cdot)}]
&:=
\mathbf{Z}^{(k)}\mathbf{\Theta}_{\mathrm{id}}
+
\sum_{p=1}^{P}
(\mathbf{L}_{k}^{\downarrow})^p
\mathbf{Z}^{(k)}
\mathbf{\Theta}_{\downarrow,p}
+
\sum_{p=1}^{P}
(\mathbf{L}_{k}^{\uparrow})^p
\mathbf{Z}^{(k)}
\mathbf{\Theta}_{\uparrow,p}
\nonumber\\
&\quad
+
\sum_{p=0}^{P}
(\mathbf{L}_{k}^{\downarrow})^p
(\mathbf{B}_k^\top\mathbf{Z}^{(k-1)})
\mathbf{\Theta}_{\mathrm{inj},\downarrow,p}
\nonumber\\
&\quad
+
\sum_{p=0}^{P}
(\mathbf{L}_{k}^{\uparrow})^p
(\mathbf{B}_{k+1}\mathbf{Z}^{(k+1)})
\mathbf{\Theta}_{\mathrm{inj},\uparrow,p}.
\label{eq:storm-op-app}
\end{align}
At boundary orders $k=0$ and $k=K$, nonexistent terms are omitted.
The recurrent cell update is
\begin{align}
\mathbf{i}_t^{(k)}
&=
\sigma(\mathbf{G}_{i,t}^{(k)}),
\qquad
\mathbf{o}_t^{(k)}
=
\sigma(\mathbf{G}_{o,t}^{(k)}),
\qquad
\widetilde{\mathbf{c}}_t^{(k)}
=
\tanh(\mathbf{G}_{z,t}^{(k)}),
\label{eq:gates-app}\\
\boldsymbol{\tau}_t^{(k)}
&=
\mathrm{clamp}\!\bigl(
\mathrm{softplus}(\mathbf{G}_{\tau,t}^{(k)}),
\tau_{\min},
\tau_{\max}
\bigr),
\label{eq:tau-app}\\
\mathbf{f}_t^{(k)}
&=
\exp(-\Delta t \oslash \boldsymbol{\tau}_t^{(k)}),
\label{eq:forget-app}\\
\mathbf{c}_t^{(k)}
&=
\mathbf{f}_t^{(k)}\had\mathbf{c}_{t-1}^{(k)}
+
\mathbf{i}_t^{(k)}\had\widetilde{\mathbf{c}}_t^{(k)},
\label{eq:C-update}\\
\mathbf{h}_t^{(k)}
&=
\mathbf{o}_t^{(k)}\had\tanh(\mathbf{c}_t^{(k)}).
\label{eq:H-update}
\end{align}
The readout
\[
\mathbf{Y}_t^{(k)}
=
\mathbf{h}_t^{(k)}\mathbf{W}_{\mathrm{out}}^{(k)}
+
\mathbf{b}_{\mathrm{out}}^{(k)}
\]
does not depend on $\cK$.

Here \(\had\) denotes elementwise multiplication, and
\(\oslash\) denotes elementwise division; equivalently,
\[
[\mathbf{f}_t^{(k)}]_{ij}
=
\exp\!\left(
-\Delta t / [\boldsymbol{\tau}_t^{(k)}]_{ij}
\right).
\]

\paragraph{Admissible operator perturbations.}

The stability analysis considers a fixed oriented simplicial complex
\(\cK\) and a small admissible perturbation of its weighted topological
operators. Thus \(\widehat{\cK}\) is not an arbitrary second simplicial
complex: it has the same simplex sets, orientations, and boundary sparsity
pattern as \(\cK\), but the nonzero incidence weights are slightly
perturbed.

For each \(k\), let
\[
\widehat{\mathbf{B}}_k
=
\mathbf{B}_k+\Delta\mathbf{B}_k,
\qquad
\operatorname{supp}(\Delta\mathbf{B}_k)
\subseteq
\operatorname{supp}(\mathbf{B}_k),
\]
with
\[
\opnorm{\Delta\mathbf{B}_k}
\le
\eta\, r_k,
\qquad
r_k := \opnorm{\mathbf{B}_k}.
\]
Equivalently, the nonzero entries of \(\mathbf{B}_k\) may be viewed as
weighted incidences whose weights are perturbed by a small relative amount.
For sufficiently small \(\eta\), the incidence pattern and orientations are
preserved.

The associated Hodge Laplacians are assumed to satisfy relative operator
perturbation bounds
\[
\opnorm{
\widehat{\mathbf{L}}_{k}^{\downarrow}
-
\mathbf{L}_{k}^{\downarrow}}
\le
C_L\,\eta\,\opnorm{\mathbf{L}_{k}^{\downarrow}},
\qquad
\opnorm{
\widehat{\mathbf{L}}_{k}^{\uparrow}
-
\mathbf{L}_{k}^{\uparrow}}
\le
C_L\,\eta\,\opnorm{\mathbf{L}_{k}^{\uparrow}},
\]
for a constant \(C_L<\infty\). This covers the case where the perturbed
Laplacians are built from the perturbed weighted boundary operators.
We assume throughout that \(\eta\) is small enough for the perturbed
operators to remain admissible.

\paragraph{Assumptions.}

\begin{assumption}[Perturbation size]
\label{ass:small}
Fix $0<\eta_0<\infty$. The admissible perturbation model above holds with
$0\le\eta\le\eta_0$, and the incidence pattern and orientations are
preserved.
\end{assumption}

\begin{assumption}[Bounded boundary operators]
\label{ass:R-bounded}
There exist finite constants $r_{k,\downarrow}$ and $r_{k,\uparrow}$ such that
\[
\opnorm{\mathbf{B}_k^\top}\le r_{k,\downarrow},
\qquad
\opnorm{\mathbf{B}_{k+1}}\le r_{k,\uparrow}.
\]
\end{assumption}

\begin{assumption}[Finite polynomial filters]
\label{ass:scf}
The polynomial degree $P$ is finite, and all SCF coefficient matrices have
finite operator norm. The degree and coefficients are fixed and identical
in the two runs. No unit-norm constraint is imposed on the resulting SCF
operators.
\end{assumption}

\begin{assumption}[Lipschitz nonlinearities]
\label{ass:lipschitz}
The nonlinearities satisfy: $\sigma$ is $\frac14$-Lipschitz, $\tanh$ is
$1$-Lipschitz, $\mathrm{softplus}$ is $1$-Lipschitz, and
$\mathrm{clamp}$ is $1$-Lipschitz.
\end{assumption}

\begin{assumption}[Bounded inputs and time constants]
\label{ass:inputs-tau}
There exist constants $B_X<\infty$, $0<\tau_{\min}\le\tau_{\max}$, and
$0<\Delta_{\min}\le\Delta_{\max}$ such that
\[
\max_k\norm{\mathbf{X}_t^{(k)}}_F\le B_X
\]
for all $t$, and
\[
0<\tau_{\min}
\le
\boldsymbol{\tau}_t^{(k)}
\le
\tau_{\max},
\qquad
0<\Delta_{\min}
\le
\Delta t
\le
\Delta_{\max}.
\]
Consequently,
\[
\mathbf{f}_t^{(k)}
\le
\gamma
:=
\exp(-\Delta_{\min}/\tau_{\max})
<1
\]
entrywise.
\end{assumption}

\paragraph{Discussion on assumptions.}
Assumptions~\ref{ass:small} and~\ref{ass:R-bounded} specify the admissible
perturbation class. The boundary-operator bounds are finite because the
reference complex is fixed and finite. In Assumption~\ref{ass:scf}, the
filters have finite degree and finitely many finite learned coefficients.
Thus this assumption holds for every fixed STORM model, and no filter
normalization is required.
Assumption~\ref{ass:lipschitz} holds for the nonlinearities used by STORM.
Finally, the experimental inputs form finite normalized sequences, the
timescales are clamped to fixed positive bounds, and the experiments use
$\Delta t=1$, satisfying Assumption~\ref{ass:inputs-tau}. On the resulting
bounded state set, the finite-dimensional one-step map has a finite
Lipschitz constant $q$. The additional requirement $q<1$ is only needed for
the uniform-in-time result; Proposition~\ref{prop:contraction} gives a
sufficient condition for it.

\begin{definition}[State metric and contractivity]
\label{def:state-metric}
For any $\lambda>0$, define the weighted state metric
\[
d_w(S,S')
:=
\max_k\norm{\mathbf{h}^{(k)}-\mathbf{h}^{(k)\prime}}_F
+
\lambda
\max_k\norm{\mathbf{c}^{(k)}-\mathbf{c}^{(k)\prime}}_F .
\]
We say that the one-step STORM map is $q$-Lipschitz in $d_w$ if
\[
d_w(\Phi_{\cK}(S,\mathbf{X}),\Phi_{\cK}(S',\mathbf{X}))
\le
q\,d_w(S,S')
\]
for all states $S,S'$ and admissible inputs $\mathbf{X}$. If $q<1$, we say
that the map is $q$-contractive.
\end{definition}

\paragraph{SCF Stability Lemma.}

\begin{lemma}[SCF stability under admissible operator perturbations]
\label{lem:scf-stab}
Under Assumptions~\ref{ass:small}--\ref{ass:scf} and the admissible
operator perturbation model above, for any multi-order signal with
$\max_k\norm{\mathbf{Z}^{(k)}}_F\le B$,
\begin{equation}
\norm{
\PhiS[k]{\widehat{\cK}}{}[\mathbf{Z}^{(\cdot)}]
-
\PhiS[k]{\cK}{}[\mathbf{Z}^{(\cdot)}]
}_F
\le
c_1B\eta+c_2B\eta^2 .
\label{eq:storm-stab}
\end{equation}
\end{lemma}

\begin{proof}
The isolated self-term in the SCF does not depend on the topology and
therefore cancels. We only need to control the Hodge-filtering and
cross-order injection terms.

\textit{Intra-order terms.}
By the admissible perturbation model,
\[
\opnorm{
\widehat{\mathbf{L}}_{k}^{\downarrow}
-
\mathbf{L}_{k}^{\downarrow}}
\le
C_L\eta\opnorm{\mathbf{L}_{k}^{\downarrow}},
\qquad
\opnorm{
\widehat{\mathbf{L}}_{k}^{\uparrow}
-
\mathbf{L}_{k}^{\uparrow}}
\le
C_L\eta\opnorm{\mathbf{L}_{k}^{\uparrow}} .
\]
For every power $\ell\ge1$, standard telescoping gives
\[
(\widehat{\mathbf{L}})^\ell-\mathbf{L}^\ell
=
\sum_{j=0}^{\ell-1}
(\widehat{\mathbf{L}})^j
(\widehat{\mathbf{L}}-\mathbf{L})
\mathbf{L}^{\ell-1-j}.
\]
Write $\Lambda:=\opnorm{\mathbf L}$ and
$\overline\Lambda:=(1+C_L\eta_0)\Lambda$. The perturbation assumption gives
$\opnorm{\widehat{\mathbf L}}\le\overline\Lambda$. Hence
\[
\opnorm{
(\widehat{\mathbf{L}})^\ell-\mathbf{L}^\ell
}
\le
\ell C_L\eta\Lambda
\max\{\Lambda,\overline\Lambda\}^{\ell-1}
=:C_\ell\eta .
\]
The constant $C_\ell$ is finite and uniform for
$0\le\eta\le\eta_0$. Summing over the finitely many polynomial orders and
using the finite coefficient norms in Assumption~\ref{ass:scf} gives constants
$c_\downarrow^{(1)}$ and $c_\uparrow^{(1)}$ such that the lower and upper
intra-order contributions are bounded by
\[
(c_\downarrow^{(1)}+c_\uparrow^{(1)})B\eta .
\]

\textit{Cross-order injection.}
For the lower injection,
\[
\widetilde{\mathbf{Z}}_{\downarrow}^{(k)}
=
\mathbf{B}_k^\top\mathbf{Z}^{(k-1)},
\qquad
\widehat{\widetilde{\mathbf{Z}}}_{\downarrow}^{(k)}
=
\widehat{\mathbf{B}}_k^\top\mathbf{Z}^{(k-1)} .
\]
Hence
\[
\norm{
\widehat{\widetilde{\mathbf{Z}}}_{\downarrow}^{(k)}
-
\widetilde{\mathbf{Z}}_{\downarrow}^{(k)}
}_F
=
\norm{
\Delta\mathbf{B}_k^\top\mathbf{Z}^{(k-1)}
}_F
\le
\eta r_k B .
\]
The same argument applies to the upper injection through
\(\Delta\mathbf{B}_{k+1}\). For the \(p=0\) injection terms, this directly
gives an \(\mathcal{O}(B\eta)\) contribution. For \(p\ge1\), the difference
also includes the perturbation of the Laplacian polynomial. With
$\widetilde{\mathbf Z}:=\mathbf B^\top\mathbf Z$ and
$\widehat{\widetilde{\mathbf Z}}:=\widehat{\mathbf B}^\top\mathbf Z$,
decompose one such term as
\[
(\widehat{\mathbf{L}})^p\widehat{\widetilde{\mathbf{Z}}}
-
\mathbf{L}^p\widetilde{\mathbf{Z}}
=
\big((\widehat{\mathbf{L}})^p-\mathbf{L}^p\big)
\widetilde{\mathbf{Z}}
+
(\widehat{\mathbf{L}})^p
\big(
\widehat{\widetilde{\mathbf{Z}}}
-
\widetilde{\mathbf{Z}}
\big)
\]
and use
$\norm{\widetilde{\mathbf Z}}_F\le r_kB$,
$\norm{\widehat{\widetilde{\mathbf Z}}-
\widetilde{\mathbf Z}}_F\le\eta r_kB$,
$\opnorm{(\widehat{\mathbf L})^p}\le\overline\Lambda^p$, and the power
bound above. Each injection term is therefore bounded by a finite constant
times $B\eta$, uniformly for $0\le\eta\le\eta_0$. Summing over the finitely
many polynomial orders and coefficient matrices gives a finite constant
$c_{\mathrm{inj}}^{(1)}$.

Combining the intra-order and injection contributions gives
\[
\norm{
\PhiS[k]{\widehat{\cK}}{}[\mathbf{Z}^{(\cdot)}]
-
\PhiS[k]{\cK}{}[\mathbf{Z}^{(\cdot)}]
}_F
\le
c_1B\eta+c_2B\eta^2 ,
\]
with
\[
c_1
=
c_\downarrow^{(1)}
+
c_\uparrow^{(1)}
+
c_{\mathrm{inj}}^{(1)},
\qquad
c_2=0 .
\]
\end{proof}

\paragraph{Proof of Theorem~\ref{thm:stability}.}
\begin{proof}
Fix the simplex correspondence given by the admissible perturbation model
and use it to align the two complexes at each simplex order. By permutation
equivariance (Proposition~\ref{prop:perm-equiv}), we may use this alignment without loss
of generality. Minimizing over $\cP$ can only make the output discrepancy
smaller.

Let $\mathcal{S}_t$ and $\widehat{\mathcal{S}}_t$ denote the full STORM
states on $\cK$ and $\widehat{\cK}$, respectively, and define
\[
e_t
:=
d_w(\mathcal{S}_t,\widehat{\mathcal{S}}_t).
\]
The initial states are aligned, so $e_0=0$.

\textbf{Step 1: Readout.}
For each order $k$,
\[
\mathbf{Y}_t^{(k)}-\widehat{\mathbf{Y}}_t^{(k)}
=
(\mathbf{h}_t^{(k)}-\widehat{\mathbf{h}}_t^{(k)})
\mathbf{W}_{\mathrm{out}}^{(k)}.
\]
With
\[
c_{\mathrm{out}}
:=
\max_k\opnorm{\mathbf{W}_{\mathrm{out}}^{(k)}},
\]
we have
\begin{equation}
\norm{\mathbf{Y}_t-\widehat{\mathbf{Y}}_t}_{\cP}
\le
c_{\mathrm{out}}\sqrt{K+1}\,\bar e_H(t)
\le
c_{\mathrm{out}}\sqrt{K+1}\, e_t.
\label{eq:readout-stacked}
\end{equation}

\textbf{Step 2: Bounded states.}
Since $\mathbf{f}_t^{(k)}\le\gamma<1$ entrywise and
$\norm{\mathbf{i}_t^{(k)}\had\widetilde{\mathbf{c}}_t^{(k)}}_\infty\le1$,
\eqref{eq:C-update} gives
\[
\norm{\mathbf{c}_t^{(k)}}_\infty
\le
\gamma\norm{\mathbf{c}_{t-1}^{(k)}}_\infty+1.
\]
Since $\mathbf{c}_0^{(k)}=0$, this yields
\[
\norm{\mathbf{c}_t^{(k)}}_\infty
\le
B_c
:=
\frac{1}{1-\gamma}.
\]
Moreover, $\norm{\mathbf{h}_t^{(k)}}_\infty\le1$ because
$\mathbf{h}_t^{(k)}=\mathbf{o}_t^{(k)}\had\tanh(\mathbf{c}_t^{(k)})$.

\textbf{Step 3: One-step perturbation.}
Introduce the intermediate state
\[
\widetilde{\mathcal{S}}_t
:=
\Phi_\cK(\widehat{\mathcal{S}}_{t-1},\mathbf{X}_t),
\]
namely the state obtained by applying the unperturbed topology $\cK$ to the
perturbed previous state $\widehat{\mathcal{S}}_{t-1}$ with the same
input. Then
\[
e_t
=
d_w(\mathcal{S}_t,\widehat{\mathcal{S}}_t)
\le
d_w(\mathcal{S}_t,\widetilde{\mathcal{S}}_t)
+
d_w(\widetilde{\mathcal{S}}_t,\widehat{\mathcal{S}}_t).
\]
By the assumed $q$-Lipschitz property of the state map in
Definition~\ref{def:state-metric},
\[
d_w(\mathcal{S}_t,\widetilde{\mathcal{S}}_t)
\le
q e_{t-1}.
\]
For the second term, $\widetilde{\mathcal{S}}_t$ and
$\widehat{\mathcal{S}}_t$ share the same previous state
$\widehat{\mathcal{S}}_{t-1}$ but evolve under $\cK$ and $\widehat{\cK}$,
respectively. For each gate $g\in\{i,z,o,\tau\}$ and order $k$, the
pre-activation difference
$\mathbf{G}_{g,t}^{(k)}(\cK)-\mathbf{G}_{g,t}^{(k)}(\widehat{\cK})$ is
bounded by Lemma~\ref{lem:scf-stab} applied to both the input and
hidden-state branches, with signal bounds $B_X$ for the input branch and
$B_H:=\max_k\sqrt{N_kF_h}$ for the hidden-state branch, since
$\|\mathbf h_t^{(k)}\|_\infty\le1$ implies
$\|\mathbf h_t^{(k)}\|_F\le\sqrt{N_kF_h}$.
The factor $B_H$ is absorbed into the constants $\kappa,\kappa'$.
Propagating through the Lipschitz gate nonlinearities
(Assumption~\ref{ass:lipschitz}) and the Hadamard-product structure of the
cell update, following the same term-by-term decomposition as in the
contraction proof of Proposition~\ref{prop:contraction}, yields finite
constants $\kappa,\kappa'$ such that
\begin{equation}\label{eq:state-recursion}
d_w(\widetilde{\mathcal{S}}_t,\widehat{\mathcal{S}}_t)
\le
\kappa\eta+\kappa'\eta^2.
\end{equation}

\textbf{Step 4: Error recursion.}
Iterating~\eqref{eq:state-recursion} and using $e_0=0$ gives
\begin{equation}
e_t
\le
(\kappa\eta+\kappa'\eta^2)
\sum_{s=0}^{t-1}q^s .
\label{eq:unrolled}
\end{equation}
Combining~\eqref{eq:readout-stacked} and~\eqref{eq:unrolled} yields
\[
\norm{\mathbf{Y}_t-\widehat{\mathbf{Y}}_t}_{\cP}
\le
C_{\mathrm{out}}(\kappa\eta+\kappa'\eta^2)
\sum_{s=0}^{t-1}q^s,
\]
where $C_{\mathrm{out}} := c_{\mathrm{out}}\sqrt{K+1}$.
If $q\le1$, then $\sum_{s=0}^{t-1}q^s\le t$, so
\[
\norm{\mathbf{Y}_t-\widehat{\mathbf{Y}}_t}_{\cP}
\le
\mathsf{C}\,t\,\eta+\mathsf{C}'\,t\,\eta^2,
\]
with $\mathsf{C} := C_{\mathrm{out}}\kappa$ and
$\mathsf{C}' := C_{\mathrm{out}}\kappa'$.
\end{proof}

\paragraph{Contraction Condition.}

\begin{proposition}[Sufficient condition for contraction]
\label{prop:contraction}
Let
\[
\gamma:=\exp(-\Delta_{\min}/\tau_{\max})<1,
\qquad
W_{\mathrm{op}}
:=
\max_{k,g}\opnorm{\PhiS[k]{\cK}{H,g}},
\]
and define
\[
\alpha
:=
\left(c_F B_c+\frac54\right)W_{\mathrm{op}},
\qquad
\beta
:=
\frac14 W_{\mathrm{op}},
\qquad
c_F
:=
\frac{\Delta_{\max}}{\tau_{\min}^2},
\qquad
B_c
:=
\frac{1}{1-\gamma}.
\]
For two trajectories driven by the same inputs with
\[
\norm{\mathbf{c}_t^{(k)}}_\infty,
\norm{\mathbf{c}_t^{(k)\prime}}_\infty
\le
B_c,
\]
the one-step error dynamics satisfy
\begin{equation}
\begin{pmatrix}
\bar e_C(t)\\
\bar e_H(t)
\end{pmatrix}
\le
\underbrace{
\begin{pmatrix}
\gamma & \alpha\\
\gamma & \alpha+\beta
\end{pmatrix}
}_{=:\mathbf{M}}
\begin{pmatrix}
\bar e_C(t-1)\\
\bar e_H(t-1)
\end{pmatrix}.
\label{eq:transition-matrix}
\end{equation}
A sufficient condition for $\rho(\mathbf{M})<1$ is
\begin{equation}
\gamma+\alpha+\beta<1+\gamma\beta .
\label{eq:sufficient-contraction}
\end{equation}
Equivalently, it is sufficient that
\[
W_{\mathrm{op}} < W_{\mathrm{crit}}
:=
\frac{1-\gamma}
{c_F B_c+\frac32-\frac{\gamma}{4}}.
\]
When this holds, for every $q\in(\rho(\mathbf{M}),1)$, there exists
$\lambda>0$ such that the one-step STORM map is $q$-contractive in the
metric $d_w$ of Definition~\ref{def:state-metric}.
\end{proposition}

\begin{proof}
Define the order-wise state errors
\[
\bar e_C(t)
:=
\max_k\norm{\mathbf{c}_t^{(k)}-\mathbf{c}_t^{(k)\prime}}_F,
\qquad
\bar e_H(t)
:=
\max_k\norm{\mathbf{h}_t^{(k)}-\mathbf{h}_t^{(k)\prime}}_F .
\]

\textbf{Cell-state error.}
From~\eqref{eq:C-update},
\[
\mathbf{c}_t^{(k)}-\mathbf{c}_t^{(k)\prime}
=
\underbrace{
\mathbf{f}_t^{(k)}
\had
\left(
\mathbf{c}_{t-1}^{(k)}
-
\mathbf{c}_{t-1}^{(k)\prime}
\right)
}_{\text{(I)}}
+
\underbrace{
\left(
\mathbf{f}_t^{(k)}
-
\mathbf{f}_t^{(k)\prime}
\right)
\had
\mathbf{c}_{t-1}^{(k)\prime}
}_{\text{(II)}}
+
\underbrace{
\mathbf{i}_t^{(k)}
\had
\widetilde{\mathbf{c}}_t^{(k)}
-
\mathbf{i}_t^{(k)\prime}
\had
\widetilde{\mathbf{c}}_t^{(k)\prime}
}_{\text{(III)}} .
\]

\emph{Term (I).}
Since $\norm{\mathbf{f}_t^{(k)}}_\infty\le\gamma$, we have
\[
\norm{\text{(I)}}_F
\le
\gamma
\norm{
\mathbf{c}_{t-1}^{(k)}
-
\mathbf{c}_{t-1}^{(k)\prime}
}_F
\le
\gamma \bar e_C(t-1).
\]

\emph{Term (II).}
Using $\norm{\mathbf{c}_{t-1}^{(k)\prime}}_\infty\le B_c$, we obtain
\[
\norm{\text{(II)}}_F
\le
B_c
\norm{
\mathbf{f}_t^{(k)}
-
\mathbf{f}_t^{(k)\prime}
}_F .
\]
The map $\mathbf{G}_\tau\mapsto\mathbf{f}$ is $c_F$-Lipschitz, because
the softplus and clamp maps are $1$-Lipschitz and the derivative of
$\tau\mapsto\exp(-\Delta t/\tau)$ is bounded by $c_F$ on the admissible
interval. Moreover, by definition of $W_{\mathrm{op}}$,
\[
\opnorm{\PhiS[k]{\cK}{H,\tau}}
\le
W_{\mathrm{op}} .
\]
Therefore
\[
\norm{\text{(II)}}_F
\le
B_c c_F W_{\mathrm{op}}\bar e_H(t-1).
\]

\emph{Term (III).}
Add and subtract
$\mathbf{i}_t^{(k)\prime}\had\widetilde{\mathbf{c}}_t^{(k)}$. Then
\[
\begin{aligned}
\norm{\text{(III)}}_F
&\le
\norm{
\left(
\mathbf{i}_t^{(k)}
-
\mathbf{i}_t^{(k)\prime}
\right)
\had
\widetilde{\mathbf{c}}_t^{(k)}
}_F\\
&\quad+
\norm{
\mathbf{i}_t^{(k)\prime}
\had
\left(
\widetilde{\mathbf{c}}_t^{(k)}
-
\widetilde{\mathbf{c}}_t^{(k)\prime}
\right)
}_F .
\end{aligned}
\]
Since
$\norm{\widetilde{\mathbf{c}}_t^{(k)}}_\infty\le1$,
$\norm{\mathbf{i}_t^{(k)\prime}}_\infty\le1$,
$\sigma$ is $1/4$-Lipschitz, $\tanh$ is $1$-Lipschitz, and
$\opnorm{\PhiS[k]{\cK}{H,i}}\le W_{\mathrm{op}}$,
$\opnorm{\PhiS[k]{\cK}{H,c}}\le W_{\mathrm{op}}$,
we obtain
\[
\norm{\text{(III)}}_F
\le
\frac54 W_{\mathrm{op}}\bar e_H(t-1).
\]

Combining terms (I)--(III) and taking the maximum over $k$:
\[
\bar e_C(t)
\le
\gamma \bar e_C(t-1)
+
\alpha \bar e_H(t-1).
\]

\textbf{Hidden-state error.}
From~\eqref{eq:H-update}, adding and subtracting
$\mathbf{o}_t^{(k)\prime}\had\tanh(\mathbf{c}_t^{(k)})$:
\[
\begin{aligned}
\norm{
\mathbf{h}_t^{(k)}
-
\mathbf{h}_t^{(k)\prime}
}_F
&\le
\norm{
\left(
\mathbf{o}_t^{(k)}
-
\mathbf{o}_t^{(k)\prime}
\right)
\had
\tanh(\mathbf{c}_t^{(k)})
}_F\\
&\quad+
\norm{
\mathbf{o}_t^{(k)\prime}
\had
\left[
\tanh(\mathbf{c}_t^{(k)})
-
\tanh(\mathbf{c}_t^{(k)\prime})
\right]
}_F .
\end{aligned}
\]
Using the same Lipschitz bounds and $\opnorm{\PhiS[k]{\cK}{H,o}}\le
W_{\mathrm{op}}$:
\[
\bar e_H(t)
\le
\gamma\bar e_C(t-1)
+
(\alpha+\beta)\bar e_H(t-1).
\]
Together with the cell-state bound, this
gives~\eqref{eq:transition-matrix}.

\textbf{Spectral analysis.}
The characteristic polynomial of $\mathbf{M}$ is
$\mu^2-p\mu+r=0$ with $p:=\gamma+\alpha+\beta$ and $r:=\gamma\beta$.
By the Jury criterion, $\rho(\mathbf{M})<1$ if $p<1+r$ and $r<1$.
The first condition is exactly~\eqref{eq:sufficient-contraction}, and it
implies $r=\gamma\beta<1$. Solving for $W_{\mathrm{op}}$:
\[
\left(c_F B_c+\frac32-\frac{\gamma}{4}\right)W_{\mathrm{op}}
<
1-\gamma,
\]
which gives $W_{\mathrm{op}} < W_{\mathrm{crit}}$.

\textbf{Contractive metric.}
Fix $q\in(\rho(\mathbf{M}),1)$. Since $\mathbf{M}$ is entrywise
nonnegative and $q>\rho(\mathbf{M})$, the matrix
$q\mathbf{I}-\mathbf{M}^\top$ is a nonsingular $M$-matrix, so
$\mathbf{v} := (q\mathbf{I}-\mathbf{M}^\top)^{-1}\mathbf{1}$
is entrywise positive. After rescaling, $\mathbf{v}=(\lambda,1)^\top$
for some $\lambda>0$, and
$d_w(\mathcal{S}_t,\mathcal{S}_t') =
\lambda\bar e_C(t)+\bar e_H(t) = \mathbf{v}^\top\mathbf{e}(t)$.
Using the error recursion:
\[
d_w(\mathcal{S}_t,\mathcal{S}_t')
=
\mathbf{v}^\top\mathbf{e}(t)
\le
\mathbf{v}^\top\mathbf{M}\mathbf{e}(t-1)
=
(\mathbf{M}^\top\mathbf{v})^\top\mathbf{e}(t-1)
\le
q\,d_w(\mathcal{S}_{t-1},\mathcal{S}_{t-1}').
\]
\end{proof}

\begin{remark}[Contraction condition]
Proposition~\ref{prop:contraction} gives a sufficient condition for
uniform-in-time stability. We did not enforce this condition during training,
and our experiments did not use spectral normalization or a contraction
penalty. The finite-horizon result in Theorem~\ref{thm:stability} does not
require this condition.
\end{remark}

\paragraph{BIBO Stability.}
\begin{theorem}[BIBO Stability]
\label{thm:stability-bibo}
Under Assumptions~\ref{ass:small}--\ref{ass:inputs-tau} and the contraction
condition $W_{\mathrm{op}}<W_{\mathrm{crit}}$, running STORM with identical
parameters on $\cK$ and $\widehat{\cK}$ from the same zero initial state and
with the same input sequence yields constants
$C_{\mathrm{BIBO}},C'_{\mathrm{BIBO}}<\infty$, independent of $t$, such
that, for every $t\ge1$,
\[
\norm{\mathbf{Y}_t-\widehat{\mathbf{Y}}_t}_{\cP}
\le
C_{\mathrm{BIBO}}\eta+C'_{\mathrm{BIBO}}\eta^2.
\]
\end{theorem}

\begin{proof}
The contraction condition $W_{\mathrm{op}} < W_{\mathrm{crit}}$ assumed in
Theorem~\ref{thm:stability-bibo} ensures, by
Proposition~\ref{prop:contraction}, that the one-step STORM state map is
$q$-contractive in $d_w$ for some $q<1$. Applying
Theorem~\ref{thm:stability} with this $q$ and using
\[
\sum_{s=0}^{t-1}q^s
\le
\frac{1}{1-q},
\]
we obtain
\[
\norm{\mathbf{Y}_t-\widehat{\mathbf{Y}}_t}_{\cP}
\le
\frac{C_{\mathrm{out}}\kappa}{1-q}\,\eta
+
\frac{C_{\mathrm{out}}\kappa'}{1-q}\,\eta^2
=:
C_{\mathrm{BIBO}}\,\eta + C'_{\mathrm{BIBO}}\,\eta^2,
\]
uniformly in $t$.
\end{proof}

\begin{remark}[Comparison with graph stability results]
Related stability results for graph neural networks are given by ~\cite{gama2020stability}. For recurrent graph models, the GRNN
stability bound of ~\cite{ruiz2020gated} grows as
$\mathcal O(t^2\eta)$: the $t^2$ term arises from state perturbations
accumulating over time and from a topology-dependent readout. In STORM, the
readout is topology-independent, and the recurrent forget gate controls how
topology perturbations accumulate. Under the non-expansive condition
$q\le1$, Theorem~\ref{thm:stability} gives at most linear growth,
$\mathcal O(t\eta)$. Under the stricter contraction condition of
Proposition~\ref{prop:contraction}, the geometric accumulation is summable
and the bound becomes uniform in time, $\mathcal O(\eta)$, in the BIBO
regime of Theorem~\ref{thm:stability-bibo}. Thus, stronger contraction
improves robustness to persistent topology perturbations, although imposing
too strong a contraction may reduce the model's ability to retain long-range
state information.
\end{remark}
\subsection{Generalization Bound via Rademacher Complexity}
\label{app:generalization}
We prove the finite-horizon generalization bound in
Theorem~\ref{thm:generalization}. The main idea is to control how a change in
the shared STORM parameters affects the final prediction. We first show that
the recurrent states remain bounded, then bound the sensitivity of one STORM
update to changes in the state and in the recurrent parameters. Unrolling
these bounds over $T$ steps gives a Lipschitz bound for the predictor with
respect to its parameters, which we use to control the Rademacher complexity
of the loss class.

\paragraph{Setting.}
Let $\cK$ be a fixed simplicial complex of maximum order $K$. Let
$\mathcal F_T=\{f_\theta:\theta\in\Theta\}$ denote the class of STORM
predictors mapping an input sequence $\mathbf X_{1:T}$ to
$\mathbf Y_T=f_\theta(\mathbf X_{1:T})$ through the STORM recurrence
\eqref{eq:C-update}--\eqref{eq:H-update} and the linear readout.

For a predictor $f_\theta$, let
\[
R(f_\theta)
:=
\mathbb E_{(\mathbf X,\mathbf Y^*)\sim\mathcal D}
[\ell(f_\theta(\mathbf X),\mathbf Y^*)]
\]
denote the expected risk and
\[
\widehat R_M(f_\theta)
:=
\frac1M\sum_{m=1}^M
\ell(f_\theta(\mathbf X^{(m)},\mathbf Y^{*(m)}))
\]
the empirical risk.

\paragraph{Assumptions.}

\begin{assumption}[Independent trajectories]
\label{ass:gen-iid}
The training sample
\[
\left\{(\mathbf X_{1:T}^{(m)},\mathbf Y^{*(m)})\right\}_{m=1}^M
\]
consists of $M$ input--target pairs drawn independently from the same
distribution $\mathcal D$.
\end{assumption}

\begin{assumption}[Bounded inputs]
\label{ass:gen-input-bounded}
For every simplex order $k$, there exists $B_{X,k}<\infty$ such
that
\[
\|\mathbf X_t^{(k)}\|_F\le B_{X,k}
\]
almost surely for every $t$.
\end{assumption}

\begin{assumption}[Bounded Lipschitz loss]
\label{ass:gen-loss}
The loss $\ell(\widehat{\mathbf Y},\mathbf Y^*)$ takes values in
$[0,B_\ell]$ and is $L_\ell$-Lipschitz in its prediction argument with
respect to the stacked Frobenius norm
\[
\|\mathbf Y\|_{\mathrm{stk}}
:=
\left(\sum_{k=0}^K\|\mathbf Y^{(k)}\|_F^2\right)^{1/2}.
\]
\end{assumption}

\begin{assumption}[Bounded parameter class]
\label{ass:gen-param-class}
The complete trainable parameter class
$\Theta\subset\mathbb R^d$, containing the recurrent and readout parameters,
is nonempty, fixed independently of the observed training sample, and has
finite Euclidean diameter
\[
D_\Theta
:=
\sup_{\theta,\theta'\in\Theta}\|\theta-\theta'\|_2
<\infty.
\]
The Euclidean norm is obtained by concatenating all scalar parameter entries.
We write $\theta=(\theta_{\mathrm{rec}},\theta_{\mathrm{out}})$. Since
$\Theta$ is nonempty and has finite diameter, all parameter blocks are
uniformly bounded over $\Theta$.
\end{assumption}

\begin{assumption}[Initialization, timescales, and timesteps]
\label{ass:gen-timescale}
The recurrent state is initialized at
$\mathcal S_0=\mathbf0$. The recurrent timescales satisfy entrywise
\[
0<\tau_{\min}\le \boldsymbol\tau_t^{(k)}\le\tau_{\max}<\infty,
\]
and
\[
0<\Delta_{\min}\le\Delta t\le\Delta_{\max}<\infty.
\]
The STORM timescale map is the clamped softplus map defined in the model and
is therefore $1$-Lipschitz. The bounds and timestep specification are fixed
independently of the parameters and the observed training sample, and
parameter comparisons use the same timestep at each update.
\end{assumption}

\begin{assumption}[Fixed finite topology]
\label{ass:gen-topology}
The simplicial complex and its operators are fixed, finite, and
independent of the observed training sample. The architecture, including the
hidden width $H$, polynomial degree $P$, and injection configuration, is also
fixed. Define
\[
\Lambda_{k,\downarrow}:=\|\mathbf L_k^\downarrow\|_{\mathrm{op}},
\qquad
\Lambda_{k,\uparrow}:=\|\mathbf L_k^\uparrow\|_{\mathrm{op}},
\]
and
\[
r_{k,\downarrow}:=\|\mathbf B_k^\top\|_{\mathrm{op}},
\qquad
r_{k,\uparrow}:=\|\mathbf B_{k+1}\|_{\mathrm{op}},
\]
with nonexistent operators omitted.
\end{assumption}

\paragraph{Notation.}
For a collection of matrices, write
\[
\|\mathbf Z\|_{F,\max}:=\max_{0\le k\le K}\|\mathbf Z^{(k)}\|_F.
\]
For a matrix, $\|\mathbf A\|_\infty:=\max_{i,j}|A_{ij}|$. We use
\[
\|\mathbf A\odot\mathbf B\|_F
\le
\|\mathbf A\|_\infty\|\mathbf B\|_F
\]
throughout.

Let $\Phi_\theta(\mathcal S,\mathbf X)$ denote one STORM update; it depends
only on $\theta_{\mathrm{rec}}$. For two recurrent states
$\mathcal S=(\mathbf h,\mathbf c)$ and
$\mathcal S'=(\mathbf h',\mathbf c')$, define
\[
\bar e_H(\mathcal S,\mathcal S')
:=
\max_{0\le k\le K}
\|\mathbf h^{(k)}-\mathbf h^{(k)\prime}\|_F,
\]
\[
\bar e_C(\mathcal S,\mathcal S')
:=
\max_{0\le k\le K}
\|\mathbf c^{(k)}-\mathbf c^{(k)\prime}\|_F,
\]
and, for $\lambda>0$,
\begin{equation}
 d_w(\mathcal S,\mathcal S')
 :=
 \bar e_H(\mathcal S,\mathcal S')
 +\lambda\bar e_C(\mathcal S,\mathcal S').
\label{eq:gen-weighted-metric}
\end{equation}
Let $\eta_X,\eta_H\in\{0,1\}$ indicate whether cross-order injection is
active in the input and hidden branches, respectively. All constants below
are uniform over $\Theta$ and the admissible inputs.
\subsubsection{Bounded reachable states}
Define
\begin{equation}
\gamma := \exp\!\left( -\frac{\Delta_{\min}}{\tau_{\max}} \right) <1, \qquad B_c :=
\frac{1}{1-\gamma}.
\label{eq:gamma-Bc-gen}
\end{equation}
Consider
\begin{equation}
\mathfrak S := \left\{ (\mathbf h,\mathbf c): \max_k\|\mathbf h^{(k)}\|_\infty\le1,\;
\max_k\|\mathbf c^{(k)}\|_\infty\le B_c \right\}.
\label{eq:reachable-set}
\end{equation}

\begin{lemma}[Invariant bounded state set]
\label{lem:invariant-state-set}
For every admissible input and every $\theta\in\Theta$,
\[
\Phi_\theta(\mathfrak S,\mathbf X) \subseteq \mathfrak S.
\]
Consequently, since $\mathcal S_0=\mathbf0\in\mathfrak S$,
\[
\|\mathbf c_t^{(k)}\|_\infty \le B_c, \qquad \|\mathbf h_t^{(k)}\|_\infty \le 1
\]
for every $t,k$. In particular,
\begin{equation}
\|\mathbf h_t^{(k)}\|_F \le B_{H,k} := \sqrt{n_kH}.
\label{eq:BHk}
\end{equation}
\end{lemma}

\begin{proof}
By ~\ref{ass:gen-timescale},
\[
0< [\mathbf f_t^{(k)}]_{ij} = \exp\!\left( -\frac{\Delta t}
{[\boldsymbol\tau_t^{(k)}]_{ij}} \right) \le \gamma.
\]
Moreover,
\[
0<[\mathbf i_t^{(k)}]_{ij}<1, \qquad |[\widetilde{\mathbf c}_t^{(k)}]_{ij}| \le1.
\]
Therefore, whenever
$\|\mathbf c_{t-1}^{(k)}\|_\infty\le B_c$,
\[
\begin{aligned}
\|\mathbf c_t^{(k)}\|_\infty &\le \gamma \|\mathbf c_{t-1}^{(k)}\|_\infty + 1
\\
&\le \gamma B_c+1 = B_c.
\end{aligned}
\]
For the hidden state,
\[
\mathbf h_t^{(k)} = \mathbf o_t^{(k)} \odot \tanh(\mathbf c_t^{(k)}),
\]
whose two factors have entrywise absolute value at most one. Thus
\[
\|\mathbf h_t^{(k)}\|_\infty\le1.
\]
Hence $\mathfrak S$ is invariant. Since
$\mathcal S_0=\mathbf0\in\mathfrak S$, the result follows by induction.
The Frobenius bound follows from
\[
\|\mathbf h_t^{(k)}\|_F \le \sqrt{n_kH} \|\mathbf h_t^{(k)}\|_\infty.
\]
\end{proof}

\subsubsection{Forget-map sensitivity}
For fixed $\Delta>0$, let
\[
F_\Delta(\tau) = e^{-\Delta/\tau}.
\]
Then
\[
F_\Delta'(\tau) = \frac{\Delta}{\tau^2} e^{-\Delta/\tau}.
\]
Hence
\[
|F_\Delta'(\tau)| \le \frac{\Delta_{\max}}{\tau_{\min}^2}.
\]
Alternatively, setting $y=\Delta/\tau$,
\[
\frac{\Delta}{\tau^2}e^{-\Delta/\tau} = \frac{y^2e^{-y}}{\Delta},
\]
and
\[
\sup_{y>0}y^2e^{-y} = \frac4{e^2}.
\]
Thus we may take
\begin{equation}
c_F := \min\left\{ \frac{\Delta_{\max}}{\tau_{\min}^2}, \frac4{e^2\Delta_{\min}}
\right\}.
\label{eq:cF-gen}
\end{equation}
Since softplus and clamp are both $1$-Lipschitz,
\begin{equation}
\|\mathbf f-\mathbf f'\|_F \le c_F \|\mathbf G_\tau-\mathbf G_\tau'\|_F.
\label{eq:forget-Lipschitz-gen}
\end{equation}
\subsubsection{State sensitivity}
With the time index omitted, the gate pre-activations are
\[
\mathbf G_g^{(k)}
=
\PhiS[k]{\cK}{H,g}(\theta)[\mathbf h^{(\cdot)}]
+
\PhiS[k]{\cK}{X,g}(\theta)[\mathbf X^{(\cdot)}]
+
\mathbf1_{n_k}(\mathbf b_g^{(k)})^\top,
\qquad g\in\{i,z,o,\tau\},
\]
where the two branch operators are the simplicial filters defined in the
method.

For a branch operator mapping a collection of source-order matrices to
an order-$k$ matrix, its induced norm is
\[
\opnorm{\PhiS[k]{\cK}{H,g}(\theta)} :=\sup_{\mathbf Z\ne0}
\frac{\|\PhiS[k]{\cK}{H,g}(\theta)[\mathbf Z]\|_F} {\|\mathbf Z\|_{F,\max}}.
\]
For each gate $g\in\{i,z,o,\tau\}$, define a bound over the whole
parameter class:
\begin{equation}
\overline W_g := \sup_{\theta\in\Theta} \max_{0\le k\le K} \opnorm{
\PhiS[k]{\cK}{H,g}(\theta) }.
\label{eq:Wbar-generalization}
\end{equation}
These quantities are finite by and ~\ref{ass:gen-topology}.
For the STORM filters, an explicit upper bound is
\begin{align}
\omega_{g,k}(\theta) :={}& \|\mathbf\Theta_{g,H,\mathrm{id}}^{(k)}\|_{\mathrm{op}}
\nonumber\\
&+ \mathbf1_{\{k\ge1\}} \sum_{p=1}^{P} \Lambda_{k,\downarrow}^{p}
\|\mathbf\Theta_{g,H,\downarrow,p}^{(k)}\|_{\mathrm{op}}
\nonumber\\
&+ \mathbf1_{\{k\le K-1\}} \sum_{p=1}^{P} \Lambda_{k,\uparrow}^{p}
\|\mathbf\Theta_{g,H,\uparrow,p}^{(k)}\|_{\mathrm{op}}
\nonumber\\
&+ \eta_H\mathbf1_{\{k\ge1\}} r_{k,\downarrow} \sum_{p=0}^{P} \Lambda_{k,\downarrow}^{p}
\| \mathbf\Theta_{g,H,\mathrm{inj},\downarrow,p}^{(k)} \|_{\mathrm{op}}
\nonumber\\
&+ \eta_H\mathbf1_{\{k\le K-1\}} r_{k,\uparrow} \sum_{p=0}^{P} \Lambda_{k,\uparrow}^{p}
\| \mathbf\Theta_{g,H,\mathrm{inj},\uparrow,p}^{(k)} \|_{\mathrm{op}},
\label{eq:omega-gk-gen}
\end{align}
for which
\[
\opnorm{\PhiS[k]{\cK}{H,g}(\theta)} \le \omega_{g,k}(\theta).
\]
Define
\begin{equation}
\alpha := B_c c_F\overline W_\tau + \frac14\overline W_i + \overline W_z, \qquad \beta
:= \frac14\overline W_o.
\label{eq:alpha-beta-gen}
\end{equation}

\begin{lemma}[Uniform state sensitivity on the invariant set]
\label{lem:state-sensitivity-gen}
For every $\lambda>0$, every $\theta\in\Theta$, every admissible input
$\mathbf X$, and every
$\mathcal S,\mathcal S'\in\mathfrak S$,
\[
d_w( \Phi_\theta(\mathcal S,\mathbf X), \Phi_\theta(\mathcal S',\mathbf X) ) \le
q_\lambda d_w(\mathcal S,\mathcal S'),
\]
where
\begin{equation}
q_\lambda := \max\left\{ \gamma\left(1+\frac1\lambda\right), \alpha(1+\lambda)+\beta
\right\}.
\label{eq:q-lambda-gen}
\end{equation}
\end{lemma}

\begin{proof}
Let
\[
\bar e_C = \bar e_C(\mathcal S,\mathcal S'), \qquad \bar e_H = \bar e_H(\mathcal
S,\mathcal S').
\]
For any order $k$,
\[
\begin{aligned}
\mathbf c^{(k)+} - \mathbf c^{(k)\prime+} ={}& \mathbf f^{(k)} \odot ( \mathbf
c^{(k)}-\mathbf c^{(k)\prime} )
\\
&+ ( \mathbf f^{(k)}-\mathbf f^{(k)\prime} ) \odot \mathbf c^{(k)\prime}
\\
&+ \mathbf i^{(k)} \odot \widetilde{\mathbf c}^{(k)} - \mathbf i^{(k)\prime} \odot
\widetilde{\mathbf c}^{(k)\prime}.
\end{aligned}
\]
The first term is bounded by
\[
\gamma\bar e_C.
\]
Since
$\mathcal S'\in\mathfrak S$,
the second satisfies
\[
\begin{aligned}
\| ( \mathbf f^{(k)}-\mathbf f^{(k)\prime} ) \odot \mathbf c^{(k)\prime} \|_F &\le B_c
c_F \| \mathbf G_\tau^{(k)} - \mathbf G_\tau^{(k)\prime} \|_F
\\
&\le B_c c_F \overline W_\tau \bar e_H.
\end{aligned}
\]
For the final term, add and subtract
$\mathbf i^{(k)\prime}\odot
\widetilde{\mathbf c}^{(k)}$. Using the $1/4$-Lipschitzness of sigmoid
and the $1$-Lipschitzness of $\tanh$,
\[
\begin{aligned}
& \| \mathbf i^{(k)} \odot \widetilde{\mathbf c}^{(k)} - \mathbf i^{(k)\prime} \odot
\widetilde{\mathbf c}^{(k)\prime} \|_F
\\
&\le \left( \frac14\overline W_i + \overline W_z \right) \bar e_H.
\end{aligned}
\]
Hence
\begin{equation}
\bar e_C^+ \le \gamma\bar e_C + \alpha\bar e_H.
\label{eq:cell-state-sensitivity-gen}
\end{equation}
For the hidden state,
\[
\mathbf h^{(k)+} = \mathbf o^{(k)} \odot \tanh(\mathbf c^{(k)+}),
\]
which yields
\[
\bar e_H^+ \le \bar e_C^+ + \frac14\overline W_o\bar e_H \le \gamma\bar e_C +
(\alpha+\beta)\bar e_H.
\]
Therefore
\[
\begin{aligned}
d_w^+ &= \bar e_H^+ + \lambda\bar e_C^+
\\
&\le \gamma(1+\lambda)\bar e_C + [\alpha(1+\lambda)+\beta]\bar e_H
\\
&\le q_\lambda ( \lambda\bar e_C+\bar e_H ),
\end{aligned}
\]
which proves the claim.
\end{proof}

Thus $q_\lambda$ bounds how much a state difference can change in one
update. When $q_\lambda<1$, the update contracts in the distance $d_w$.

\begin{lemma}[Condition for $q_\lambda<1$]
\label{lem:q-less-one}
There exists $\lambda>0$ such that $q_\lambda<1$ if and only if
\begin{equation}
\alpha < (1-\gamma)(1-\beta),
\label{eq:contractivity-condition-gen}
\end{equation}
equivalently
\[
\gamma+\alpha+\beta < 1+\gamma\beta.
\]
\end{lemma}

\begin{proof}
The condition $q_\lambda<1$ requires simultaneously
\[
\lambda > \frac{\gamma}{1-\gamma}
\]
and, for $\alpha>0$,
\[
\lambda < \frac{1-\beta}{\alpha}-1.
\]
An admissible $\lambda$ exists exactly when
\[
\frac{\gamma}{1-\gamma} < \frac{1-\beta}{\alpha}-1,
\]
which rearranges to
\[
\alpha < (1-\gamma)(1-\beta).
\]
If $\alpha=0$, then
$q_\lambda=\max\{\gamma(1+1/\lambda),\beta\}$, so a suitable $\lambda$
exists exactly when $\beta<1$. The equivalent second form follows by expansion.
This characterizes when the stated bound $q_\lambda$ is below one;
the actual recurrence may contract even when this bound is at least one.
\end{proof}

\begin{remark}[Status of the contraction condition]
Condition~\eqref{eq:contractivity-condition-gen} characterizes when the
uniform upper bound $q_\lambda$ is below one. It is not required for the
finite-horizon theorem and is used only for the sequence-length-independent
case. Since $q_\lambda$ is an upper bound, the actual recurrence may still
contract even when $q_\lambda\ge1$.
\end{remark}

\subsubsection{Sensitivity to the shared parameters}
The generalization argument requires a bound on how the predictor changes when
its trainable parameters change. Because the recurrent parameters are shared
across time, the same parameter perturbation affects every STORM update. We
first bound its effect on one update and then accumulate this effect over the
sequence using the state-sensitivity bound above.

To obtain the one-step bound, suppose a filter branch receives matrices with
$\|\mathbf Z^{(k)}\|_F\le B_k$, and write $B=(B_0,\ldots,B_K)$.
For $\eta\in\{0,1\}$, define
\begin{align}
\Xi_k^2(B,\eta) :={}& B_k^2 \left[ 1 + \mathbf1_{\{k\ge1\}} \sum_{p=1}^{P}
\Lambda_{k,\downarrow}^{2p} + \mathbf1_{\{k\le K-1\}} \sum_{p=1}^{P}
\Lambda_{k,\uparrow}^{2p} \right]
\nonumber\\
&+ \eta\mathbf1_{\{k\ge1\}} r_{k,\downarrow}^2B_{k-1}^2 \sum_{p=0}^{P}
\Lambda_{k,\downarrow}^{2p}
\nonumber\\
&+ \eta\mathbf1_{\{k\le K-1\}} r_{k,\uparrow}^2B_{k+1}^2 \sum_{p=0}^{P}
\Lambda_{k,\uparrow}^{2p}.
\label{eq:Xi-gen}
\end{align}
Let
\[
B_X=(B_{X,0},\ldots,B_{X,K}), \qquad B_H=(B_{H,0},\ldots,B_{H,K}),
\]
and define
\begin{equation}
A_{\mathrm{rec}} := \max_k \left[ \Xi_k^2(B_X,\eta_X) + \Xi_k^2(B_H,\eta_H) + n_k
\right]^{1/2}.
\label{eq:Arec-gen}
\end{equation}
The term $n_k$ accounts for the broadcast recurrent bias, since
\[
\| \mathbf1_{n_k} (\mathbf b-\mathbf b')^\top \|_F = \sqrt{n_k} \|\mathbf b-\mathbf
b'\|_2.
\]
The two $\Xi_k^2$ terms account for the input and hidden filters.
Together with the bias term, they bound the effect of changing all
parameters of one gate.
Let $\theta_g$ denote all recurrent filter matrices and the bias associated
with gate $g$.

\begin{lemma}[Gate sensitivity to parameter perturbations]
\label{lem:gate-param-gen}
For every fixed
$\mathcal S\in\mathfrak S$, every admissible input $\mathbf X$, every
$\theta,\theta'\in\Theta$, and every
$g\in\{i,z,o,\tau\}$,
\[
\max_k \| \mathbf G_g^{(k)}(\theta) - \mathbf G_g^{(k)}(\theta') \|_F \le
A_{\mathrm{rec}} \|\theta_g-\theta_g'\|_2.
\]
\end{lemma}

\begin{proof}
At a fixed target order, every trainable filter contribution has the form
\[
\mathbf A_j\mathbf Z^{(s_j)}\mathbf\Theta_j.
\]
Holding $\mathbf Z$ fixed,
\[
\| \mathbf A_j\mathbf Z^{(s_j)} ( \mathbf\Theta_j-\mathbf\Theta_j' ) \|_F \le \|\mathbf
A_j\|_{\mathrm{op}} \|\mathbf Z^{(s_j)}\|_F \|\mathbf\Theta_j-\mathbf\Theta_j'\|_F.
\]
The topology operators satisfy
\[
\|(\mathbf L_k^\downarrow)^p\|_{\mathrm{op}} \le \Lambda_{k,\downarrow}^p, \qquad
\|(\mathbf L_k^\uparrow)^p\|_{\mathrm{op}} \le \Lambda_{k,\uparrow}^p,
\]
and
\[
\| (\mathbf L_k^\downarrow)^p\mathbf B_k^\top \|_{\mathrm{op}} \le
\Lambda_{k,\downarrow}^pr_{k,\downarrow},
\]
\[
\| (\mathbf L_k^\uparrow)^p\mathbf B_{k+1} \|_{\mathrm{op}} \le
\Lambda_{k,\uparrow}^pr_{k,\uparrow}.
\]
Using and
Lemma~\ref{lem:invariant-state-set}, and then applying Cauchy--Schwarz
jointly over all filter and bias blocks, gives
\[
\begin{aligned}
& \| \mathbf G_g^{(k)}(\theta) - \mathbf G_g^{(k)}(\theta') \|_F
\\
&\le \left[ \Xi_k^2(B_X,\eta_X) + \Xi_k^2(B_H,\eta_H) + n_k \right]^{1/2}
\|\theta_g-\theta_g'\|_2.
\end{aligned}
\]
Taking the maximum over $k$ proves the claim.
\end{proof}

\begin{lemma}[One-step parameter sensitivity]
\label{lem:one-step-param-gen}
For every fixed
$\mathcal S\in\mathfrak S$, every admissible input $\mathbf X$, and every
pair $\theta,\theta'\in\Theta$,
\[
d_w( \Phi_\theta(\mathcal S,\mathbf X), \Phi_{\theta'}(\mathcal S,\mathbf X) ) \le
L_\Phi \| \theta_{\mathrm{rec}} - \theta_{\mathrm{rec}}' \|_2,
\]
where
\begin{equation}
L_\Phi := A_{\mathrm{rec}} \sqrt{ (1+\lambda)^2 \left[ (B_cc_F)^2+\frac{17}{16} \right]
+ \frac1{16} }.
\label{eq:Lphi-gen}
\end{equation}
\end{lemma}

\begin{proof}
Since the state and input are fixed,
Lemma~\ref{lem:gate-param-gen} gives
\[
\|\mathbf f-\mathbf f'\|_{F,\max} \le c_FA_{\mathrm{rec}}
\|\theta_\tau-\theta_\tau'\|_2,
\]
\[
\|\mathbf i-\mathbf i'\|_{F,\max} \le \frac14A_{\mathrm{rec}} \|\theta_i-\theta_i'\|_2,
\]
\[
\| \widetilde{\mathbf c} - \widetilde{\mathbf c}' \|_{F,\max} \le A_{\mathrm{rec}}
\|\theta_z-\theta_z'\|_2,
\]
and
\[
\|\mathbf o-\mathbf o'\|_{F,\max} \le \frac14A_{\mathrm{rec}} \|\theta_o-\theta_o'\|_2.
\]
Since the fixed previous cell state belongs to $\mathfrak S$,
\[
\begin{aligned}
\bar e_C^+ \le A_{\mathrm{rec}} \left[ B_cc_F \|\theta_\tau-\theta_\tau'\|_2 + \frac14
\|\theta_i-\theta_i'\|_2 + \|\theta_z-\theta_z'\|_2 \right].
\end{aligned}
\]
Therefore, by Cauchy--Schwarz,
\[
\bar e_C^+ \le A_{\mathrm{rec}} \sqrt{ (B_cc_F)^2+\frac{17}{16} } \, \|
\theta_{\{i,z,\tau\}} - \theta_{\{i,z,\tau\}}' \|_2.
\]
For the hidden state,
\[
\bar e_H^+ \le \bar e_C^+ + \frac14A_{\mathrm{rec}} \|\theta_o-\theta_o'\|_2.
\]
Hence
\[
\begin{aligned}
d_w^+ &= \bar e_H^+ + \lambda\bar e_C^+
\\
&\le (1+\lambda)\bar e_C^+ + \frac14A_{\mathrm{rec}} \|\theta_o-\theta_o'\|_2.
\end{aligned}
\]
A final application of Cauchy--Schwarz over the four disjoint gate
parameter blocks gives the stated $L_\Phi$.
\end{proof}

\subsubsection{Temporal sensitivity with shared parameters}
Define
\begin{equation}
\Psi_T(q) := \sum_{j=0}^{T-1}q^j =
\begin{cases}
\dfrac{1-q^T}{1-q}, & q\neq1,\\[1ex]
T, & q=1.
\end{cases}
\label{eq:Psi-gen}
\end{equation}

\begin{lemma}[Shared-parameter temporal sensitivity]
\label{lem:shared-param-temporal-gen}
Let two STORM models with recurrent parameters
$\theta_{\mathrm{rec}}$ and $\theta_{\mathrm{rec}}'$ receive the same input
trajectory and share $\mathcal S_0=\mathbf0$. Then
\[
d_w( \mathcal S_T(\theta_{\mathrm{rec}}), \mathcal S_T(\theta_{\mathrm{rec}}') ) \le
L_\Phi \Psi_T(q_\lambda) \| \theta_{\mathrm{rec}} - \theta_{\mathrm{rec}}' \|_2.
\]
\end{lemma}

\begin{proof}
By Lemma~\ref{lem:invariant-state-set}, both trajectories remain in
$\mathfrak S$. Let
\[
e_t := d_w( \mathcal S_t(\theta_{\mathrm{rec}}), \mathcal S_t(\theta_{\mathrm{rec}}') ).
\]
Then $e_0=0$. Introduce
\[
\widetilde{\mathcal S}_t := \Phi_{\theta_{\mathrm{rec}}} ( \mathcal
S_{t-1}(\theta_{\mathrm{rec}}'), \mathbf X_t ).
\]
The triangle inequality, followed by
Lemmas~\ref{lem:state-sensitivity-gen} and
\ref{lem:one-step-param-gen}, gives
\[
e_t \le q_\lambda e_{t-1} + L_\Phi \| \theta_{\mathrm{rec}} - \theta_{\mathrm{rec}}'
\|_2.
\]
Since $e_0=0$,
\[
e_T \le L_\Phi \sum_{j=0}^{T-1} q_\lambda^j \| \theta_{\mathrm{rec}} -
\theta_{\mathrm{rec}}' \|_2.
\]
\end{proof}

The same parameter difference
$\theta_{\mathrm{rec}}-\theta_{\mathrm{rec}}'$ appears at every step.
Thus the proof preserves STORM's shared recurrent parameters and does not
introduce independent parameters across time.
\subsubsection{Readout and predictor sensitivity}
Write
\[
\mathbf Y_T^{(k)} = \mathbf h_T^{(k)} \mathbf W_{\mathrm{out}}^{(k)} + \mathbf1_{n_k}
(\mathbf b_{\mathrm{out}}^{(k)})^\top.
\]
Since $\Theta$ is bounded, define
\[
U_k := \sup_{\theta\in\Theta} \| \mathbf W_{\mathrm{out}}^{(k)} \|_{\mathrm{op}}, \qquad
C_{\mathrm{out}} := \left( \sum_{k=0}^KU_k^2 \right)^{1/2},
\]
and
\[
A_{\mathrm{out}} := \max_k \sqrt{B_{H,k}^2+n_k} = \max_k \sqrt{n_k(H+1)}.
\]

\begin{lemma}[Predictor sensitivity]
\label{lem:predictor-sensitivity-gen}
For the complete parameter vector
$\theta=(\theta_{\mathrm{rec}},\theta_{\mathrm{out}})$,
\[
\| f_\theta(\mathbf X_{1:T}) - f_{\theta'}(\mathbf X_{1:T}) \|_{\mathrm{stk}} \le L_T
\|\theta-\theta'\|_2,
\]
where
\begin{equation}
L_T := \sqrt{ A_{\mathrm{out}}^2 + \left[ C_{\mathrm{out}} L_\Phi \Psi_T(q_\lambda)
\right]^2 }.
\label{eq:LT-gen}
\end{equation}
\end{lemma}

\begin{proof}
Holding the readout parameters fixed,
\[
\begin{aligned}
& \| \Delta\mathbf Y_{\mathrm{state}} \|_{\mathrm{stk}}^2
\\
&= \sum_{k=0}^K \| ( \mathbf h_T^{(k)} - \mathbf h_T^{(k)\prime} ) \mathbf
W_{\mathrm{out}}^{(k)} \|_F^2
\\
&\le C_{\mathrm{out}}^2 d_w( \mathcal S_T, \mathcal S_T' )^2.
\end{aligned}
\]
Therefore
\[
\| \Delta\mathbf Y_{\mathrm{state}} \|_{\mathrm{stk}} \le C_{\mathrm{out}} L_\Phi
\Psi_T(q_\lambda) \| \theta_{\mathrm{rec}} - \theta_{\mathrm{rec}}' \|_2.
\]
At a fixed hidden state, for each order,
\[
\begin{aligned}
& \| \mathbf h^{(k)} ( \mathbf W_{\mathrm{out}}^{(k)} - \mathbf
W_{\mathrm{out}}^{(k)\prime} ) + \mathbf1_{n_k} ( \mathbf b_{\mathrm{out}}^{(k)} -
\mathbf b_{\mathrm{out}}^{(k)\prime} )^\top \|_F
\\
&\le \sqrt{B_{H,k}^2+n_k} \left( \| \mathbf W_{\mathrm{out}}^{(k)} - \mathbf
W_{\mathrm{out}}^{(k)\prime} \|_F^2 + \| \mathbf b_{\mathrm{out}}^{(k)} - \mathbf
b_{\mathrm{out}}^{(k)\prime} \|_2^2 \right)^{1/2}.
\end{aligned}
\]
Summing the squared bounds over $k$ and taking the square root gives
\[
\| \Delta\mathbf Y_{\mathrm{out}} \|_{\mathrm{stk}} \le A_{\mathrm{out}} \|
\theta_{\mathrm{out}} - \theta_{\mathrm{out}}' \|_2.
\]
Adding these two contributions gives
\[
\|f_\theta(\mathbf X)-f_{\theta'}(\mathbf X)\|_{\mathrm{stk}} \le
C_{\mathrm{out}}L_\Phi\Psi_T(q_\lambda)
\|\theta_{\mathrm{rec}}-\theta_{\mathrm{rec}}'\|_2
+A_{\mathrm{out}}\|\theta_{\mathrm{out}}-\theta_{\mathrm{out}}'\|_2.
\]
Cauchy--Schwarz over the two parameter blocks proves the result.
This argument does not require $\Theta$ to be a product of separate
recurrent and readout parameter classes.
\end{proof}

By ~\ref{ass:gen-loss}, the scalar loss class
\[
\mathcal G_T := \left\{ (\mathbf X,\mathbf Y^*) \mapsto \ell( f_\theta(\mathbf
X),\mathbf Y^* ) : \theta\in\Theta \right\}
\]
satisfies
\begin{equation}
| g_\theta(z)-g_{\theta'}(z) | \le L_\ell L_T \|\theta-\theta'\|_2.
\label{eq:loss-param-lip-gen}
\end{equation}
\subsubsection{Rademacher complexity of the loss class}

For a real-valued function class $\mathcal G$ and a sample
$S=(z_1,\ldots,z_M)$, the empirical Rademacher
complexity~\cite{mohri2018foundations,bartlett2002rademacher,
shalev2014understanding} is
\[
\widehat{\mathfrak R}_S(\mathcal G)
:=
\frac1M
\mathbb E_{\boldsymbol\sigma}
\left[
\sup_{g\in\mathcal G}
\sum_{m=1}^M
\sigma_m g(z_m)
\right],
\]
where $\sigma_1,\ldots,\sigma_M$ are independent Rademacher random
variables taking values in $\{-1,+1\}$ with equal probability.

We apply this definition to the scalar loss class
\[
\mathcal G_T
:=
\left\{
(\mathbf X,\mathbf Y^*)
\mapsto
\ell(f_\theta(\mathbf X),\mathbf Y^*)
:
\theta\in\Theta
\right\}.
\]
By ~\ref{ass:gen-loss} and Lemma~\ref{lem:predictor-sensitivity-gen},
\begin{equation}
|g_\theta(z)-g_{\theta'}(z)|
\le
L_\ell L_T\|\theta-\theta'\|_2.
\label{eq:loss-param-lip-gen}
\end{equation}
We use this parameter sensitivity to bound the Rademacher complexity of
$\mathcal G_T$. The following argument applies to any scalar function
class satisfying such a Lipschitz bound and gives a dependence of order
\[
L D_\Theta\sqrt{\frac dM}.
\]

\begin{lemma}[Finite-class Rademacher bound]
\label{lem:finite-class-rad}
Let $\mathcal V\subset\mathbb R^M$ be a nonempty finite set satisfying
$\|v\|_2\le R$ for every $v\in\mathcal V$. Then
\[
\frac1M \mathbb E_{\boldsymbol\sigma} \max_{v\in\mathcal V}
\langle\boldsymbol\sigma,v\rangle
\le
\frac{R}{M} \sqrt{2\log|\mathcal V|}.
\]
\end{lemma}

\begin{proof}
If $R=0$, every $v\in\mathcal V$ is zero and the conclusion is immediate.
If $|\mathcal V|=1$, then
\[
\mathbb E_{\boldsymbol\sigma}
\langle\boldsymbol\sigma,v\rangle
=0,
\]
and the conclusion is again immediate.
Assume $R>0$ and $|\mathcal V|\ge2$. For $a>0$,
\[
\mathbb E_{\boldsymbol\sigma}
e^{a\langle\boldsymbol\sigma,v\rangle}
=
\prod_{m=1}^M
\cosh(a v_m)
\le
e^{a^2R^2/2}.
\]
Hence
\[
\mathbb E_{\boldsymbol\sigma}
\max_{v\in\mathcal V}
\langle\boldsymbol\sigma,v\rangle
\le
\frac{\log|\mathcal V|}{a}
+
\frac{aR^2}{2}.
\]
Choosing
\[
a
=
\frac{\sqrt{2\log|\mathcal V|}}{R}
\]
gives the claim after division by $M$.
\end{proof}

\begin{lemma}[Lipschitz parameterization bound]
\label{lem:lipschitz-param-rad}
Let $\Theta\subset\mathbb R^d$ be nonempty with finite Euclidean
diameter $D_\Theta$, and suppose
\[
\mathcal G
=
\{g_\theta:\theta\in\Theta\}
\]
satisfies
\[
|g_\theta(z)-g_{\theta'}(z)|
\le
L\|\theta-\theta'\|_2.
\]
Then
\begin{equation}
\widehat{\mathfrak R}_S(\mathcal G)
\le
15LD_\Theta
\sqrt{\frac dM}.
\label{eq:param-rad-bound-gen}
\end{equation}
\end{lemma}

\begin{proof}
If $D_\Theta=0$ or $L=0$, the class contains a single function and its
empirical Rademacher complexity is zero. Otherwise, fix
$\theta_0\in\Theta$.

For $j\ge0$, set
\[
r_j=D_\Theta2^{-j},
\]
so $r_0=D_\Theta$. For each $j\ge1$, choose a maximal subset
$\mathcal N_j\subset\Theta$ whose distinct points have distance greater
than $r_j$. Every point of $\Theta$ is within $r_j$ of $\mathcal N_j$.
To bound its size, place disjoint balls of radius $r_j/2$ around its
points. They all lie in the ball centered at $\theta_0$ with radius
$D_\Theta+r_j/2$. Comparing volumes gives
\[
|\mathcal N_j|
\le
\left(
1+\frac{2D_\Theta}{r_j}
\right)^d
=
(1+2^{j+1})^d.
\]
Set $\mathcal N_0=\{\theta_0\}$. For each $\theta\in\Theta$, choose
$\pi_j(\theta)\in\mathcal N_j$ satisfying
\[
\|\theta-\pi_j(\theta)\|_2
\le
r_j,
\]
and set $\pi_0(\theta)=\theta_0$.

Subtracting $g_{\theta_0}$ leaves the empirical Rademacher complexity
unchanged, because its signed sum has expectation zero. For any finite
$J\ge1$,
\[
g_\theta-g_{\theta_0}
=
\sum_{j=1}^J
\left[
g_{\pi_j(\theta)}
-
g_{\pi_{j-1}(\theta)}
\right]
+
\left[
g_\theta-g_{\pi_J(\theta)}
\right].
\]
The final term contributes at most $Lr_J$ to the normalized signed sum,
because
\[
\frac1M
\left|
\sum_{m=1}^M
\sigma_m
[g_\theta(z_m)-g_{\pi_J(\theta)}(z_m)]
\right|
\le
Lr_J.
\]

For a level-$j$ pair
\[
u=\pi_j(\theta),
\qquad
v=\pi_{j-1}(\theta),
\]
we have
\[
\|u-v\|_2
\le
r_j+r_{j-1}
=
3r_j.
\]
Thus the corresponding evaluation vector has Euclidean norm at most
\[
3Lr_j\sqrt M.
\]
There are at most
$|\mathcal N_j||\mathcal N_{j-1}|$
such vectors. Here we only consider pairs that arise from the same
$\theta$. For $j\ge1$, the covering bounds imply
\[
2\log\bigl(
|\mathcal N_j||\mathcal N_{j-1}|
\bigr)
\le
2d(2j+3)\log2
\le
d(4j+6).
\]
Taking the supremum of the sum to be at most the sum of the suprema,
then applying Lemma~\ref{lem:finite-class-rad} to each level, gives
\[
\widehat{\mathfrak R}_S(\mathcal G)
\le
3LD_\Theta
\sqrt{\frac dM}
\sum_{j=1}^J
2^{-j}\sqrt{4j+6}
+
LD_\Theta2^{-J}.
\]
Since
\[
\sqrt{4j+6}
\le
j+3
\]
for $j\ge1$,
\[
\sum_{j=1}^{\infty}
2^{-j}\sqrt{4j+6}
\le
\sum_{j=1}^{\infty}
2^{-j}(j+3)
=
5.
\]
Letting $J\to\infty$ proves
\[
\widehat{\mathfrak R}_S(\mathcal G)
\le
15LD_\Theta
\sqrt{\frac dM}.
\]
\end{proof}

Applying Lemma~\ref{lem:lipschitz-param-rad} with
$L=L_\ell L_T$ gives
\begin{equation}
\widehat{\mathfrak R}_S(\mathcal G_T)
\le
15L_\ell L_TD_\Theta
\sqrt{\frac dM}.
\label{eq:loss-rad-gen}
\end{equation}
\subsubsection{Proof of Theorem~\ref{thm:generalization}}
For completeness, Theorem~\ref{thm:generalization} states that under
\textbf{~\ref{ass:gen-iid}}--\textbf{~\ref{ass:gen-topology}}, for every $\delta\in(0,1)$, with probability
at least $1-\delta$, uniformly over $\theta\in\Theta$,
\[
R(f_\theta)
\le
\widehat R_M(f_\theta)
+
C L_\ell D_\Theta L_T\sqrt{\frac dM}
+
B_\ell\sqrt{\frac{\log(1/\delta)}{2M}},
\]
for a numerical constant $C>0$. If there exists $\lambda>0$ such that
$q_\lambda<1$, then $\Psi_T(q_\lambda)\le(1-q_\lambda)^{-1}$ and the
temporal factor in the bound is independent of $T$.

\begin{proof}
Define
\[
\Gamma(S) := \sup_{g\in\mathcal G_T} \left[ \mathbb Eg(Z) - \frac1M \sum_{m=1}^M g(Z_m)
\right].
\]
Let $S'=(Z_1',\ldots,Z_M')$ be an independent sample from the same
distribution. Replacing the expected loss by its expectation over $S'$,
and then moving the supremum inside that expectation, gives the first
inequality below. Independently exchanging each pair $(Z_m,Z_m')$ does
not change its joint distribution. Introducing random signs for these
exchanges and separating the two sums gives
\[
\begin{aligned}
\mathbb E_S\Gamma(S) &\le \mathbb E_{S,S'} \sup_{g\in\mathcal G_T} \frac1M \sum_{m=1}^M
[ g(Z_m')-g(Z_m) ]
\\
&\le 2 \mathbb E_S [ \widehat{\mathfrak R}_S(\mathcal G_T) ].
\end{aligned}
\]
Using~\eqref{eq:loss-rad-gen},
\[
\mathbb E_S\Gamma(S) \le 30L_\ell L_TD_\Theta \sqrt{\frac dM}.
\]
Since every $g\in\mathcal G_T$ takes values in $[0,B_\ell]$, replacing one
training pair changes $\Gamma(S)$ by at most $B_\ell/M$. McDiarmid's inequality
therefore gives, with probability at least $1-\delta$,
\[
\Gamma(S) \le 30L_\ell L_TD_\Theta \sqrt{\frac dM} + B_\ell \sqrt{
\frac{\log(1/\delta)}{2M} }.
\]
By the definition of $\Gamma(S)$, this holds uniformly over
$\theta\in\Theta$. Thus Theorem~\ref{thm:generalization} holds with the
numerical constant
\[
C=30.
\]
\end{proof}

The factor $15$ comes from the covering bound and the factor $2$ from
symmetrization. Neither depends on the architecture.
\subsubsection{Interpretation}

\begin{remark}[Dependence on sequence length]
The factor $\Psi_T(q_\lambda)$ describes how the effect of a parameter
perturbation can accumulate over $T$ recurrent updates. In particular,
\[
\Psi_T(q_\lambda)
=
\begin{cases}
\dfrac{1-q_\lambda^T}{1-q_\lambda}, & q_\lambda\neq1,\\[1ex]
T, & q_\lambda=1.
\end{cases}
\]
Thus it remains bounded when $q_\lambda<1$, grows linearly when
$q_\lambda=1$, and grows geometrically as an upper bound when
$q_\lambda>1$. This describes the sensitivity bound only; it does not imply
the same growth in the predictions, forecasting error, or realized
generalization gap.

When $q_\lambda<1$,
\[
L_T
\le
\sqrt{
A_{\mathrm{out}}^2
+
\left[
\frac{C_{\mathrm{out}}L_\Phi}{1-q_\lambda}
\right]^2
},
\]
which gives the sequence-length-independent case in
Theorem~\ref{thm:generalization}.
\end{remark}
\section{Extended Experimental Details}
\label{app:exp_details}

Predictions for STORM and LightSTORM are produced by a per-order linear
decoder
$\hat{\mathbf{X}}_{t+1:t+S}^{(k)}
=\mathbf{h}_t^{(k)}\mathbf{W}_{\mathrm{out}}^{(k)}
+\mathbf{b}_{\mathrm{out}}^{(k)}$,
where
$\mathbf{W}_{\mathrm{out}}^{(k)}\in\mathbb{R}^{H\times S d_k}$,
so that all $S$ forecast steps are produced in one forward pass.
\subsection{Dataset Details}
\label{app:dataset_construction}

\paragraph{PeMS-D4 and PeMS-D8.}
Nodes correspond to traffic sensors and carry traffic flow measurements.
Edges represent oriented relations between connected sensors, and triangles
represent three-sensor higher-order groups in the constructed simplicial
complex. Following~\citet{chen2022time}, we use PeMS-D4 and PeMS-D8 as
traffic forecasting benchmarks. For each dataset, we construct a fixed clique
complex from the supplied sensor graph: graph links form the edges and graph
3-cliques form the triangles. Since traffic flow is observed only at nodes, we
lift it to higher orders by unsigned incidence averaging,
\[
\mathbf{X}^{(1)}_t
=\frac{1}{2}|\mathbf{B}_1|^\top\mathbf{X}^{(0)}_t,
\qquad
\mathbf{X}^{(2)}_t
=\frac{1}{3}|\mathbf{B}_2|^\top\mathbf{X}^{(1)}_t.
\]
Thus an edge carries the mean flow of its two endpoints and a triangle carries
the mean flow of its three vertices. Orientations are retained in the boundary
operators used by the model but do not affect the lifted signals.

\paragraph{PSML (power system).}
Nodes correspond to 23 transmission buses and carry voltage-angle
signals, while edges correspond to 30 transmission lines and carry
active-power-flow signals. We construct a fixed order-1 simplicial
complex from the transmission network connectivity. Parallel circuits
are merged into unique edges, with their flow measurements summed
after aligning their orientations. Edges are oriented by node index,
yielding a boundary matrix $\mathbf{B}_1\in\mathbb{R}^{23\times30}$.
These node and edge signals are provided directly by the power-system
simulation~\cite{zheng2022psml}, requiring no signal lifting.
The dataset has no triangles ($N_2 = 0$).

\paragraph{Water (EPANET).}
Nodes correspond to junctions and carry pressure signals, while edges
correspond to pipes and carry flow signals. These node and edge signals are
provided directly by the hydraulic simulation~\cite{epanet}, requiring no
signal lifting. The dataset has no triangles ($N_2 = 0$).

\paragraph{Feature normalization.}
Features for each simplex order are normalized independently using training
set statistics (zero mean, unit variance), computed separately for nodes,
edges, and triangles.

\paragraph{Operator normalization.}
For training, each nonzero lower and upper Hodge Laplacian is divided by its
spectral norm, \(\widetilde{\mathbf L}_k^a=
\mathbf L_k^a/\|\mathbf L_k^a\|_{\mathrm{op}}\), for
\(a\in\{\downarrow,\uparrow\}\). Boundary matrices are left
unnormalized.

\paragraph{Dataset sizes and temporal subsets.}
PeMS-D4 ($T{=}16{,}992$) covers traffic flow readings collected every 5
minutes over January and February 2018 ($59 \times 24 \times 12 =
16{,}992$ timesteps) and is used in full. PeMS-D8 ($T{=}17{,}856$) covers
July and August 2016 ($62 \times 24 \times 12 = 17{,}856$ timesteps) and
is used in full. Water ($T{=}4{,}480$) is used in full.
PSML ($T{=}12{,}000$) uses the first 60,000 consecutive one-minute
measurements, averaged over non-overlapping five-minute intervals.
All datasets are split
chronologically into training (70\%), validation (15\%), and testing (15\%)
sets relative to their respective total length $T$.

\subsubsection{Scalability Discussion}
\label{app:scalability}
The datasets used in our evaluation are of moderate scale, with the largest
simplicial complex containing $N=676$ simplices (PeMS-D4).
These sizes reflect the selected benchmarks, not a limitation on the size
of simplicial complexes that STORM can process. As analyzed in
Appendix~\ref{app:complexity}, for fixed polynomial degree and bounded
simplex degree, STORM and LightSTORM have sequence costs that scale linearly
in both $T$ and $N$. Under these conditions, the total number of nonzeros in
the required operator powers is also linear in $N$. In comparison,
self-attention applied independently at each simplex order has a spatial term
proportional to $\sum_k n_k^2$. Thus, the proposed architectures have more
favorable asymptotic spatial scaling, although our experiments do not directly
evaluate the large-$N$ regime.

The PeMS datasets are standard benchmarks in the spatiotemporal forecasting
literature~\cite{li2018dcrnn,wu2019graph,liu2023itransformer} and enable
comparison with prior work. Water ($N=76$) and PSML ($N=53$) provide physically grounded settings
in which edge signals arise from the underlying system dynamics
rather than signal lifting. The evaluated datasets
therefore cover different moderate-size complexes, from $N=53$
to $N=676$.
\subsection{Joint Multi-Order Forecasting Setup}
\subsubsection{Baseline Selection Rationale}
\label{app:baselines}

Baselines were selected to systematically assess whether topological
structure provides a benefit for dynamical systems forecasting, spanning
a spectrum from no structural prior to full simplicial topology. The
selection follows four categories of increasing structural richness.

\emph{Topology-unaware sequence models} (LSTM, xLSTM, Transformer,
iTransformer) represent strong temporal learners with no spatial inductive
bias, that treat the multivariate signal as a generic vector.

\emph{Graph-based models} (GCN, GCN-xLSTM) add pairwise spatial
structure via graph convolution but remain restricted to node-level signals
and pairwise interactions, isolating the contribution of higher-order
topology over graph-only structure.

\emph{Static simplicial models} (SC-VAR, SCRNN) incorporate full simplicial
topology but do not implement topology-aware recurrent gating. SC-VAR
isolates the contribution of static topological filtering without gated
recurrent memory, while SCRNN follows a two-step design: it first processes
topological signals, then flattens them and applies a recurrent backbone,
rather than processing topology and temporal memory jointly.

\emph{Our models} (STORM, LightSTORM) combine full simplicial topology with
gated nonlinear recurrence, representing the full proposed design.

This progression allows us to attribute performance differences to specific
architectural components: topology vs.\ no topology, higher-order vs.\
graph-only, gated memory vs.\ static filtering, separate vs.\ joint processing.

\subsubsection{Hyperparameter Configuration}
\label{app:hyperparams}

\paragraph{STORM and LightSTORM.}
Both models use one linear topological filter per gate branch: one branch
for the current input and one branch for the previous hidden state. The
filter order is swept over $P \in \{1,2,3\}$ for STORM and
$J \in \{1,2,3\}$ for LightSTORM, with hidden dimension
$H \in \{16,32\}$. Three cross-order injection modes are
evaluated for STORM/LightSTORM: \emph{input}, \emph{hidden}, and \emph{both}. The best
configuration per dataset is selected by validation NMSE.

\paragraph{Baselines.}
Transformer and iTransformer use 2 layers, 4 attention heads, feedforward
dimension 32, and dropout 0.1. The main tables report iTransformer with
$H{=}32$; Appendix~\ref{app:capacity_itransformer} additionally
reports a larger $H{=}64$ variant as a capacity control. The LSTM baseline
uses 2 temporal layers with hidden dimension swept over $\{16,32,48\}$, and
the reported configuration uses $H{=}48$. The xLSTM baseline is a
topology-free, per-order implementation of the stabilized scalar-memory sLSTM
update~\cite{beck2024xlstm}. It uses one recurrent cell per simplex order with
hidden dimension $H{=}48$, followed by the same direct multi-step readout used
by the other recurrent models. GCN-xLSTM uses 2 GCN layers
followed by 2 temporal layers. The GCN baseline uses 4 graph-convolution
layers with hidden dimension $H{=}64$. SC-VAR and SCRNN are selected by
validation NMSE using the same validation protocol as the other baselines.

Table~\ref{tab:hyperparams} summarizes all hyperparameters.

\begin{table}[h!]
\centering
\caption{Hyperparameter configuration. The learning rate $10^{-3}$ was
selected by sweep over $\{10^{-3}, 3\times10^{-4}, 5\times10^{-4},
10^{-4}\}$ applied uniformly to all models.}
\label{tab:hyperparams}
\small
\begin{tabular}{ll}
\toprule
\textbf{Hyperparameter} & \textbf{Value} \\
\midrule
Learning rate & $10^{-3}$ \\
Batch size & $32$ \\
Optimizer & Adam ($\beta_1{=}0.9$, $\beta_2{=}0.999$, weight decay $0$) \\
Max epochs & $300$ \\
Learning-rate warmup & Linear, $10$ epochs, from $10^{-5}$ to $10^{-3}$ \\
Validation interval & $5$ epochs \\
Early stopping patience & $15$ validation checks (validation MSE) \\
Gradient clipping & $0.5$ (global norm) \\
Filter order $P$ (STORM) / $J$ (LightSTORM) & $\{1, 2, 3\}$ \\
Hidden dimension $H$ & $\{16, 32\}$ (ours); $\{16, 32, 48\}$ (baselines) \\
Injection mode (STORM/LightSTORM) & \{input, hidden, both\} \\
Layers (Transformer, iTransformer) & $2$ \\
Attention heads & $4$ \\
Independent runs & $5$ (mean $\pm$ std reported) \\
\bottomrule
\end{tabular}
\end{table}

\subsubsection{Training Loss}
\label{app:loss}
For joint multi-order forecasting, we prevent simplex orders with more
elements from dominating gradient updates over orders with fewer elements
(e.g., nodes over triangles) by using a balanced forecasting loss. It
computes the mean squared error independently per order and averages the
results. For each order
\begin{equation}
\mathcal{L}^{(k)}
=
\frac{1}{|\mathcal{B}|\,S\,n_k\,d_k}
\sum_{m\in\mathcal{B}}
\sum_{s=1}^{S}
\sum_{i=1}^{n_k}
\sum_{j=1}^{d_k}
\left(
\hat{Y}^{(k,m)}_{s,i,j}
-
Y^{(k,m)}_{s,i,j}
\right)^2 .
\label{eq:balanced_loss}
\end{equation}
A weighted variant $\mathcal{L}_{\mathrm{balanced}} =
\sum_k w_k \mathcal{L}^{(k)} / \sum_k w_k$ is supported but was not used in
the joint multi-order experiments (equal weights across orders). The
node-only benchmark instead uses the objective in
\eqref{eq:iclr-node-loss}.

\subsubsection{Evaluation Metrics}
\label{app:metrics}
For the joint multi-order experiments, we report final-step forecasting
metrics at prediction step \(S\). This
evaluation focuses on the error at the target horizon rather than averaging
over intermediate steps. Unless otherwise stated, metrics are computed by
pooling squared errors over all evaluated simplex orders. For per-order
diagnostics, the same definitions are applied separately to each simplex
order. Evaluation uses direct multi-step prediction with no autoregressive
rollout.

\paragraph{Mean Squared Error (MSE).}
For simplex order \(k\), the final-step MSE at forecasting step \(S\) is
\begin{equation}
\mathrm{MSE}^{(k)}_{S}
=
\frac{1}{|\mathcal{T}|\,n_k\,d_k}
\sum_{t\in\mathcal{T}}\sum_{i=1}^{n_k}\sum_{j=1}^{d_k}
\left(
\hat{Y}^{(k)}_{t,i,S,j}
-
Y^{(k)}_{t,i,S,j}
\right)^2 .
\end{equation}
MSE measures the average squared prediction error at the target forecasting
step. Lower is better.

\paragraph{Normalized Mean Squared Error (NMSE).}
For simplex order \(k\), the final-step NMSE is
\begin{equation}
\mathrm{NMSE}^{(k)}_{S}
=
\frac{
\sum_{t\in\mathcal{T}}\sum_{i=1}^{n_k}\sum_{j=1}^{d_k}
\left(
\hat{Y}^{(k)}_{t,i,S,j}
-
Y^{(k)}_{t,i,S,j}
\right)^2
}{
\sum_{t\in\mathcal{T}}\sum_{i=1}^{n_k}\sum_{j=1}^{d_k}
\left(
Y^{(k)}_{t,i,S,j}
-
\bar{Y}^{(k)}_{S}
\right)^2
},
\end{equation}
where \(\bar{Y}^{(k)}_{S}\) is the mean target value at order \(k\) and
forecasting step \(S\), computed over the evaluation set.

When reporting a single pooled NMSE across all evaluated simplex orders, we
pool numerator and denominator before taking the ratio:
\begin{equation}
\mathrm{NMSE}_{S}
=
\frac{
\sum_{k}\sum_{t\in\mathcal{T}}\sum_{i=1}^{n_k}\sum_{j=1}^{d_k}
\left(
\hat{Y}^{(k)}_{t,i,S,j}
-
Y^{(k)}_{t,i,S,j}
\right)^2
}{
\sum_{k}\sum_{t\in\mathcal{T}}\sum_{i=1}^{n_k}\sum_{j=1}^{d_k}
\left(
Y^{(k)}_{t,i,S,j}
-
\bar{Y}^{(k)}_{S}
\right)^2
}.
\end{equation}
NMSE normalizes prediction error by target variance, making it scale-free
and comparable across datasets and simplex orders. A value of \(1\)
corresponds to the error of a constant mean predictor, while values below
\(1\) indicate that the model captures temporal structure. Lower is better.

\subsubsection{Parameter Count}
\label{app:param_runtime}
Table~\ref{tab:param-runtime} reports representative parameter counts at
$S=10$, including the forecasting head. For fixed numbers of simplex orders,
hidden dimensions, feature dimensions, and filter degrees, the trainable
filter parameters of STORM and LightSTORM do not depend on the number of
simplices: increasing the number of nodes, edges, or triangles changes the
computational and memory cost, but not the number of filter weights.

LightSTORM further reduces the parameter count by sharing its Dirac-polynomial
filters across simplex orders. At hidden dimension $d=32$ with both-branch
injection, this reduces the parameter count from 192.4K to 59.0K on PeMS and
from 128.3K to 58.6K on Water, corresponding to reductions of approximately
$3.3\times$ and $2.2\times$, respectively.

\begin{table}[t]
\centering
\caption{Representative parameter counts at $S=10$, including the forecasting
head. $d$ denotes the hidden dimension.}
\label{tab:param-runtime}

\footnotesize
\setlength{\tabcolsep}{5pt}
\renewcommand{\arraystretch}{1.0}

\begin{tabular}{lcc}
\toprule
\textbf{Model}
& \textbf{PeMS}
& \textbf{Water} \\
\midrule
iTrans., $d=32$      & 53.3K  & 35.5K  \\
iTrans., $d=64$      & 204.9K & 136.6K \\
Transformer          & 14.0K  & 26.7K  \\
LSTM, $d=48$         & 87.4K  & 58.3K  \\
xLSTM, $d=48$        & 30.3K  & 20.2K  \\
GCN-xLSTM            & 40.0K  & 26.6K  \\
SC-VAR               & 2.6K   & 1.5K   \\
SCRNN                & 11.3K  & 12.7K  \\
\midrule
STORM in, $d=32$     & 94.1K  & 62.7K  \\
STORM hid, $d=32$    & 139.4K & 126.2K \\
STORM both, $d=32$   & 192.4K & 128.3K \\
STORM both, $d=16$   & 50.2K  & 33.4K  \\
L-STORM in, $d=32$   & 34.4K  & 34.0K  \\
L-STORM hid, $d=32$  & 26.2K  & 34.0K  \\
L-STORM both, $d=32$ & 59.0K  & 58.6K  \\
L-STORM both, $d=16$ & 15.2K  & 15.0K  \\
\bottomrule
\end{tabular}
\end{table}
\subsection{Node-Only Forecasting Setup}
\label{app:iclr-node-benchmark}
We use the same PeMS-D4 and PeMS-D8 complexes, preprocessing, and data splits
as in the main experiments, but restrict the prediction target and loss to
node signals. All models receive the same observed node history. STORM and LightSTORM retain
their multi-order internal representation, with higher-order inputs
constructed from the observed node history as described in
Section~\ref{sec:experiments}. We evaluate horizons
$S\in\{5,10,20,40,60,80\}$. Each model directly predicts the full
forecast horizon. Training uses stride-32 windows, while validation and test
use stride-one windows. Model selection is based on validation node error.
Unlike joint-forecasting experiments, here we use a normalized node MSE over every forecast
step, node, and feature:
\begin{equation}
\mathcal L_{\mathrm{node}}
=
\frac{1}{|\mathcal B|S n_0d_0}
\sum_{m\in\mathcal B}\sum_{s=1}^{S}
\sum_{i=1}^{n_0}\sum_{j=1}^{d_0}
\bigl(\widehat Y^{(0,m)}_{sij}-Y^{(0,m)}_{sij}\bigr)^2 .
\label{eq:iclr-node-loss}
\end{equation}
Higher-order states remain active, but only node predictions are used for training.

\paragraph{Hyperparameter selection.}
For STORM and LightSTORM, we use the same hyperparameter search space as in
the joint forecasting experiments: hidden width $H\in\{16,32\}$, polynomial
order $P\in\{1,2,3\}$, and topology injection in the input, hidden, or both
branches. Configurations are selected separately for each model, dataset, and
forecast horizon using validation node MSE. The only difference from the joint
forecasting setting is the node-only objective in
Eq.~\eqref{eq:iclr-node-loss}.

\paragraph{Baseline configurations.}
For the node-forecasting baselines, we use the official implementations where
available and follow their reference architectures; DCRNN uses the BasicTS
PyTorch reproduction. For each baseline, we evaluate four training
configurations obtained by combining the reference loss or normalized node MSE
with the reference learning rate or $0.3$ times that rate. Configurations are
selected using validation node MSE under the same forecasting protocol, after
which the selected model is trained over five seeds and test performance is
averaged across runs. The main architecture and reference training settings are
summarized in Table~\ref{tab:iclr-node-training-anchors}.

\begin{table*}[h]
\centering
\caption{Architecture and reference training settings for the node-forecasting
baselines. WD denotes weight decay. For each model, the hyperparameter search
also considers $0.3$ times the listed learning rate.}
\label{tab:iclr-node-training-anchors}

\scriptsize
\setlength{\tabcolsep}{3pt}
\renewcommand{\arraystretch}{1.02}

\begin{tabular}{lp{7.2cm}ccc}
\toprule
\textbf{Model}
& \textbf{Architecture}
& \textbf{LR}
& \textbf{WD}
& \textbf{Batch} \\
\midrule

Graph WaveNet
& Residual/dilation width 32, skip width 256, end width 512,
  dropout 0.3; fixed and adaptive graph supports
& $10^{-3}$
& $10^{-4}$
& 64 \\

STID
& 3 layers; feature and node-embedding widths 32
& $2{\times}10^{-3}$
& $10^{-4}$
& 64 \\

STAEformer
& 3 layers, 4 heads, FFN width 256, adaptive embedding width 80,
  dropout 0.1
& $10^{-3}$
& $5{\times}10^{-4}$ / $1.5{\times}10^{-3}$
& 16 \\

DCRNN
& 2 recurrent layers of width 64, diffusion order 2;
  scheduled-sampling decay 2000
& $3{\times}10^{-3}$
& $0$
& 64 \\

\bottomrule
\end{tabular}
\end{table*}
\subsection{Capacity Control for iTransformer}
\label{app:capacity_itransformer}
Since full STORM has more parameters than several sequence baselines, we also
evaluate larger iTransformer variants as a capacity control. In the main
tables, iTransformer is reported with $H{=}32$, matching the
hidden width used for the main STORM and LightSTORM configurations. We
additionally evaluate iTransformer with $H{=}64$, which
substantially increases its parameter count. Table~\ref{tab:itransformer-capacity} shows that increasing iTransformer
capacity improves performance only marginally and does not close the
long-horizon gap on the traffic datasets. On PeMS-D8, iTransformer with
$H{=}64$ reaches final-step NMSE $0.2374$ at $S{=}40$ and
$0.4581$ at $S{=}80$, compared with $0.1592$ and $0.2310$ for the best STORM
variants. On PeMS-D4, the larger iTransformer reaches $0.2851$ at $S{=}40$
and $0.5343$ at $S{=}80$, compared with $0.2247$ and $0.3164$ for STORM.
Thus, the traffic gains are not explained by simply increasing the parameter
budget of a topology-unaware sequence model. On Water, the larger
iTransformer is more competitive, consistent with the smaller gains observed
on the node-edge dataset.
\begin{table*}[h]
\centering
\caption{Capacity control for iTransformer. Terminal-step pooled NMSE
(lower is better) for $H{=}32$ and
$H{=}64$. Entries report mean and standard deviation over five
seeds. Parameter counts are total parameters at the
corresponding horizon.}
\label{tab:itransformer-capacity}
\small
\setlength{\tabcolsep}{4pt}
\renewcommand{\arraystretch}{1.08}
\resizebox{\textwidth}{!}{%
\begin{tabular}{llcccccc}
\toprule
\textbf{Dataset} & \textbf{Model}
& $S{=}5$ & $S{=}10$ & $S{=}20$ & $S{=}40$ & $S{=}60$ & $S{=}80$ \\
\midrule
PeMS-D8
& iTransformer, $H{=}32$
& 0.0388 \s{0.0001} & 0.0604 \s{0.0005} & 0.1248 \s{0.0038} & 0.2451 \s{0.0055} & 0.3439 \s{0.0062} & 0.4656 \s{0.0188} \\
& iTransformer, $H{=}64$
& 0.0390 \s{0.0003} & 0.0592 \s{0.0006} & 0.1210 \s{0.0014} & 0.2374 \s{0.0051} & 0.3485 \s{0.0159} & 0.4581 \s{0.0116} \\
& Params, $H{=}32$
& 52.8K & 53.3K & 54.3K & 56.3K & 58.3K & 60.2K \\
& Params, $H{=}64$
& 203.9K & 204.9K & 206.8K & 210.7K & 214.6K & 218.5K \\
\midrule
PeMS-D4
& iTransformer, $H{=}32$
& 0.0494 \s{0.0001} & 0.0715 \s{0.0005} & 0.1444 \s{0.0012} & 0.2933 \s{0.0054} & 0.3991 \s{0.0097} & 0.5274 \s{0.0100} \\
& iTransformer, $H{=}64$
& 0.0490 \s{0.0006} & 0.0710 \s{0.0002} & 0.1408 \s{0.0023} & 0.2851 \s{0.0053} & 0.3991 \s{0.0082} & 0.5343 \s{0.0051} \\
& Params, $H{=}32$
& 52.8K & 53.3K & 54.3K & 56.3K & 58.3K & 60.2K \\
& Params, $H{=}64$
& 203.9K & 204.9K & 206.8K & 210.7K & 214.6K & 218.5K \\
\midrule
Water
& iTransformer, $H{=}32$
& 0.0683 \s{0.0021} & 0.2118 \s{0.0075} & 0.5455 \s{0.0085} & 0.6249 \s{0.0095} & 0.6315 \s{0.0033} & 0.7180 \s{0.0104} \\
& iTransformer, $H{=}64$
& 0.0647 \s{0.0013} & 0.2119 \s{0.0223} & 0.5263 \s{0.0141} & 0.5893 \s{0.0085} & 0.6079 \s{0.0081} & 0.6926 \s{0.0084} \\
& Params, $H{=}32$
& 35.2K & 35.5K & 36.2K & 37.5K & 38.8K & 40.2K \\
& Params, $H{=}64$
& 136.0K & 136.6K & 137.9K & 140.5K & 143.1K & 145.7K \\
\bottomrule
\end{tabular}%
}
\end{table*}
\subsection{Dataset Topology Analysis}
\label{app:topology_analysis}
Tables~\ref{tab:topology_summary} and~\ref{tab:operator_sparsity} summarize
the topological structure of the four datasets and the nonzero entries of
their operators. PeMS-D8 has fewer nodes than PeMS-D4 but more triangles
($80$ vs.\ $29$) and denser upper-order structure, as reflected by
nnz($B_2$), nnz($L_1^{\mathrm{upr}}$), and nnz($L_2$). PeMS-D4 also
contains nontrivial edge--triangle interactions. Water and PSML contain no
triangles and therefore represent fixed order-1 complexes with node--edge
coupling. 

\begin{table}[h]
\centering
\caption{Topological structure and normalized signal statistics. Signal
statistics are computed over the first 100 timesteps. ``Near-zero curl
\%'' denotes the fraction of triangle signal values with $|x|<0.01$.
For PeMS, triangle signals are node averages rather than boundary curls;
the reported percentage therefore refers to near-zero triangle signal
values. ``Near-zero grad \%'' denotes the fraction of entries of
$B_1^\top x^{(0)}$ with absolute value below $0.01$.}
\label{tab:topology_summary}
\resizebox{\textwidth}{!}{%
\begin{tabular}{lccccccccc}
\toprule
\textbf{Dataset} & $N_0$ & $N_1$ & $N_2$ &
nnz($L_1^{\mathrm{lwr}}$)+nnz($L_1^{\mathrm{upr}}$) &
nnz($L_2$) & Edge Std & Tri Std &
Near-zero curl \% & Near-zero grad \% \\
\midrule
PeMS-D4 & 307 & 340 & 29 & 1{,}724 & 51  & 0.426 & 0.363 & 0.03\% & 0.21\% \\
PeMS-D8 & 170 & 274 & 80 & 2{,}678 & 314 & 0.986 & 1.029 & 0.47\% & 0.42\% \\
Water   & 36  & 40  & 0  & 262     & 0   & 0.927 & ---   & ---    & 0.82\% \\
PSML    & 23  & 30  & 0  & 162     & 0   & 1.035 & ---   & ---    & 3.50\% \\
\bottomrule
\end{tabular}%
}
\end{table}

\begin{table}[h]
\centering
\caption{Nonzero entry counts for all topological operators.}
\label{tab:operator_sparsity}
\begin{tabular}{lcccccc}
\toprule
\textbf{Dataset} & nnz($B_1$) & nnz($B_2$) & nnz($L_0$) &
nnz($L_1^{\mathrm{lwr}}$) & nnz($L_1^{\mathrm{upr}}$) &
nnz($L_2$) \\
\midrule
PeMS-D4 & 680 & 87  & 987 & 1{,}474 & 250 & 51 \\
PeMS-D8 & 548 & 240 & 718 & 2{,}044 & 634 & 314 \\
Water   & 80  & 0   & 88  & 262     & 0   & 0 \\
PSML    & 60  & 0   & 83  & 162     & 0   & 0 \\
\bottomrule
\end{tabular}
\end{table}
\subsection{Hardware and Software}
\label{app:hardware}
All experiments are conducted on a SLURM-managed HPC cluster. Standard
experiments ($S \leq 20$) use NVIDIA V100 (16GB) or RTX~6000 (24GB) GPUs.
Long-horizon experiments ($S \geq 40$) use NVIDIA A40 (48GB) GPUs. The
software stack uses PyTorch \cite{paszke2019pytorch}.
\section{Further Experimental Results}
\label{app:further_results}

\subsection{Joint Multi-Order Forecasting}
This section reports the complete forecasting tables for the joint multi-order forecasting, including the Transformer
and GCN baselines omitted from the main text for space. The complete results are shown in Tables~\ref{tab:pems8-full}, \ref{tab:pems4-full}, \ref{tab:psml-full}, and
\ref{tab:water-full}. All other settings match the corresponding experiments in Section~\ref{sec:experiments}.

\begin{table}[h]
\centering
\caption{NMSE (lower is better) at forecast step $S$ on PeMS-D8
(mean $\pm$ std, 5 seeds).
\textbf{Bold}: best overall. \underline{Underline}: second best.
Last row: \textcolor{gainblue}{blue}/\textcolor{lossred}{red} =
gain/loss of our best vs.\ best baseline (\%).}
\label{tab:pems8-full}
\resizebox{\columnwidth}{!}{%
\begin{tabular}{lcccccc}
\toprule
\textbf{Model} & $S{=}5$ & $S{=}10$ & $S{=}20$ & $S{=}40$ & $S{=}60$ & $S{=}80$ \\
\midrule
\textbf{STORM} (both)
  & 0.0404 {\small$\pm$ 0.0005}
  & \textbf{0.0541} {\small$\pm$ 0.0007}
  & \underline{0.0963} {\small$\pm$ 0.0004}
  & \underline{0.1596} {\small$\pm$ 0.0041}
  & \underline{0.1959} {\small$\pm$ 0.0033}
  & \textbf{0.2310} {\small$\pm$ 0.0059} \\
\textbf{STORM} (hidden)
  & 0.0402 {\small$\pm$ 0.0005}
  & 0.0560 {\small$\pm$ 0.0004}
  & \textbf{0.0953} {\small$\pm$ 0.0019}
  & \textbf{0.1592} {\small$\pm$ 0.0093}
  & 0.2008 {\small$\pm$ 0.0065}
  & \underline{0.2370} {\small$\pm$ 0.0125} \\
\textbf{LightSTORM} (both)
  & 0.0403 {\small$\pm$ 0.0003}
  & 0.0558 {\small$\pm$ 0.0006}
  & 0.0982 {\small$\pm$ 0.0037}
  & 0.1652 {\small$\pm$ 0.0037}
  & \textbf{0.1951} {\small$\pm$ 0.0105}
  & 0.2462 {\small$\pm$ 0.0067} \\
\textbf{LightSTORM} (hidden)
  & 0.0403 {\small$\pm$ 0.0004}
  & \underline{0.0552} {\small$\pm$ 0.0008}
  & 0.0983 {\small$\pm$ 0.0029}
  & 0.1624 {\small$\pm$ 0.0055}
  & 0.2063 {\small$\pm$ 0.0090}
  & 0.2511 {\small$\pm$ 0.0177} \\
\midrule
iTransformer
  & \textbf{0.0388} {\small$\pm$ 0.0001}
  & 0.0604 {\small$\pm$ 0.0005}
  & 0.1248 {\small$\pm$ 0.0038}
  & 0.2451 {\small$\pm$ 0.0055}
  & 0.3439 {\small$\pm$ 0.0062}
  & 0.4656 {\small$\pm$ 0.0188} \\
xLSTM 
  & 0.0403 {\small$\pm$ 0.0003}
  & 0.0625 {\small$\pm$ 0.0006}
  & 0.1359 {\small$\pm$ 0.0022}
  & 0.3593 {\small$\pm$ 0.0016}
  & 0.5687 {\small$\pm$ 0.0065}
  & 0.7092 {\small$\pm$ 0.0009} \\
Transformer
  & 0.0426 {\small$\pm$ 0.0007}
  & 0.0653 {\small$\pm$ 0.0012}
  & 0.1427 {\small$\pm$ 0.0033}
  & 0.3726 {\small$\pm$ 0.0087}
  & 0.5720 {\small$\pm$ 0.0033}
  & 0.6879 {\small$\pm$ 0.0061} \\
LSTM
  & \underline{0.0392} {\small$\pm$ 0.0004}
  & 0.0622 {\small$\pm$ 0.0009}
  & 0.1373 {\small$\pm$ 0.0007}
  & 0.3616 {\small$\pm$ 0.0085}
  & 0.5640 {\small$\pm$ 0.0064}
  & 0.6958 {\small$\pm$ 0.0066} \\
GCN
  & 0.1051 {\small$\pm$ 0.0022}
  & 0.1495 {\small$\pm$ 0.0026}
  & 0.3006 {\small$\pm$ 0.0025}
  & 0.6032 {\small$\pm$ 0.0021}
  & 0.7594 {\small$\pm$ 0.0018}
  & 0.8419 {\small$\pm$ 0.0033} \\
GCN-xLSTM
  & 0.0404 {\small$\pm$ 0.0002}
  & 0.0622 {\small$\pm$ 0.0006}
  & 0.1333 {\small$\pm$ 0.0029}
  & 0.2909 {\small$\pm$ 0.0064}
  & 0.4427 {\small$\pm$ 0.0053}
  & 0.5623 {\small$\pm$ 0.0092} \\
SC-VAR
  & 0.0508 {\small$\pm$ 0.0002}
  & 0.0966 {\small$\pm$ 0.0007}
  & 0.2407 {\small$\pm$ 0.0003}
  & 0.5675 {\small$\pm$ 0.0004}
  & 0.7904 {\small$\pm$ 0.0001}
  & 0.8934 {\small$\pm$ 0.0007} \\
SCRNN
  & 0.8706 {\small$\pm$ 0.0004}
  & 0.8726 {\small$\pm$ 0.0003}
  & 0.8753 {\small$\pm$ 0.0006}
  & 0.8817 {\small$\pm$ 0.0060}
  & 0.8820 {\small$\pm$ 0.0033}
  & 0.8856 {\small$\pm$ 0.0020} \\
\midrule
\textit{Gain vs.\ best baseline}
  & \textcolor{lossred}{$-$3.6\%}
  & \textcolor{gainblue}{$+$10.4\%}
  & \textcolor{gainblue}{$+$23.6\%}
  & \textcolor{gainblue}{$+$35.0\%}
  & \textcolor{gainblue}{$+$43.3\%}
  & \textcolor{gainblue}{$+$50.4\%} \\
\bottomrule
\end{tabular}%
}
\end{table}

\begin{table}[h]
\centering
\caption{NMSE (lower is better) at forecast step $S$ on PeMS-D4
(mean $\pm$ std, 5 seeds).
\textbf{Bold}: best overall. \underline{Underline}: second best.
Last row: \textcolor{gainblue}{blue}/\textcolor{lossred}{red} =
gain/loss of our best vs.\ best baseline (\%).}
\label{tab:pems4-full}
\resizebox{\columnwidth}{!}{%
\begin{tabular}{lcccccc}
\toprule
\textbf{Model} & $S{=}5$ & $S{=}10$ & $S{=}20$ & $S{=}40$ & $S{=}60$ & $S{=}80$ \\
\midrule
\textbf{STORM} (both)
  & 0.0495 {\small$\pm$ 0.0002}
  & \underline{0.0725} {\small$\pm$ 0.0004}
  & \underline{0.1214} {\small$\pm$ 0.0013}
  & \textbf{0.2247} {\small$\pm$ 0.0033}
  & \textbf{0.2686} {\small$\pm$ 0.0031}
  & \textbf{0.3164} {\small$\pm$ 0.0017} \\
\textbf{STORM} (hidden)
  & \underline{0.0494} {\small$\pm$ 0.0003}
  & 0.0728 {\small$\pm$ 0.0008}
  & \textbf{0.1206} {\small$\pm$ 0.0020}
  & \underline{0.2259} {\small$\pm$ 0.0006}
  & \underline{0.2759} {\small$\pm$ 0.0077}
  & \underline{0.3287} {\small$\pm$ 0.0179} \\
\textbf{LightSTORM} (both)
  & 0.0494 {\small$\pm$ 0.0004}
  & 0.0735 {\small$\pm$ 0.0005}
  & 0.1244 {\small$\pm$ 0.0008}
  & 0.2297 {\small$\pm$ 0.0051}
  & 0.2886 {\small$\pm$ 0.0051}
  & 0.3458 {\small$\pm$ 0.0061} \\
\textbf{LightSTORM} (hidden)
  & \textbf{0.0491} {\small$\pm$ 0.0002}
  & 0.0729 {\small$\pm$ 0.0009}
  & 0.1253 {\small$\pm$ 0.0023}
  & 0.2449 {\small$\pm$ 0.0069}
  & 0.3093 {\small$\pm$ 0.0133}
  & 0.3626 {\small$\pm$ 0.0074} \\
\midrule
iTransformer
  & \underline{0.0494} {\small$\pm$ 0.0001}
  & \textbf{0.0715} {\small$\pm$ 0.0005}
  & 0.1444 {\small$\pm$ 0.0012}
  & 0.2933 {\small$\pm$ 0.0054}
  & 0.3991 {\small$\pm$ 0.0097}
  & 0.5274 {\small$\pm$ 0.0100} \\
xLSTM 
  & 0.0498 {\small$\pm$ 0.0002}
  & 0.0788 {\small$\pm$ 0.0005}
  & 0.1676 {\small$\pm$ 0.0014}
  & 0.4170 {\small$\pm$ 0.0015}
  & 0.6550 {\small$\pm$ 0.0042}
  & 0.7567 {\small$\pm$ 0.0060} \\
Transformer
  & 0.0516 {\small$\pm$ 0.0002}
  & 0.0829 {\small$\pm$ 0.0003}
  & 0.1740 {\small$\pm$ 0.0029}
  & 0.4298 {\small$\pm$ 0.0039}
  & 0.6640 {\small$\pm$ 0.0065}
  & 0.7605 {\small$\pm$ 0.0018} \\
LSTM
  & 0.0499 {\small$\pm$ 0.0002}
  & 0.0789 {\small$\pm$ 0.0004}
  & 0.1690 {\small$\pm$ 0.0005}
  & 0.4202 {\small$\pm$ 0.0036}
  & 0.6500 {\small$\pm$ 0.0052}
  & 0.7589 {\small$\pm$ 0.0044} \\
GCN
  & 0.0999 {\small$\pm$ 0.0026}
  & 0.1564 {\small$\pm$ 0.0017}
  & 0.3116 {\small$\pm$ 0.0007}
  & 0.6327 {\small$\pm$ 0.0003}
  & 0.8214 {\small$\pm$ 0.0011}
  & 0.9063 {\small$\pm$ 0.0003} \\
GCN-xLSTM
  & 0.0495 {\small$\pm$ 0.0004}
  & 0.0779 {\small$\pm$ 0.0004}
  & 0.1573 {\small$\pm$ 0.0012}
  & 0.3641 {\small$\pm$ 0.0022}
  & 0.5420 {\small$\pm$ 0.0043}
  & 0.6453 {\small$\pm$ 0.0077} \\
SC-VAR
  & 0.0623 {\small$\pm$ 0.0004}
  & 0.1173 {\small$\pm$ 0.0009}
  & 0.2717 {\small$\pm$ 0.0005}
  & 0.6046 {\small$\pm$ 0.0004}
  & 0.8303 {\small$\pm$ 0.0002}
  & 0.9339 {\small$\pm$ 0.0004} \\
SCRNN
  & 0.8036 {\small$\pm$ 0.0002}
  & 0.8057 {\small$\pm$ 0.0012}
  & 0.8137 {\small$\pm$ 0.0010}
  & 0.8187 {\small$\pm$ 0.0023}
  & 0.8151 {\small$\pm$ 0.0013}
  & 0.8257 {\small$\pm$ 0.0011} \\
\midrule
\textit{Gain vs.\ best baseline}
  & \textcolor{gainblue}{$+$0.6\%}
  & \textcolor{lossred}{$-$1.4\%}
  & \textcolor{gainblue}{$+$16.5\%}
  & \textcolor{gainblue}{$+$23.4\%}
  & \textcolor{gainblue}{$+$32.7\%}
  & \textcolor{gainblue}{$+$40.0\%} \\
\bottomrule
\end{tabular}%
}
\end{table}

\begin{table}[h]
\centering
\caption{NMSE (lower is better) at forecast step $S$ on PSML
(mean $\pm$ std, 5 seeds).
\textbf{Bold}: best overall. \underline{Underline}: second best.
Last row: \textcolor{gainblue}{blue}/\textcolor{lossred}{red} =
gain/loss of our best vs.\ best baseline (\%).}
\label{tab:psml-full}
\resizebox{\columnwidth}{!}{%
\begin{tabular}{lcccccc}
\toprule
\textbf{Model} & $S{=}5$ & $S{=}10$ & $S{=}20$ & $S{=}40$ & $S{=}60$ & $S{=}80$ \\
\midrule
\textbf{STORM} (both)
  & \underline{0.00045} {\small$\pm$ 0.00006}
  & \underline{0.00116} {\small$\pm$ 0.00008}
  & \textbf{0.00330} {\small$\pm$ 0.00028}
  & \textbf{0.01216} {\small$\pm$ 0.00204}
  & 0.01694 {\small$\pm$ 0.00146}
  & 0.01573 {\small$\pm$ 0.00191} \\
\textbf{STORM} (hidden)
  & \textbf{0.00043} {\small$\pm$ 0.00006}
  & \textbf{0.00114} {\small$\pm$ 0.00015}
  & \underline{0.00336} {\small$\pm$ 0.00051}
  & 0.01290 {\small$\pm$ 0.00167}
  & \underline{0.01597} {\small$\pm$ 0.00078}
  & \textbf{0.01539} {\small$\pm$ 0.00190} \\
\textbf{LightSTORM} (both)
  & 0.00046 {\small$\pm$ 0.00001}
  & 0.00129 {\small$\pm$ 0.00022}
  & 0.00393 {\small$\pm$ 0.00043}
  & 0.01302 {\small$\pm$ 0.00234}
  & 0.01621 {\small$\pm$ 0.00183}
  & 0.01564 {\small$\pm$ 0.00201} \\
\textbf{LightSTORM} (hidden)
  & 0.00049 {\small$\pm$ 0.00006}
  & 0.00129 {\small$\pm$ 0.00012}
  & 0.00397 {\small$\pm$ 0.00029}
  & \underline{0.01287} {\small$\pm$ 0.00159}
  & \textbf{0.01592} {\small$\pm$ 0.00173}
  & \underline{0.01554} {\small$\pm$ 0.00091} \\
\midrule
iTransformer
  & 0.00050 {\small$\pm$ 0.00004}
  & 0.00128 {\small$\pm$ 0.00011}
  & 0.00502 {\small$\pm$ 0.00028}
  & 0.01767 {\small$\pm$ 0.00057}
  & 0.02472 {\small$\pm$ 0.00172}
  & 0.02575 {\small$\pm$ 0.00108} \\
xLSTM
  & 0.00069 {\small$\pm$ 0.00005}
  & 0.00218 {\small$\pm$ 0.00012}
  & 0.00808 {\small$\pm$ 0.00022}
  & 0.02638 {\small$\pm$ 0.00197}
  & 0.03144 {\small$\pm$ 0.00094}
  & 0.02957 {\small$\pm$ 0.00383} \\
Transformer
  & 0.00102 {\small$\pm$ 0.00017}
  & 0.00301 {\small$\pm$ 0.00070}
  & 0.00838 {\small$\pm$ 0.00043}
  & 0.02199 {\small$\pm$ 0.00190}
  & 0.02601 {\small$\pm$ 0.00121}
  & 0.02122 {\small$\pm$ 0.00042} \\
LSTM
  & 0.00070 {\small$\pm$ 0.00005}
  & 0.00221 {\small$\pm$ 0.00006}
  & 0.00667 {\small$\pm$ 0.00056}
  & 0.02048 {\small$\pm$ 0.00080}
  & 0.02749 {\small$\pm$ 0.00051}
  & 0.02394 {\small$\pm$ 0.00110} \\
GCN
  & 0.03430 {\small$\pm$ 0.00431}
  & 0.03181 {\small$\pm$ 0.00452}
  & 0.04838 {\small$\pm$ 0.00800}
  & 0.07429 {\small$\pm$ 0.01060}
  & 0.07031 {\small$\pm$ 0.00811}
  & 0.07700 {\small$\pm$ 0.01112} \\
GCN-xLSTM
  & 0.00070 {\small$\pm$ 0.00011}
  & 0.00177 {\small$\pm$ 0.00017}
  & 0.00686 {\small$\pm$ 0.00094}
  & 0.01831 {\small$\pm$ 0.00163}
  & 0.01994 {\small$\pm$ 0.00145}
  & 0.01823 {\small$\pm$ 0.00167} \\
SC-VAR
  & 0.00185 {\small$\pm$ 0.00008}
  & 0.00499 {\small$\pm$ 0.00019}
  & 0.01459 {\small$\pm$ 0.00017}
  & 0.03663 {\small$\pm$ 0.00021}
  & 0.05169 {\small$\pm$ 0.00014}
  & 0.05395 {\small$\pm$ 0.00015} \\
SCRNN
  & 0.00108 {\small$\pm$ 0.00015}
  & 0.00261 {\small$\pm$ 0.00064}
  & 0.00555 {\small$\pm$ 0.00085}
  & 0.01457 {\small$\pm$ 0.00126}
  & 0.02027 {\small$\pm$ 0.00139}
  & 0.02378 {\small$\pm$ 0.00289} \\
\midrule
\textit{Gain vs.\ best baseline}
  & \textcolor{gainblue}{$+$14.0\%}
  & \textcolor{gainblue}{$+$10.9\%}
  & \textcolor{gainblue}{$+$34.3\%}
  & \textcolor{gainblue}{$+$16.5\%}
  & \textcolor{gainblue}{$+$20.2\%}
  & \textcolor{gainblue}{$+$15.6\%} \\
\bottomrule
\end{tabular}%
}
\end{table}

\begin{table}[h]
\centering
\caption{NMSE (lower is better) at forecast step $S$ on Water (mean $\pm$ std, 5 seeds).
\textbf{Bold}: best overall. \underline{Underline}: second best.
Last row: \textcolor{gainblue}{blue}/\textcolor{lossred}{red} =
gain/loss of our best vs.\ best baseline (\%).}
\label{tab:water-full}
\resizebox{\columnwidth}{!}{%
\begin{tabular}{lcccccc}
\toprule
\textbf{Model} & $S{=}5$ & $S{=}10$ & $S{=}20$ & $S{=}40$ & $S{=}60$ & $S{=}80$ \\
\midrule
\textbf{STORM} (both)
  & 0.0679 {\small$\pm$ 0.0010}
  & 0.2772 {\small$\pm$ 0.0035}
  & \underline{0.3519} {\small$\pm$ 0.0144}
  & 0.5517 {\small$\pm$ 0.0143}
  & \textbf{0.6135} {\small$\pm$ 0.0125}
  & \textbf{0.6417} {\small$\pm$ 0.0113} \\
\textbf{STORM} (hidden)
  & \textbf{0.0655} {\small$\pm$ 0.0027}
  & 0.2720 {\small$\pm$ 0.0098}
  & \textbf{0.3509} {\small$\pm$ 0.0122}
  & \textbf{0.5471} {\small$\pm$ 0.0176}
  & \underline{0.6222} {\small$\pm$ 0.0123}
  & \underline{0.6548} {\small$\pm$ 0.0105} \\
\textbf{LightSTORM} (both)
  & 0.0697 {\small$\pm$ 0.0010}
  & 0.3016 {\small$\pm$ 0.0061}
  & 0.4143 {\small$\pm$ 0.0175}
  & \underline{0.5495} {\small$\pm$ 0.0103}
  & 0.6379 {\small$\pm$ 0.0097}
  & 0.6884 {\small$\pm$ 0.0144} \\
\textbf{LightSTORM} (hidden)
  & 0.0696 {\small$\pm$ 0.0020}
  & 0.3054 {\small$\pm$ 0.0053}
  & 0.4144 {\small$\pm$ 0.0227}
  & 0.5604 {\small$\pm$ 0.0077}
  & 0.6321 {\small$\pm$ 0.0163}
  & 0.6768 {\small$\pm$ 0.0055} \\
\midrule
iTransformer
  & 0.0683 {\small$\pm$ 0.0021}
  & \textbf{0.2118} {\small$\pm$ 0.0075}
  & 0.5455 {\small$\pm$ 0.0085}
  & 0.6249 {\small$\pm$ 0.0095}
  & 0.6315 {\small$\pm$ 0.0033}
  & 0.7180 {\small$\pm$ 0.0104} \\
xLSTM 
  & 0.0745 {\small$\pm$ 0.0018}
  & 0.2809 {\small$\pm$ 0.0088}
  & 0.5884 {\small$\pm$ 0.0123}
  & 0.6303 {\small$\pm$ 0.0060}
  & 0.7035 {\small$\pm$ 0.0098}
  & 0.7687 {\small$\pm$ 0.0046} \\
Transformer
  & 0.1012 {\small$\pm$ 0.0010}
  & 0.3400 {\small$\pm$ 0.0230}
  & 0.5490 {\small$\pm$ 0.0029}
  & 0.6091 {\small$\pm$ 0.0054}
  & 0.6654 {\small$\pm$ 0.0052}
  & 0.7073 {\small$\pm$ 0.0062} \\
LSTM
  & \underline{0.0658} {\small$\pm$ 0.0039}
  & \underline{0.2380} {\small$\pm$ 0.0083}
  & 0.5576 {\small$\pm$ 0.0081}
  & 0.5984 {\small$\pm$ 0.0061}
  & 0.6469 {\small$\pm$ 0.0065}
  & 0.7090 {\small$\pm$ 0.0088} \\
GCN
  & 0.3428 {\small$\pm$ 0.0019}
  & 0.6259 {\small$\pm$ 0.0014}
  & 0.8590 {\small$\pm$ 0.0013}
  & 0.9400 {\small$\pm$ 0.0023}
  & 0.7277 {\small$\pm$ 0.0009}
  & 0.9274 {\small$\pm$ 0.0012} \\
GCN-xLSTM
  & 0.0739 {\small$\pm$ 0.0041}
  & 0.3252 {\small$\pm$ 0.0207}
  & 0.5305 {\small$\pm$ 0.0158}
  & 0.5990 {\small$\pm$ 0.0101}
  & 0.6512 {\small$\pm$ 0.0109}
  & 0.7182 {\small$\pm$ 0.0070} \\
SC-VAR
  & 0.2353 {\small$\pm$ 0.0109}
  & 0.5703 {\small$\pm$ 0.0077}
  & 0.8588 {\small$\pm$ 0.0056}
  & 0.8928 {\small$\pm$ 0.0035}
  & 0.7244 {\small$\pm$ 0.0004}
  & 0.9276 {\small$\pm$ 0.0088} \\
SCRNN
  & 0.6467 {\small$\pm$ 0.0035}
  & 0.6617 {\small$\pm$ 0.0047}
  & 0.6577 {\small$\pm$ 0.0074}
  & 0.7245 {\small$\pm$ 0.0249}
  & 0.7266 {\small$\pm$ 0.0308}
  & 0.7644 {\small$\pm$ 0.0297} \\
\midrule
\textit{Gain vs.\ best baseline}
  & \textcolor{gainblue}{$+$0.5\%}
  & \textcolor{lossred}{$-$28.4\%}
  & \textcolor{gainblue}{$+$33.9\%}
  & \textcolor{gainblue}{$+$8.6\%}
  & \textcolor{gainblue}{$+$2.9\%}
  & \textcolor{gainblue}{$+$9.3\%} \\
\bottomrule
\end{tabular}%
}
\end{table}

\subsubsection{STORM and LightSTORM vs.\ sequence models}
\begin{figure*}[h]
\centering
\includegraphics[width=\linewidth]{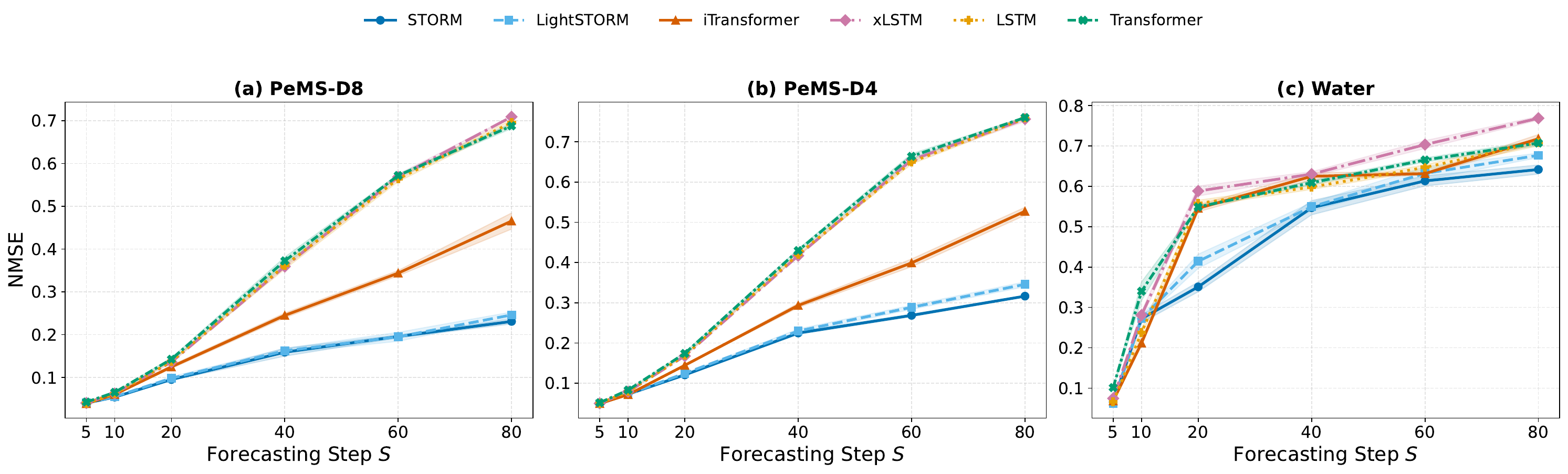}
\caption{Comparison with topology-unaware sequence baselines. NMSE is reported
at forecasting step \(S\) with \(\pm 1\) std over 5 seeds. Lower is better. For STORM and LightSTORM, each point reports the best evaluated
injection variant at that forecasting step. On the traffic datasets, the
sequence baselines are competitive at short steps but degrade more rapidly at
medium and long steps. On Water, sequence baselines remain strong at short
steps, while STORM is more accurate from medium steps onward.}
\label{fig:appendix-sequence}
\end{figure*}

Figure~\ref{fig:appendix-sequence} compares STORM and LightSTORM with
topology-unaware sequence models: LSTM, xLSTM, Transformer, and
iTransformer. The comparison shows that the long-horizon gains are not due to
a single weak baseline. On the traffic datasets, iTransformer is the strongest
sequence baseline at short forecasting steps, but its error grows faster as
the forecasting step increases. At $S{=}80$, iTransformer reaches final-step
NMSE $0.466$ on PeMS-D8 and $0.527$ on PeMS-D4, while STORM remains below
$0.32$ on both datasets. LightSTORM follows the same trend with a smaller
filter parameterization, remaining close to STORM on PeMS-D8 and ahead of the
sequence baselines at medium and long steps on both traffic datasets. On
Water, sequence baselines are competitive at short steps, especially around
$S{=}10$, but STORM becomes more accurate from medium forecasting steps
onward. On PSML, the best STORM and LightSTORM variant also outperforms all
sequence baselines at every horizon. At $S{=}80$, STORM reaches NMSE
$0.0154$, compared with $0.0212$ for Transformer, the strongest sequence
baseline (Table~\ref{tab:psml-full}).
\subsubsection{STORM and LightSTORM vs.\ spatially-aware models}
\begin{figure*}[h]
\centering
\includegraphics[width=\linewidth]{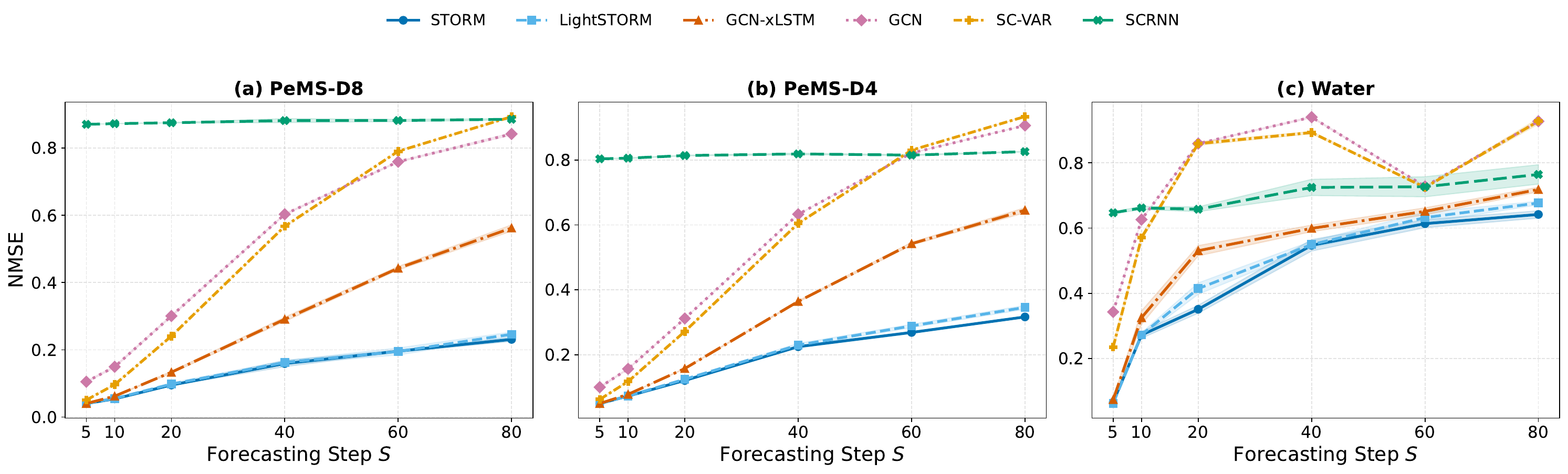}
\caption{Comparison with graph-based and simplicial baselines. NMSE is reported
at forecasting step \(S\) with \(\pm 1\) std over 5 seeds. Lower is better. For STORM and LightSTORM, each point reports the best evaluated
injection variant at that forecasting step. GCN-xLSTM is the strongest
spatially-aware baseline in most cases, but it does not close the medium- and
long-step gap on the traffic datasets. The results support combining gated
recurrence with multi-order topological filtering rather than using spatial
structure or recurrent memory in isolation.}
\label{fig:appendix-topology}
\end{figure*}

Figure~\ref{fig:appendix-topology} compares STORM and LightSTORM with
baselines that use graph or simplicial structure: GCN, GCN-xLSTM, SC-VAR,
and SCRNN. Among these models, GCN-xLSTM is generally the strongest spatial
baseline, showing that combining graph structure with recurrence is beneficial.
However, its node-centric pairwise representation does not close the gap to
STORM at medium and long forecasting steps on the traffic datasets. The
simplicial baselines SC-VAR and SCRNN also remain substantially less accurate
in this setting, suggesting that using simplicial structure alone is not
sufficient without a gated recurrent mechanism that updates memory through
multi-order topology. On Water, the gap is smaller, consistent with the absence
of triangles, but STORM remains competitive with or better than the strongest
spatial baselines from medium steps onward. On PSML, SCRNN is the strongest
spatial baseline at $S{=}20$ and $S{=}40$, while GCN-xLSTM performs best at
the remaining horizons. STORM and LightSTORM achieve lower errors throughout
(Table~\ref{tab:psml-full}).
\subsection{Node-Only Forecasting Results}
\label{app:iclr-node-results}
Tables~\ref{tab:iclr-node-nmse-full-d4} and
\ref{tab:iclr-node-nmse-full-d8} report the complete node-forecasting results.
Final-step NMSE evaluates the prediction at the furthest forecast step $S$,
while all-step NMSE aggregates the error over the full predicted sequence.
All results are averaged over five runs.

\begin{table*}[h]
\centering
\caption{PeMS-D4 node forecasting. Final-step and all-step NMSE
(mean $\pm$ standard deviation over five runs; lower is better).}
\label{tab:iclr-node-nmse-full-d4}

\scriptsize
\setlength{\tabcolsep}{2.5pt}
\renewcommand{\arraystretch}{1.08}

\begin{tabular*}{\textwidth}{@{\extracolsep{\fill}}lcccccc@{}}
\toprule
\textbf{Model} & $S=5$ & $S=10$ & $S=20$ & $S=40$ & $S=60$ & $S=80$ \\
\midrule
\multicolumn{7}{@{}l}{\emph{Final-step NMSE}} \\
\midrule

STORM
& $0.0545\pm0.0005$
& $0.0783\pm0.0012$
& $0.1258\pm0.0016$
& $0.2196\pm0.0022$
& $0.2568\pm0.0072$
& $0.2859\pm0.0058$ \\

LightSTORM
& $0.0553\pm0.0002$
& $0.0776\pm0.0009$
& $0.1223\pm0.0022$
& $0.2143\pm0.0030$
& $0.2495\pm0.0072$
& $0.2885\pm0.0151$ \\

\addlinespace[2pt]

Graph WaveNet
& $0.0567\pm0.0005$
& $0.0836\pm0.0031$
& $0.1494\pm0.0055$
& $0.2959\pm0.0127$
& $0.3982\pm0.0325$
& $0.5130\pm0.0271$ \\

STID
& $0.0557\pm0.0002$
& $0.0837\pm0.0035$
& $0.1427\pm0.0024$
& $0.2700\pm0.0036$
& $0.3538\pm0.0043$
& $0.3996\pm0.0064$ \\

STAEformer
& $0.0553\pm0.0002$
& $0.0799\pm0.0005$
& $0.1292\pm0.0052$
& $0.1709\pm0.0085$
& $0.1831\pm0.0130$
& $0.2196\pm0.0252$ \\

DCRNN
& $0.0554\pm0.0002$
& $0.0869\pm0.0028$
& $0.1999\pm0.0309$
& $0.4091\pm0.0175$
& $0.6563\pm0.0215$
& $0.8598\pm0.0661$ \\

\midrule
\multicolumn{7}{@{}l}{\emph{All-step NMSE}} \\
\midrule

STORM
& $0.0446\pm0.0002$
& $0.0578\pm0.0004$
& $0.0783\pm0.0006$
& $0.1234\pm0.0016$
& $0.1553\pm0.0033$
& $0.1736\pm0.0033$ \\

LightSTORM
& $0.0452\pm0.0001$
& $0.0570\pm0.0004$
& $0.0763\pm0.0010$
& $0.1204\pm0.0007$
& $0.1495\pm0.0026$
& $0.1703\pm0.0062$ \\

\addlinespace[2pt]

Graph WaveNet
& $0.0455\pm0.0002$
& $0.0594\pm0.0016$
& $0.0868\pm0.0025$
& $0.1560\pm0.0053$
& $0.2103\pm0.0128$
& $0.2607\pm0.0105$ \\

STID
& $0.0459\pm0.0003$
& $0.0594\pm0.0015$
& $0.0856\pm0.0009$
& $0.1457\pm0.0015$
& $0.1969\pm0.0014$
& $0.2372\pm0.0031$ \\

STAEformer
& $0.0454\pm0.0001$
& $0.0569\pm0.0003$
& $0.0770\pm0.0018$
& $0.1030\pm0.0029$
& $0.1178\pm0.0031$
& $0.1351\pm0.0089$ \\

DCRNN
& $0.0451\pm0.0001$
& $0.0608\pm0.0017$
& $0.1070\pm0.0164$
& $0.2012\pm0.0083$
& $0.3224\pm0.0153$
& $0.4428\pm0.0303$ \\

\bottomrule
\end{tabular*}
\end{table*}

\begin{table*}[h]
\centering
\caption{PeMS-D8 node forecasting. Final-step and all-step NMSE
(mean $\pm$ standard deviation over five runs; lower is better).}
\label{tab:iclr-node-nmse-full-d8}

\scriptsize
\setlength{\tabcolsep}{2.5pt}
\renewcommand{\arraystretch}{1.08}

\begin{tabular*}{\textwidth}{@{\extracolsep{\fill}}lcccccc@{}}
\toprule
\textbf{Model} & $S=5$ & $S=10$ & $S=20$ & $S=40$ & $S=60$ & $S=80$ \\
\midrule
\multicolumn{7}{@{}l}{\emph{Final-step NMSE}} \\
\midrule

STORM
& $0.0432\pm0.0005$
& $0.0586\pm0.0020$
& $0.1001\pm0.0038$
& $0.1599\pm0.0080$
& $0.1935\pm0.0056$
& $0.2283\pm0.0147$ \\

LightSTORM
& $0.0439\pm0.0002$
& $0.0585\pm0.0004$
& $0.0998\pm0.0012$
& $0.1438\pm0.0093$
& $0.1832\pm0.0122$
& $0.2007\pm0.0089$ \\

\addlinespace[2pt]

Graph WaveNet
& $0.0448\pm0.0018$
& $0.0620\pm0.0013$
& $0.1181\pm0.0037$
& $0.2332\pm0.0073$
& $0.3415\pm0.0232$
& $0.4346\pm0.0696$ \\

STID
& $0.0414\pm0.0004$
& $0.0599\pm0.0008$
& $0.1058\pm0.0020$
& $0.2053\pm0.0026$
& $0.3027\pm0.0034$
& $0.3673\pm0.0056$ \\

STAEformer
& $0.0427\pm0.0001$
& $0.0644\pm0.0004$
& $0.1209\pm0.0023$
& $0.1925\pm0.0082$
& $0.2334\pm0.0152$
& $0.1965\pm0.0325$ \\

DCRNN
& $0.0440\pm0.0005$
& $0.0670\pm0.0029$
& $0.1395\pm0.0029$
& $0.3285\pm0.0295$
& $0.5349\pm0.0341$
& $0.7199\pm0.0482$ \\

\midrule
\multicolumn{7}{@{}l}{\emph{All-step NMSE}} \\
\midrule

STORM
& $0.0342\pm0.0004$
& $0.0437\pm0.0012$
& $0.0633\pm0.0012$
& $0.0928\pm0.0020$
& $0.1152\pm0.0029$
& $0.1343\pm0.0041$ \\

LightSTORM
& $0.0348\pm0.0003$
& $0.0433\pm0.0002$
& $0.0623\pm0.0012$
& $0.0857\pm0.0025$
& $0.1079\pm0.0038$
& $0.1216\pm0.0039$ \\

\addlinespace[2pt]

Graph WaveNet
& $0.0337\pm0.0011$
& $0.0449\pm0.0006$
& $0.0684\pm0.0008$
& $0.1234\pm0.0034$
& $0.1765\pm0.0086$
& $0.2250\pm0.0365$ \\

STID
& $0.0339\pm0.0004$
& $0.0440\pm0.0006$
& $0.0639\pm0.0008$
& $0.1128\pm0.0012$
& $0.1600\pm0.0012$
& $0.2028\pm0.0026$ \\

STAEformer
& $0.0339\pm0.0001$
& $0.0445\pm0.0002$
& $0.0671\pm0.0007$
& $0.1074\pm0.0021$
& $0.1269\pm0.0061$
& $0.1258\pm0.0123$ \\

DCRNN
& $0.0350\pm0.0006$
& $0.0470\pm0.0010$
& $0.0785\pm0.0015$
& $0.1598\pm0.0099$
& $0.2565\pm0.0138$
& $0.3556\pm0.0204$ \\

\bottomrule
\end{tabular*}
\end{table*}
\subsection{Joint Multi-Order Forecasting vs. Deterministically Lifted Node Predictions}
\label{app:iclr-deterministic-lifting}
On the PeMS datasets, edge and triangle signals are constructed
deterministically from node observations. We therefore investigate
whether forecasting node signals alone and subsequently lifting the
predictions is sufficient to match the performance of joint multi-order
forecasting.

To do so, we use DCRNN~\cite{li2018dcrnn}, Graph
WaveNet~\cite{wu2019graph}, and STID~\cite{shao2022spatial} to
forecast node signals. We then apply the same deterministic lifting
operations used to construct the edge and triangle targets to their
node predictions. We compare the resulting multi-order predictions
with STORM and LightSTORM using final-step pooled multi-order NMSE.
Tables~\ref{tab:iclr-lift-pems4} and \ref{tab:iclr-lift-pems8}
report the results over five seeds. For STORM and LightSTORM, we
report the best evaluated variant at each forecasting horizon.

\begin{table*}[h!]
\centering
\caption{Joint multi-order forecasting vs.\ deterministically
lifted node predictions on PeMS-D4. Final-step pooled NMSE
(mean $\pm$ standard deviation over five seeds; lower is better).
\textbf{Bold}: best. \underline{Underline}: second best.}
\label{tab:iclr-lift-pems4}

\scriptsize
\setlength{\tabcolsep}{3.0pt}
\renewcommand{\arraystretch}{1.05}

\resizebox{\textwidth}{!}{%
\begin{tabular}{lcccccc}
\toprule
\textbf{Model}
& $S=5$ & $S=10$ & $S=20$
& $S=40$ & $S=60$ & $S=80$ \\
\midrule

DCRNN + lift
& $\mathbf{0.0483\pm0.0002}$
& $0.0789\pm0.0028$
& $0.1930\pm0.0311$
& $0.4018\pm0.0181$
& $0.6548\pm0.0212$
& $0.8595\pm0.0635$ \\

Graph WaveNet + lift
& $0.0500\pm0.0005$
& $\underline{0.0756\pm0.0031}$
& $0.1407\pm0.0056$
& $0.2899\pm0.0117$
& $0.3969\pm0.0337$
& $0.5179\pm0.0308$ \\

STID + lift
& $\underline{0.0488\pm0.0002}$
& $0.0762\pm0.0035$
& $\underline{0.1356\pm0.0024}$
& $\underline{0.2678\pm0.0043}$
& $\underline{0.3558\pm0.0048}$
& $\underline{0.4031\pm0.0079}$ \\

Best STORM/LightSTORM
& $0.0491\pm0.0002$
& $\mathbf{0.0725\pm0.0004}$
& $\mathbf{0.1206\pm0.0020}$
& $\mathbf{0.2247\pm0.0033}$
& $\mathbf{0.2686\pm0.0031}$
& $\mathbf{0.3164\pm0.0017}$ \\

\bottomrule
\end{tabular}%
}
\end{table*}

\begin{table*}[h!]
\centering
\caption{Joint multi-order forecasting vs.\ deterministically
lifted node predictions on PeMS-D8. Final-step pooled NMSE
(mean $\pm$ standard deviation over five seeds; lower is better).
\textbf{Bold}: best. \underline{Underline}: second best.}
\label{tab:iclr-lift-pems8}

\scriptsize
\setlength{\tabcolsep}{3.0pt}
\renewcommand{\arraystretch}{1.05}

\resizebox{\textwidth}{!}{%
\begin{tabular}{lcccccc}
\toprule
\textbf{Model}
& $S=5$ & $S=10$ & $S=20$
& $S=40$ & $S=60$ & $S=80$ \\
\midrule

DCRNN + lift
& $0.0408\pm0.0006$
& $0.0619\pm0.0031$
& $0.1326\pm0.0037$
& $0.3173\pm0.0332$
& $0.5309\pm0.0380$
& $0.7433\pm0.0520$ \\

Graph WaveNet + lift
& $0.0411\pm0.0018$
& $0.0566\pm0.0015$
& $0.1149\pm0.0057$
& $0.2357\pm0.0088$
& $0.3497\pm0.0255$
& $0.4582\pm0.0729$ \\

STID + lift
& $\mathbf{0.0375\pm0.0004}$
& $\underline{0.0545\pm0.0008}$
& $\underline{0.1009\pm0.0023}$
& $\underline{0.2057\pm0.0027}$
& $\underline{0.3116\pm0.0046}$
& $\underline{0.3838\pm0.0065}$ \\

Best STORM/LightSTORM
& $\underline{0.0402\pm0.0005}$
& $\mathbf{0.0541\pm0.0007}$
& $\mathbf{0.0953\pm0.0019}$
& $\mathbf{0.1592\pm0.0093}$
& $\mathbf{0.1951\pm0.0105}$
& $\mathbf{0.2310\pm0.0059}$ \\

\bottomrule
\end{tabular}%
}
\end{table*}

The results show that the best STORM/LightSTORM variant achieves
lower pooled multi-order NMSE than all three lifted node forecasters
at every horizon $S\geq10$. The difference becomes larger at
longer horizons. At $S=80$, the error is reduced by 21.5\% on
PeMS-D4 and 39.8\% on PeMS-D8 relative to the strongest lifted
baseline, STID.

Although the higher-order targets are deterministic functions
of node observations, forecasting nodes first and lifting the
predictions does not achieve the same performance as joint
multi-order forecasting. These results suggest that incorporating
higher-order structure into the recurrent dynamics provides a
useful inductive bias, beyond using the same structure only
to reconstruct higher-order predictions.

For completeness, Table~\ref{tab:iclr-lift-parameters} reports
the parameter counts of the evaluated models.

\begin{table*}[h!]
\centering
\caption{Parameter counts for the lifted node forecasters and
joint multi-order models. For Graph WaveNet and STID, each entry
reports PeMS-D4 / PeMS-D8. DCRNN has the same parameter count
on both datasets.}
\label{tab:iclr-lift-parameters}

\scriptsize
\setlength{\tabcolsep}{3.0pt}
\renewcommand{\arraystretch}{1.05}

\resizebox{\textwidth}{!}{%
\begin{tabular}{lcccccc}
\toprule
\textbf{Model}
& $S=5$ & $S=10$ & $S=20$
& $S=40$ & $S=60$ & $S=80$ \\
\midrule

DCRNN + lift
& 371,393 & 371,393 & 371,393
& 371,393 & 371,393 & 371,393 \\

Graph WaveNet + lift
& 307,777 / 305,037
& 310,342 / 307,602
& 315,472 / 312,732
& 325,732 / 322,992
& 335,992 / 333,252
& 346,252 / 343,512 \\

STID + lift
& 37,029 / 32,645
& 37,194 / 32,810
& 37,524 / 33,140
& 38,536 / 34,152
& 39,836 / 35,452
& 41,136 / 36,752 \\

STORM, hidden
& 138,927 & 139,422 & 140,412
& 142,392 & 144,372 & 146,352 \\

STORM, both
& 191,927 & 192,422 & 193,412
& 195,392 & 197,372 & 199,352 \\

LightSTORM, hidden
& 25,711 & 26,206 & 27,196
& 29,176 & 31,156 & 33,136 \\

LightSTORM, both
& 58,479 & 58,974 & 59,964
& 61,944 & 63,924 & 65,904 \\

\bottomrule
\end{tabular}%
}
\end{table*}
\subsection{Empirical Stability Under Admissible Topology Perturbations}
\label{app:iclr-stability-experiment}
We evaluate the finite-horizon stability result by perturbing the weighted
boundary operators while keeping the trained model, inputs, and initial states
fixed. For each simplex order, we sample a perturbation direction
$\mathbf z_k$ and define
\[
\mathbf D_k=\operatorname{diag}(\exp(a\mathbf z_k)),
\qquad
\widehat{\mathbf B}_k
=
\mathbf D_{k-1}^{-1}\mathbf B_k\mathbf D_k.
\]
The amplitude $a$ is chosen so that
\[
\eta
=
\max_k
\frac{\|\widehat{\mathbf B}_k-\mathbf B_k\|_{\mathrm{op}}}
     {\|\mathbf B_k\|_{\mathrm{op}}}
\in\{10^{-4},10^{-3},10^{-2}\}.
\]
We use five perturbation directions for each dataset and perturbation
magnitude. This construction preserves the simplex correspondence, incidence
support and signs, and the chain identity. The Hodge operators are then
recomputed from the perturbed boundary operators. All perturbations satisfy
the admissibility conditions used in Theorem~\ref{thm:stability}, including
the corresponding Hodge-operator perturbation bound. To measure the effect of the perturbation directly, for test sample $w$ and
forecast step $s$ we compute
\[
d_{w,s}
=
\left(
\sum_{k\in\mathcal K_{\mathrm{out}}}
\left\|
\widehat{\mathbf Y}^{(k)}_{w,s}
-
\mathbf Y^{(k)}_{w,s}
\right\|_F^2
\right)^{1/2},
\]
where $\mathbf Y$ and $\widehat{\mathbf Y}$ denote the predictions obtained
with the clean and perturbed topology, respectively. We report the
final-horizon discrepancy averaged over the test set and across perturbation
directions, together with the corresponding clean and perturbed NMSE. The results are reported in Table~\ref{tab:iclr-stability-final-complete}. Across all three datasets, the output discrepancy grows approximately proportionally to
$\eta$. Increasing $\eta$ from $10^{-4}$ to $10^{-2}$ increases the
discrepancy by $98.5\times$ on PeMS-D4, $96.1\times$ on PeMS-D8, and
$96.7\times$ on Water. This is consistent with the linear dependence on
$\eta$ in the finite-horizon bound of Theorem~\ref{thm:stability}. At the same
time, predictive NMSE changes only marginally over the tested perturbation
range. These results provide empirical support for the stability behavior
predicted by the theorem under its admissible perturbation model.

\begin{table*}[h]
\centering
\caption{Complete final-step stability results at $S=80$. Output discrepancy
and $\Delta$NMSE are mean $\pm$ sample standard deviation over five
perturbation directions. Clean NMSE is fixed across directions. NMSE is
pooled across active simplex orders.}
\label{tab:iclr-stability-final-complete}
\small
\setlength{\tabcolsep}{5pt}
\begin{tabular}{lccccc}
\toprule
Dataset & $\eta$ & Final output discrepancy & Clean NMSE & Perturbed NMSE & $\Delta$NMSE \\
\midrule
PeMS-D4 & $10^{-4}$ & $0.0080\pm0.0009$ & 0.310179 & 0.310173 & $-0.000006\pm0.000013$ \\
        & $10^{-3}$ & $0.0808\pm0.0098$ & 0.310179 & 0.310123 & $-0.000056\pm0.000126$ \\
        & $10^{-2}$ & $0.7922\pm0.0858$ & 0.310179 & 0.310049 & $-0.000130\pm0.001156$ \\
\midrule
PeMS-D8 & $10^{-4}$ & $0.0072\pm0.0007$ & 0.237332 & 0.237327 & $-0.000005\pm0.000009$ \\
        & $10^{-3}$ & $0.0697\pm0.0054$ & 0.237332 & 0.237294 & $-0.000037\pm0.000089$ \\
        & $10^{-2}$ & $0.6872\pm0.0579$ & 0.237332 & 0.237544 & $+0.000212\pm0.001064$ \\
\midrule
Water   & $10^{-4}$ & $0.0017\pm0.0004$ & 0.646768 & 0.646766 & $-0.000002\pm0.000004$ \\
        & $10^{-3}$ & $0.0172\pm0.0036$ & 0.646768 & 0.646748 & $-0.000020\pm0.000036$ \\
        & $10^{-2}$ & $0.1659\pm0.0337$ & 0.646768 & 0.646865 & $+0.000097\pm0.000400$ \\
\bottomrule
\end{tabular}
\end{table*}

\begin{table*}[h]
\centering
\caption{NMSE pooled over all 80 forecast steps. Perturbed NMSE and
$\Delta$NMSE are mean $\pm$ sample standard deviation over five perturbation
directions.}
\label{tab:iclr-stability-all-steps}
\small
\setlength{\tabcolsep}{6pt}
\begin{tabular}{lcccc}
\toprule
Dataset & $\eta$ & Clean NMSE & Perturbed NMSE & $\Delta$NMSE \\
\midrule
PeMS-D4 & $10^{-4}$ & 0.180714 & $0.180712\pm0.000003$ & $-2.24\times10^{-6}\pm3.48\times10^{-6}$ \\
        & $10^{-3}$ & 0.180714 & $0.180693\pm0.000035$ & $-2.12\times10^{-5}\pm3.48\times10^{-5}$ \\
        & $10^{-2}$ & 0.180714 & $0.180716\pm0.000294$ & $+2.32\times10^{-6}\pm2.94\times10^{-4}$ \\
\midrule
PeMS-D8 & $10^{-4}$ & 0.135537 & $0.135536\pm0.000002$ & $-1.61\times10^{-6}\pm2.08\times10^{-6}$ \\
        & $10^{-3}$ & 0.135537 & $0.135521\pm0.000021$ & $-1.60\times10^{-5}\pm2.12\times10^{-5}$ \\
        & $10^{-2}$ & 0.135537 & $0.135580\pm0.000261$ & $+4.24\times10^{-5}\pm2.61\times10^{-4}$ \\
\midrule
Water   & $10^{-4}$ & 0.480166 & $0.480166\pm0.000003$ & $+1.92\times10^{-7}\pm2.65\times10^{-6}$ \\
        & $10^{-3}$ & 0.480166 & $0.480171\pm0.000027$ & $+4.45\times10^{-6}\pm2.67\times10^{-5}$ \\
        & $10^{-2}$ & 0.480166 & $0.480482\pm0.000244$ & $+3.16\times10^{-4}\pm2.44\times10^{-4}$ \\
\bottomrule
\end{tabular}
\end{table*}

\begin{table}[h]
\centering
\caption{Scaling of the final-output discrepancy. The sensitivity column is
the mean discrepancy divided by the realized perturbation magnitude.}
\label{tab:iclr-stability-scaling}
\small
\setlength{\tabcolsep}{5pt}
\begin{tabular}{lccc}
\toprule
Dataset & $\eta$ & Final discrepancy & Discrepancy$/\eta$ \\
\midrule
PeMS-D4 & $10^{-4}$ & $0.0080\pm0.0009$ & 80.40 \\
        & $10^{-3}$ & $0.0808\pm0.0098$ & 80.79 \\
        & $10^{-2}$ & $0.7922\pm0.0858$ & 79.22 \\
\midrule
PeMS-D8 & $10^{-4}$ & $0.0072\pm0.0007$ & 71.50 \\
        & $10^{-3}$ & $0.0697\pm0.0054$ & 69.71 \\
        & $10^{-2}$ & $0.6872\pm0.0579$ & 68.72 \\
\midrule
Water   & $10^{-4}$ & $0.0017\pm0.0004$ & 17.16 \\
        & $10^{-3}$ & $0.0172\pm0.0036$ & 17.16 \\
        & $10^{-2}$ & $0.1659\pm0.0337$ & 16.59 \\
\bottomrule
\end{tabular}
\end{table}
\newpage
\section{Ablation Studies}
\label{app:ablation}

We study how the topological operators and architectural choices contribute
to STORM and LightSTORM.

\subsection{Role of Topology}
\label{app:ablation_topology}
\begin{figure*}[h]
\centering
\includegraphics[width=\linewidth]
{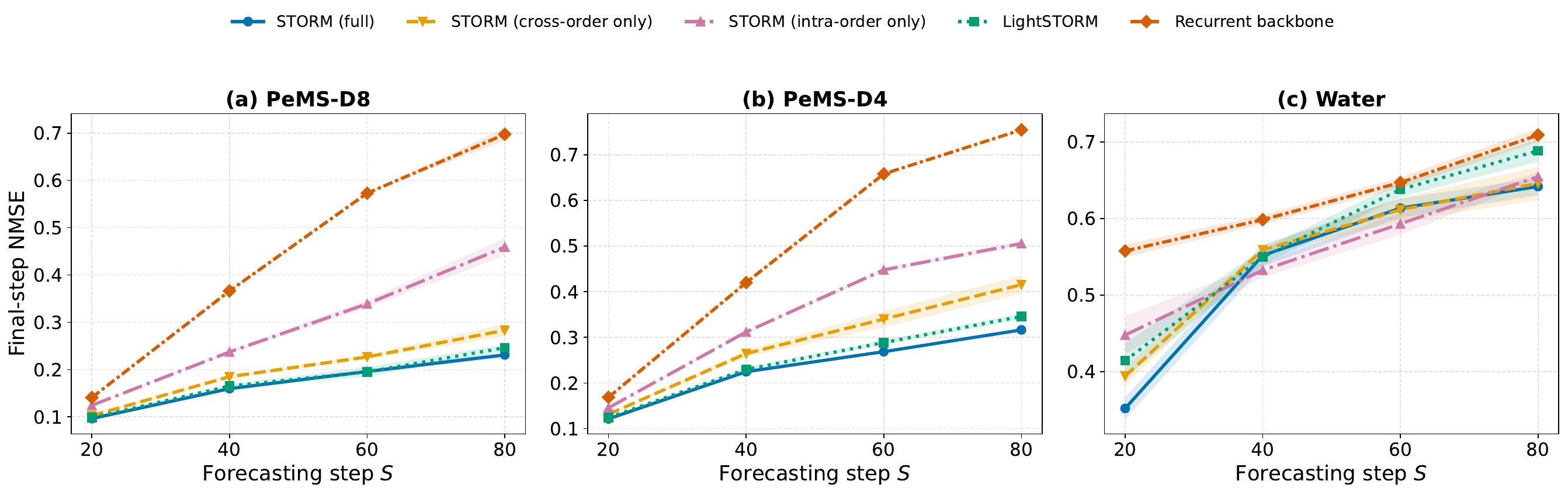}
\caption{Topology ablation: final-step NMSE at
$S\in\{20,40,60,80\}$ (mean $\pm 1$ std over seeds; lower is better).}
\label{fig:appendix-ablation}
\end{figure*}
We compare full STORM and LightSTORM with three ablations: an
intra-order-only variant that retains Hodge-Laplacian filtering but removes
cross-order coupling, a cross-order-only variant that retains boundary
coupling but removes Hodge-Laplacian filtering, and a recurrent backbone with
no topological operators. STORM and LightSTORM use the \emph{both}-injection
configuration. Tables~\ref{tab:topology-ablation-pems8}--%
\ref{tab:topology-ablation-water} and Figure~\ref{fig:appendix-ablation}
report the results. On PeMS-D4 and PeMS-D8, the topology-aware variants separate increasingly
from the recurrent backbone as the forecasting horizon grows. Cross-order
coupling contributes most strongly among the individual mechanisms:
cross-order-only consistently outperforms intra-order-only at long horizons,
while full STORM performs best overall, suggesting that Hodge filtering and
boundary coupling are complementary. LightSTORM remains close to full STORM
despite sharing its Dirac-filter parameters across simplex orders. On Water, the differences among topology variants are smaller and their
ordering varies with the forecasting horizon. Nevertheless, the
topology-aware variants outperform the recurrent backbone at the longest
horizon. Overall, the ablation shows that the long-horizon gains are not
reproduced by the topology-free recurrent backbone and that cross-order
coupling plays an important role.
\begin{table}[h]
\centering
\caption{Topology ablation on PeMS-D8: final-step NMSE (mean $\pm$ std; lower is better). STORM uses the \emph{both} configuration. \textbf{Bold}: best. \underline{Underline}: second best.}
\label{tab:topology-ablation-pems8}
\small
\setlength{\tabcolsep}{5pt}
\renewcommand{\arraystretch}{1.15}
\begin{tabular}{llcccc}
\toprule
\textbf{Model} & \textbf{Topology}
  & $S{=}20$ & $S{=}40$ & $S{=}60$ & $S{=}80$ \\
\midrule
STORM
  & Full
  & \textbf{0.0963}\s{0.0004} & \textbf{0.1596}\s{0.0041} & \underline{0.1959}\s{0.0033} & \textbf{0.2310}\s{0.0059} \\
STORM
  & Cross-order only
  & 0.1027\s{0.0025} & 0.1848\s{0.0046} & 0.2267\s{0.0045} & 0.2831\s{0.0130} \\
STORM
  & Intra-order only
  & 0.1243\s{0.0010} & 0.2372\s{0.0034} & 0.3389\s{0.0082} & 0.4590\s{0.0185} \\
LightSTORM
  & Shared Dirac
  & \underline{0.0982}\s{0.0037} & \underline{0.1652}\s{0.0037} & \textbf{0.1951}\s{0.0105} & \underline{0.2462}\s{0.0067} \\
Recurrent backbone
  & None
  & 0.1408\s{0.0003} & 0.3662\s{0.0026} & 0.5729\s{0.0002} & 0.6974\s{0.0128} \\
\bottomrule
\end{tabular}
\end{table}
\begin{table}[h]
\centering
\caption{Topology ablation on PeMS-D4: final-step NMSE (mean $\pm$ std; lower is better). STORM uses the \emph{both} configuration. \textbf{Bold}: best. \underline{Underline}: second best.}
\label{tab:topology-ablation-pems4}
\small
\setlength{\tabcolsep}{5pt}
\renewcommand{\arraystretch}{1.15}
\begin{tabular}{llcccc}
\toprule
\textbf{Model} & \textbf{Topology}
  & $S{=}20$ & $S{=}40$ & $S{=}60$ & $S{=}80$ \\
\midrule
STORM
  & Full
  & \textbf{0.1214}\s{0.0013} & \textbf{0.2247}\s{0.0033} & \textbf{0.2686}\s{0.0031} & \textbf{0.3164}\s{0.0017} \\
STORM
  & Cross-order only
  & 0.1314\s{0.0010} & 0.2645\s{0.0072} & 0.3401\s{0.0177} & 0.4155\s{0.0198} \\
STORM
  & Intra-order only
  & 0.1456\s{0.0019} & 0.3119\s{0.0026} & 0.4479\s{0.0046} & 0.5057\s{0.0061} \\
LightSTORM
  & Shared Dirac
  & \underline{0.1244}\s{0.0008} & \underline{0.2297}\s{0.0051} & \underline{0.2886}\s{0.0051} & \underline{0.3458}\s{0.0061} \\
Recurrent backbone
  & None
  & 0.1687\s{0.0012} & 0.4200\s{0.0040} & 0.6583\s{0.0005} & 0.7548\s{0.0035} \\
\bottomrule
\end{tabular}
\end{table}
\begin{table}[h]
\centering
\caption{Topology ablation on Water: final-step NMSE (mean $\pm$ std; lower is better). No triangles ($N_2=0$). STORM uses the \emph{both} configuration. \textbf{Bold}: best. \underline{Underline}: second best.}
\label{tab:topology-ablation-water}
\small
\setlength{\tabcolsep}{5pt}
\renewcommand{\arraystretch}{1.15}
\begin{tabular}{llcccc}
\toprule
\textbf{Model} & \textbf{Topology}
  & $S{=}20$ & $S{=}40$ & $S{=}60$ & $S{=}80$ \\
\midrule
STORM
  & Full 
  & \textbf{0.3519}\s{0.0144} & 0.5517\s{0.0143} & 0.6135\s{0.0125} & \textbf{0.6417}\s{0.0113} \\
STORM
  & Cross-order only
  & \underline{0.3941}\s{0.0115} & 0.5589\s{0.0057} & \underline{0.6115}\s{0.0154} & \underline{0.6458}\s{0.0218} \\
STORM
  & Intra-order only
  & 0.4478\s{0.0246} & \textbf{0.5325}\s{0.0094} & \textbf{0.5930}\s{0.0143} & 0.6547\s{0.0054} \\
LightSTORM
  & Shared Dirac
  & 0.4144\s{0.0227} & \underline{0.5495}\s{0.0103} & 0.6379\s{0.0097} & 0.6884\s{0.0144} \\
Recurrent backbone
  & None
  & 0.5576\s{0.0081} & 0.5984\s{0.0061} & 0.6469\s{0.0065} & 0.7090\s{0.0088} \\
\bottomrule
\end{tabular}
\end{table}
\subsection{Injection Mode and Model Capacity}
\label{app:ablation_analysis}
Tables~\ref{tab:ablation-pems8}--\ref{tab:ablation-water} compare the
injection modes and hidden dimensions of STORM and LightSTORM at
$S\in\{10,40,80\}$. On PeMS-D4 and PeMS-D8, injecting topology into the hidden state, through
either hidden or both injection, substantially outperforms input-only
injection at long forecasting horizons. The differences are much smaller at
$S=10$, suggesting that topological interactions within the recurrent state
become more important as the forecasting horizon increases. On Water, the
preferred injection mode varies with the horizon and the differences are less
consistent. Increasing the hidden dimension from $H=16$ to $H=32$ generally improves
performance, particularly at medium and long horizons, but the effect is not
uniform across configurations. At the same time, reduced-width STORM variants
remain competitive, suggesting that the gains are not explained by recurrent
capacity alone. Parameter counts are reported in
Appendix~\ref{app:param_runtime}. LightSTORM retains much of STORM's performance on the traffic datasets while
using substantially fewer parameters. At $S=80$, the best LightSTORM
configuration is within approximately $7\%$ of STORM on PeMS-D8 and $9\%$ on
PeMS-D4. Overall, these ablations suggest that hidden-state topological
coupling contributes to the long-horizon gains, while LightSTORM provides a
more parameter-efficient alternative to the full per-order parameterization.
\begin{table}[h]
\centering
\caption{Injection-mode ablation on PeMS-D8: NMSE (mean $\pm$ std; lower is better). Blue/green bold mark the best STORM/LightSTORM configuration per horizon.}
\label{tab:ablation-pems8}

\scriptsize
\setlength{\tabcolsep}{3.5pt}
\renewcommand{\arraystretch}{1.02}

\begin{tabular}{llcccc}
\toprule
\textbf{Model} & \textbf{Mode} & $H$
  & $S{=}10$ & $S{=}40$ & $S{=}80$ \\
\midrule
\multirow{6}{*}{STORM}
  & \multirow{2}{*}{input}
    & 16 & 0.0616\s{0.0006} & 0.2956\s{0.0047} & 0.5655\s{0.0088} \\
  & & 32 & 0.0587\s{0.0007} & 0.2233\s{0.0083} & 0.3913\s{0.0053} \\
\cmidrule(lr){2-6}
  & \multirow{2}{*}{hidden}
    & 16 & 0.0578\s{0.0014} & 0.1908\s{0.0018} & 0.3256\s{0.0200} \\
  & & 32 & 0.0560\s{0.0004} & \textbf{\textcolor{blue}{0.1592}}\s{0.0093} & 0.2370\s{0.0125} \\
\cmidrule(lr){2-6}
  & \multirow{2}{*}{both}
    & 16 & 0.0573\s{0.0001} & 0.1880\s{0.0110} & 0.3376\s{0.0098} \\
  & & 32 & \textbf{\textcolor{blue}{0.0541}}\s{0.0007} & 0.1596\s{0.0041} & \textbf{\textcolor{blue}{0.2310}}\s{0.0059} \\
\midrule
\multirow{6}{*}{LightSTORM}
  & \multirow{2}{*}{input}
    & 16 & 0.0636\s{0.0004} & 0.3570\s{0.0057} & 0.6919\s{0.0100} \\
  & & 32 & 0.0626\s{0.0008} & 0.3105\s{0.0066} & 0.5867\s{0.0046} \\
\cmidrule(lr){2-6}
  & \multirow{2}{*}{hidden}
    & 16 & 0.0588\s{0.0001} & 0.2123\s{0.0043} & 0.4065\s{0.0064} \\
  & & 32 & \textbf{\textcolor{green!50!black}{0.0552}}\s{0.0008} & \textbf{\textcolor{green!50!black}{0.1624}}\s{0.0055} & 0.2511\s{0.0177} \\
\cmidrule(lr){2-6}
  & \multirow{2}{*}{both}
    & 16 & 0.0600\s{0.0006} & 0.2155\s{0.0106} & 0.3736\s{0.0104} \\
  & & 32 & 0.0558\s{0.0006} & 0.1652\s{0.0037} & \textbf{\textcolor{green!50!black}{0.2462}}\s{0.0067} \\
\bottomrule
\end{tabular}
\end{table}
\begin{table}[h]
\centering
\caption{Injection-mode ablation on PeMS-D4: NMSE (mean $\pm$ std; lower is better). Blue/green bold mark the best STORM/LightSTORM configuration per horizon.}
\label{tab:ablation-pems4}

\scriptsize
\setlength{\tabcolsep}{3.5pt}
\renewcommand{\arraystretch}{1.02}

\begin{tabular}{llcccc}
\toprule
\textbf{Model} & \textbf{Mode} & $H$
  & $S{=}10$ & $S{=}40$ & $S{=}80$ \\
\midrule
\multirow{6}{*}{STORM}
  & \multirow{2}{*}{input}
    & 16 & 0.0762\s{0.0005} & 0.3662\s{0.0022} & 0.6643\s{0.0159} \\
  & & 32 & 0.0750\s{0.0003} & 0.2934\s{0.0105} & 0.4708\s{0.0166} \\
\cmidrule(lr){2-6}
  & \multirow{2}{*}{hidden}
    & 16 & 0.0771\s{0.0004} & 0.2864\s{0.0004} & 0.4660\s{0.0031} \\
  & & 32 & 0.0728\s{0.0008} & 0.2259\s{0.0006} & 0.3287\s{0.0179} \\
\cmidrule(lr){2-6}
  & \multirow{2}{*}{both}
    & 16 & 0.0762\s{0.0004} & 0.2823\s{0.0043} & 0.4589\s{0.0340} \\
  & & 32 & \textbf{\textcolor{blue}{0.0725}}\s{0.0004} & \textbf{\textcolor{blue}{0.2247}}\s{0.0033} & \textbf{\textcolor{blue}{0.3164}}\s{0.0017} \\
\midrule
\multirow{6}{*}{LightSTORM}
  & \multirow{2}{*}{input}
    & 16 & 0.0794\s{0.0011} & 0.4215\s{0.0033} & 0.6103\s{0.0156} \\
  & & 32 & 0.0782\s{0.0005} & 0.3853\s{0.0024} & 0.3486\s{0.0143} \\
\cmidrule(lr){2-6}
  & \multirow{2}{*}{hidden}
    & 16 & 0.0776\s{0.0004} & 0.3130\s{0.0074} & 0.4919\s{0.0080} \\
  & & 32 & \textbf{\textcolor{green!50!black}{0.0729}}\s{0.0009} & 0.2449\s{0.0069} & 0.3626\s{0.0074} \\
\cmidrule(lr){2-6}
  & \multirow{2}{*}{both}
    & 16 & 0.0764\s{0.0004} & 0.2938\s{0.0067} & 0.4919\s{0.0080} \\
  & & 32 & 0.0735\s{0.0005} & \textbf{\textcolor{green!50!black}{0.2297}}\s{0.0051} & \textbf{\textcolor{green!50!black}{0.3458}}\s{0.0061} \\
\bottomrule
\end{tabular}
\end{table}
\begin{table}[h]
\centering
\caption{Injection-mode ablation on Water: NMSE (mean $\pm$ std; lower is better). No triangles ($N_2=0$). Blue/green bold mark the best STORM/LightSTORM configuration per horizon.}
\label{tab:ablation-water}

\scriptsize
\setlength{\tabcolsep}{3.5pt}
\renewcommand{\arraystretch}{1.02}

\begin{tabular}{llcccc}
\toprule
\textbf{Model} & \textbf{Mode} & $H$
  & $S{=}10$ & $S{=}40$ & $S{=}80$ \\
\midrule
\multirow{6}{*}{STORM}
  & \multirow{2}{*}{input}
    & 16 & 0.2813\s{0.0049} & 0.6022\s{0.0072} & 0.7281\s{0.0075} \\
  & & 32 & 0.2989\s{0.0101} & \textbf{\textcolor{blue}{0.5463}}\s{0.0090} & 0.6602\s{0.0112} \\
\cmidrule(lr){2-6}
  & \multirow{2}{*}{hidden}
    & 16 & 0.3276\s{0.0140} & 0.5904\s{0.0102} & 0.7021\s{0.0093} \\
  & & 32 & \textbf{\textcolor{blue}{0.2720}}\s{0.0098} & 0.5471\s{0.0176} & 0.6548\s{0.0105} \\
\cmidrule(lr){2-6}
  & \multirow{2}{*}{both}
    & 16 & 0.3234\s{0.0120} & 0.5872\s{0.0083} & 0.6982\s{0.0136} \\
  & & 32 & 0.2772\s{0.0035} & 0.5517\s{0.0143} & \textbf{\textcolor{blue}{0.6417}}\s{0.0113} \\
\midrule
\multirow{6}{*}{LightSTORM}
  & \multirow{2}{*}{input}
    & 16 & 0.3067\s{0.0150} & 0.6485\s{0.0077} & 0.7644\s{0.0104} \\
  & & 32 & \textbf{\textcolor{green!50!black}{0.2726}}\s{0.0063} & 0.5986\s{0.0125} & 0.7324\s{0.0096} \\
\cmidrule(lr){2-6}
  & \multirow{2}{*}{hidden}
    & 16 & 0.3101\s{0.0066} & 0.6096\s{0.0122} & 0.7183\s{0.0076} \\
  & & 32 & 0.3054\s{0.0053} & 0.5604\s{0.0077} & \textbf{\textcolor{green!50!black}{0.6768}}\s{0.0055} \\
\cmidrule(lr){2-6}
  & \multirow{2}{*}{both}
    & 16 & 0.3199\s{0.0146} & 0.6338\s{0.0143} & 0.7362\s{0.0045} \\
  & & 32 & 0.3016\s{0.0061} & \textbf{\textcolor{green!50!black}{0.5495}}\s{0.0103} & 0.6884\s{0.0144} \\
\bottomrule
\end{tabular}
\end{table}
\subsection{Role of Increasing Topological Order}
\label{app:iclr-order-ladder}
We compare five progressively structured variants: a topology-free node-only
recurrent model; graph preprocessing, where a graph filter is applied before
the recurrence; graph recurrence, where graph filters are embedded inside the
recurrent gates; node--edge recurrence, which adds edge states and node--edge
coupling; and node--edge--triangle recurrence, which additionally includes
triangle states and order-two coupling. All variants use hidden width 32 and
degree-three filters where applicable. We report final-step node NMSE, since
node predictions are shared by all variants.

The results show a clear progression as topological structure is incorporated
more deeply into the recurrent representation. Graph preprocessing alone
provides little improvement over the topology-free model, whereas embedding
graph filters inside the recurrent gates substantially improves forecasting.
Adding coupled edge states yields a further gain in every setting. Including
triangle states improves performance again in five of the six
dataset--horizon combinations, with PeMS-D4 at $S=80$ as the only exception.
Overall, these results indicate that the gains increase as higher-order
information is incorporated into the recurrent dynamics, with coupled
node--edge and node--edge--triangle representations providing the strongest
performance.
\begin{table*}[h]
\centering
\caption{Topology/order ladder: final-step node NMSE
(mean $\pm$ standard deviation over three runs; lower is better).
\textbf{Bold}: best. \underline{Underline}: second best.}
\label{tab:iclr-order-ladder}

\scriptsize
\setlength{\tabcolsep}{3.0pt}
\renewcommand{\arraystretch}{1.02}

\begin{tabular}{llccccc}
\toprule
\textbf{Dataset} & $S$
& \textbf{No topology}
& \textbf{Graph preproc.}
& \textbf{Graph recurrent}
& \textbf{Node--edge}
& \textbf{Node--edge--triangle} \\
\midrule

PeMS-D4
& 20
& $0.1767\pm0.0015$
& $0.1778\pm0.0042$
& $0.1416\pm0.0040$
& $\underline{0.1260\pm0.0018}$
& $\mathbf{0.1242\pm0.0018}$ \\

& 40
& $0.4244\pm0.0024$
& $0.4221\pm0.0008$
& $0.2934\pm0.0006$
& $\underline{0.2312\pm0.0073}$
& $\mathbf{0.2295\pm0.0030}$ \\

& 80
& $0.7580\pm0.0035$
& $0.7490\pm0.0034$
& $0.4703\pm0.0036$
& $\mathbf{0.3089\pm0.0038}$
& $\underline{0.3223\pm0.0036}$ \\

\midrule

PeMS-D8
& 20
& $0.1429\pm0.0047$
& $0.1425\pm0.0029$
& $0.1169\pm0.0053$
& $\underline{0.1003\pm0.0024}$
& $\mathbf{0.0991\pm0.0013}$ \\

& 40
& $0.3424\pm0.0051$
& $0.3461\pm0.0023$
& $0.1972\pm0.0090$
& $\underline{0.1628\pm0.0068}$
& $\mathbf{0.1591\pm0.0010}$ \\

& 80
& $0.6597\pm0.0090$
& $0.6525\pm0.0202$
& $0.3635\pm0.0286$
& $\underline{0.2404\pm0.0136}$
& $\mathbf{0.2218\pm0.0106}$ \\

\bottomrule
\end{tabular}
\end{table*}
\subsection{Role of Edge Inputs and Supervision}
\label{app:iclr-edge-mechanism}
On the PeMS datasets, edge signals are constructed by averaging node
observations. To determine whether the improvements from node--edge
recurrence depend on these additional inputs or their supervision,
we conduct a separate control experiment at $S=80$ on PeMS-D4 and
PeMS-D8.

We compare graph recurrence with three node--edge variants. The first
uses lifted edge inputs and joint node--edge supervision. The second
uses the same inputs but only node supervision. In the third variant,
the observed edge inputs are set to zero and only node supervision
is used. In this case, the edge states remain latent and interact
with the node states through the boundary operators. We report
final-step node NMSE over three seeds.
\begin{table*}[h]
\centering
\caption{Role of edge inputs and supervision: final-step node NMSE
at $S=80$ (mean $\pm$ standard deviation over three runs;
lower is better).
\textbf{Bold}: best. \underline{Underline}: second best.}
\label{tab:iclr-edge-mechanism}

\scriptsize
\setlength{\tabcolsep}{6.0pt}
\renewcommand{\arraystretch}{1.05}

\begin{tabular}{lcccc}
\toprule
\textbf{Model}
& \textbf{Edge input}
& \textbf{Edge supervision}
& \textbf{PeMS-D4}
& \textbf{PeMS-D8} \\
\midrule

Graph recurrence
& --
& No
& $0.4811\pm0.0083$
& $0.3642\pm0.0117$ \\

Node--edge recurrence
& Lifted
& Yes
& $0.3152\pm0.0118$
& $\underline{0.2287\pm0.0033}$ \\

Node--edge recurrence
& Lifted
& No
& $\underline{0.3061\pm0.0081}$
& $\mathbf{0.2146\pm0.0123}$ \\

Node--edge recurrence
& Zero
& No
& $\mathbf{0.3049\pm0.0154}$
& $0.2324\pm0.0085$ \\

\bottomrule
\end{tabular}
\end{table*}
The results show that removing edge supervision does not remove
the improvement over graph recurrence. More importantly, the
variant with latent edge states still reduces final-step node
NMSE by 36.6\% on PeMS-D4 and 36.2\% on PeMS-D8, even without
observed edge inputs or edge supervision. This indicates that
the gains from node--edge recurrence are not solely due to
the additional averaged edge observations, and supports the
role of boundary-coupled latent states in node forecasting.
\subsection{Per-Order Forecasting Diagnostics}
\label{app:per_order_results}
To better understand how forecasting performance is distributed across
simplex orders, we report final-step NMSE separately for node, edge, and
triangle signals on the two traffic datasets. We focus on medium and long
forecasting horizons, $S{=}40$ and $S{=}80$, where the main results show the
largest separation between topology-aware models and recurrent baselines. 
Unlike the pooled NMSE in the main tables, per-order NMSE
normalizes errors within each simplex order and is therefore intended as a
diagnostic view rather than a replacement for the main metric.

Tables~\ref{tab:per-order-pems4}--\ref{tab:per-order-pems8} show that STORM
variants remain competitive across node, edge, and triangle orders. On
PeMS-D8, STORM gives the lowest or tied-lowest errors across all orders at
$S{=}80$, and remains close to the best method at $S{=}40$. On PeMS-D4,
STORM gives the lowest node and edge errors at both horizons, while the
lowest triangle error is obtained by STORM (hidden) at $S{=}40$ and
LightSTORM (both) at $S{=}80$. Overall, these diagnostics suggest that the
improvements observed in the pooled metrics are not confined to node-level
prediction, but also extend to the induced edge- and triangle-level signals.
\begin{table*}[h]
\centering
\caption{Per-order final-step NMSE on PeMS-D4 at $S{=}40$ and $S{=}80$.
Values are means over 5 seeds. Lower is better. \textbf{Bold}: best mean.
\underline{Underline}: second-best mean.}
\label{tab:per-order-pems4}
\scriptsize
\setlength{\tabcolsep}{3.2pt}
\renewcommand{\arraystretch}{1.08}
\resizebox{\textwidth}{!}{%
\begin{tabular}{lcccccc}
\toprule
\textbf{Model}
& \multicolumn{3}{c}{$S{=}40$}
& \multicolumn{3}{c}{$S{=}80$} \\
\cmidrule(lr){2-4}
\cmidrule(lr){5-7}
& Nodes $(k{=}0)$ & Edges $(k{=}1)$ & Triangles $(k{=}2)$
& Nodes $(k{=}0)$ & Edges $(k{=}1)$ & Triangles $(k{=}2)$ \\
\midrule
STORM (both)
& \textbf{0.2318}
& \textbf{0.2200}
& 0.2030
& \textbf{0.3278}
& \textbf{0.3120}
& \underline{0.2433} \\
STORM (hidden)
& \underline{0.2324}
& \underline{0.2228}
& \textbf{0.1930}
& \underline{0.3380}
& \underline{0.3264}
& 0.2535 \\
LightSTORM (both)
& 0.2360
& 0.2265
& \underline{0.1990}
& 0.3560
& 0.3453
& \textbf{0.2377} \\
LightSTORM (hidden)
& 0.2500
& 0.2432
& 0.2075
& 0.3769
& 0.3730
& 0.2803 \\
iTransformer 
& 0.2982
& 0.2878
& 0.3046
& 0.5307
& 0.5273
& 0.4904 \\
xLSTM 
& 0.4230
& 0.4105
& 0.4296
& 0.7504
& 0.7621
& 0.7615 \\
GCN-xLSTM
& 0.3347
& 0.3840
& 0.4482
& 0.5863
& 0.6902
& 0.7532 \\
SC-VAR
& 0.5827
& 0.6183
& 0.6822
& 0.9027
& 0.9619
& 0.9383 \\
\bottomrule
\end{tabular}%
}
\end{table*}

\begin{table*}[h]
\centering
\caption{Per-order final-step NMSE on PeMS-D8 at $S{=}40$ and $S{=}80$.
Values are means over 5 seeds. Lower is better. \textbf{Bold}: best mean.
\underline{Underline}: second-best or tied second-best mean.}
\label{tab:per-order-pems8}
\scriptsize
\setlength{\tabcolsep}{3.2pt}
\renewcommand{\arraystretch}{1.08}
\resizebox{\textwidth}{!}{%
\begin{tabular}{lcccccc}
\toprule
\textbf{Model}
& \multicolumn{3}{c}{$S{=}40$}
& \multicolumn{3}{c}{$S{=}80$} \\
\cmidrule(lr){2-4}
\cmidrule(lr){5-7}
& Nodes $(k{=}0)$ & Edges $(k{=}1)$ & Triangles $(k{=}2)$
& Nodes $(k{=}0)$ & Edges $(k{=}1)$ & Triangles $(k{=}2)$ \\
\midrule
STORM (both)
& \underline{0.1600}
& \underline{0.1622}
& \textbf{0.1496}
& \textbf{0.2272}
& \textbf{0.2379}
& \textbf{0.2153} \\
STORM (hidden)
& \textbf{0.1598}
& \textbf{0.1612}
& \underline{0.1510}
& \underline{0.2316}
& \underline{0.2439}
& \underline{0.2244} \\
LightSTORM (both)
& 0.1630
& 0.1686
& 0.1584
& 0.2352
& 0.2569
& \underline{0.2244} \\
LightSTORM (hidden)
& 0.1609
& 0.1659
& 0.1532
& 0.2438
& 0.2627
& 0.2265 \\
iTransformer 
& 0.2440
& 0.2460
& 0.2443
& 0.4488
& 0.4742
& 0.4718 \\
xLSTM 
& 0.3466
& 0.3646
& 0.3681
& 0.6621
& 0.7303
& 0.7374 \\
GCN-xLSTM
& 0.2371
& 0.3104
& 0.3391
& 0.4453
& 0.6063
& 0.6627 \\
SC-VAR
& 0.5220
& 0.5840
& 0.6080
& 0.7946
& 0.9392
& 0.9483 \\
\bottomrule
\end{tabular}%
}
\end{table*}
\section{Limitations and Future Work}
\label{app:limitations}
STORM is developed for signals evolving over a fixed simplicial complex.
This is the problem setting considered in this work and is suitable when the
interaction structure is known and doesn't change over time. A natural extension could be working on topologies that evolve in time, considering, for example, to use time-indexed boundary and Hodge operators. The more challenging case would be when simplices appear or disappear, since
the recurrent states must then be aligned across complexes with different simplex sets.

A second limitation concerns the availability of native higher-order signals in the current stage of the field.
On the traffic datasets, measurements are observed at nodes and higher-order
edge and triangle signals are induced from node-level observations. In contrast, Water and PSML provide native node
and edge measurements but no triangle-level signals. While our experiments show that the multi-order
recurrent representation can be beneficial even when higher-order inputs are
constructed from node observations, additional benchmarks with native
multi-order measurements would help clarify when such measurements provide
further benefits and in which settings higher-order structure is most useful.

The model is permutation equivariant but not orientation equivariant. Simplex
orientations must therefore be fixed consistently, and changing them can
alter the learned representations and predictions. Developing recurrent
architectures that are equivariant to orientation changes is an interesting
direction for future work.

Finally, the theoretical analysis is developed under explicit sufficient
assumptions on operator perturbations, boundedness, and recurrent sensitivity.
These assumptions yield finite-horizon stability and generalization
guarantees, while the empirical perturbation experiments support the predicted
stability behavior. A natural direction for future work is to extend these
results to broader perturbation models and weaker assumptions.

\end{document}